\documentclass{article}

\usepackage{iclr2027_conference}
\iclrfinalcopy 
\usepackage[OT1]{fontenc}
\IfFileExists{times.sty}{\usepackage{times}}{}

\usepackage{amsmath}
\usepackage{amssymb}
\usepackage{amsthm}
\usepackage{graphicx}
\usepackage{booktabs}
\usepackage{array,tabularx,longtable}

\newcommand{\BioHepSelected}{89}
\newcommand{\BioHepRetained}{27}
\newcommand{\BioHepWrong}{6}
\newcommand{\BioHepTotal}{360}

\newcommand{\BioJurSelected}{116}
\newcommand{\BioJurRetained}{22}
\newcommand{\BioJurWrong}{8}
\newcommand{\BioJurTotal}{720}

\newcommand{\NSTotal}{12,000}
\newcommand{\NSCompatible}{4,593}
\newcommand{\NSVCount}{5,988}
\newcommand{\NSSCount}{1,419}
\newcommand{\NSPrimaryDelta}{-16.0}
\newcommand{\NSPrimaryLow}{-17.3}
\newcommand{\NSPrimaryHigh}{-14.8}

\newcommand{\MRTestN}{240}
\newcommand{\MRInitialCompatible}{52}
\newcommand{\MRRetained}{24}

\newcommand{\MRResolvableN}{53}
\newcommand{\MRResolvableCorrect}{21}
\newcommand{\MRRevisions}{203}
\newcommand{\MRQueries}{22}

\newcommand{\MRMeanCalls}{1.9375}
\newcommand{\MRRoutedCorrect}{51}
\newcommand{\MRRoutedWrong}{1}
\newcommand{\MRReviseCorrect}{50}
\newcommand{\MRReviseWrong}{1}
\newcommand{\MRQueryCorrect}{30}
\newcommand{\MRQueryWrong}{4}
\newcommand{\MRRandomCorrect}{42}
\newcommand{\MRRandomWrong}{1}
\newcommand{\MRRandomGain}{3.75}
\newcommand{\MRRandomLow}{0.00}
\newcommand{\MRRandomHigh}{7.50}
\newcommand{\MRRandomP}{.078}

\newcommand{\MRReviseGain}{0.42}
\newcommand{\MRReviseLow}{-2.50}
\newcommand{\MRReviseHigh}{3.33}

\newcommand{\RTSevenRoutedCorrect}{86}

\newcommand{\RTSevenOracleCorrect}{91}

\newcommand{\RTSevenRandomGain}{8.8}
\newcommand{\RTSevenRandomLow}{5.0}
\newcommand{\RTSevenRandomHigh}{12.9}

\newcommand{\RTSevenInadequateWorlds}{122}
\newcommand{\RTSevenInadequateNotRevised}{9}
\newcommand{\RTSevenAdequateWorlds}{118}
\newcommand{\RTSevenAdequateRevised}{0}

\newcommand{\RTSevenAdequateShortfall}{5}
\newcommand{\RTSevenRoutingBetaV}{0.093}

\newcommand{\RTSevenMisroutingRate}{7.4}
\newcommand{\RTFourteenRoutedCorrect}{117}

\newcommand{\RTFourteenOracleCorrect}{124}

\newcommand{\RTFourteenRandomGain}{12.9}
\newcommand{\RTFourteenRandomLow}{8.3}
\newcommand{\RTFourteenRandomHigh}{17.5}

\newcommand{\RTFourteenAdequateShortfall}{5}

\newcommand{\KMahGain}{6.2}\newcommand{\KMahLow}{2.6}\newcommand{\KMahHigh}{10.2}

\newcommand{\InadShareMin}{45}
\newcommand{\InadShareMax}{83}

\usepackage{hyperref}
\usepackage{url}
\hypersetup{
  hidelinks,
  pdftitle={Beyond the Best Available Cause: Calibrated Verification and Triage under Hypothesis-Space Inadequacy},
  pdfauthor={Keming Hu; Linhui Wu; Guangyue Xu; Qujiaheng Zhang; Tarun Singh; Akshay Pathak},
  pdfsubject={Accepted at ICLR 2027}
}

\newtheorem{definition}{Definition}
\newtheorem{theorem}{Theorem}
\newtheorem{proposition}{Proposition}
\newtheorem{assumption}{Assumption}
\newtheorem{corollary}{Corollary}
\newtheorem{lemma}{Lemma}

\newcommand{\CAVE}{\textsc{CAVEAT}}

\newcommand{\CAVEATfull}{%
  \textbf{C}ausal \textbf{A}dequacy \textbf{V}erification with
  \textbf{E}vidence-guided \textbf{A}ction and \textbf{T}riage
  (\textsc{CAVEAT})%
}

\title{
  Beyond the Best Available Cause: \\Calibrated Verification and Triage under Hypothesis-Space Inadequacy
}

\author{%
  \begin{minipage}[t]{\dimexpr\textwidth-2\tabcolsep\relax}
    \centering
    \normalfont
    \begin{tabularx}{\linewidth}{@{}*{3}{>{\centering\arraybackslash}X}@{}}
      \textbf{Keming Hu}\textsuperscript{1} &
      \textbf{Linhui Wu}\textsuperscript{2} &
      \textbf{Guangyue Xu}\textsuperscript{1} \\[0.5em]
      \textbf{Qujiaheng Zhang}\textsuperscript{1} &
      \textbf{Tarun Singh}\textsuperscript{1} &
      \textbf{Akshay Pathak}\textsuperscript{1} \\[0.7em]
      \multicolumn{3}{c}{\small\textsuperscript{1}Target \qquad
        \textsuperscript{2}Northwestern University}
    \end{tabularx}
  \end{minipage}%
}

\begin{document}

\maketitle
\lhead{Accepted at ICLR 2027}


\begin{abstract}
Across causal diagnosis and LLM reasoning, systems often commit to the highest-ranked explanation even when their hypothesis space contains no task-compatible candidate. We call this \emph{hypothesis-space inadequacy} and distinguish it from \emph{selection failure}, where an adequate space still yields a wrong pick. We propose \CAVEATfull{}, which links two calibrated gates to different repairs. By comparing candidate predictions with observed consequences, the space gate assesses support for a task-compatible candidate and requests revision when support is insufficient. Once it passes, the selection gate checks the chosen candidate and requests distinguishing evidence if the choice remains unresolved. Each gate is calibrated on past failures of its own type, limiting wrong commitment separately for the two failures when past and new failures are exchangeable under the same workflow. Choosing distinguishing evidence is a value-of-information (VoI) problem. Closed-candidate VoI assumes that a compatible candidate is already in the space. \CAVE{} tests support for that assumption and uses the result to guide revision or further evidence. Within this triage, standard VoI tools can evaluate evidence by its expected improvement in correct commitment under those separate limits. After either repair, both gates are applied again before commitment. We characterize when observations can expose an inadequate space, when gate-guided repair beats always revising or always querying, and how finite failure history limits calibrated commitment. On a retrospective clinical benchmark, retrieved lists omit the recorded diagnosis in 78\% of evaluated cases. On real microservice telemetry under injected faults, the separate gates yield about 76\% more correct commitments than a single pooled failure test, at comparable observed commitment rates on inadequate spaces of around 8\%. In controlled LLM reasoning, gate-guided repair yields more correct commitments than always revising or always querying, even when revision can fail to supply a compatible candidate.
\end{abstract}

\section{Introduction}
\label{sec:introduction}

Causal diagnosis, root cause analysis, and LLM reasoning often generate an active hypothesis space and select its highest-ranked candidate. When none serves the downstream task, a closed-set system can still commit without detecting the omission or searching beyond the space. We call this \emph{hypothesis-space inadequacy}. Evaluation can also hide evidence limits. OpenRCA excludes records without clear root-cause-component anomalies \citep{xu2025openrca}. OpenRCA 2.0 shows that identifying the correct cause need not verify how it produced the failure \citep{fang2026openrca2}. Medical premature closure similarly reaches a diagnosis without adequately considering reasonable alternatives. In a retrospective study of 100 diagnostic error cases, 90 led to harm, including 33 fatalities; premature closure was the most common cognitive contributor \citep{graber2005diagnostic}. On our controlled causal task, self-reflection does not resolve the problem, and raw errors remain frequent across 3B--32B models (Section~\ref{sec:experiments}), consistent with reported limits of self-correction without external feedback \citep{huang2024selfcorrect}. Ranking alone cannot recover a missing task-compatible explanation. The first question is whether the space is adequate, because this guides revision or distinguishing evidence before commitment. We call this process \emph{adequacy-aware causal diagnosis}.

\begin{figure*}[t]
\centering
\includegraphics[width=.80\textwidth]{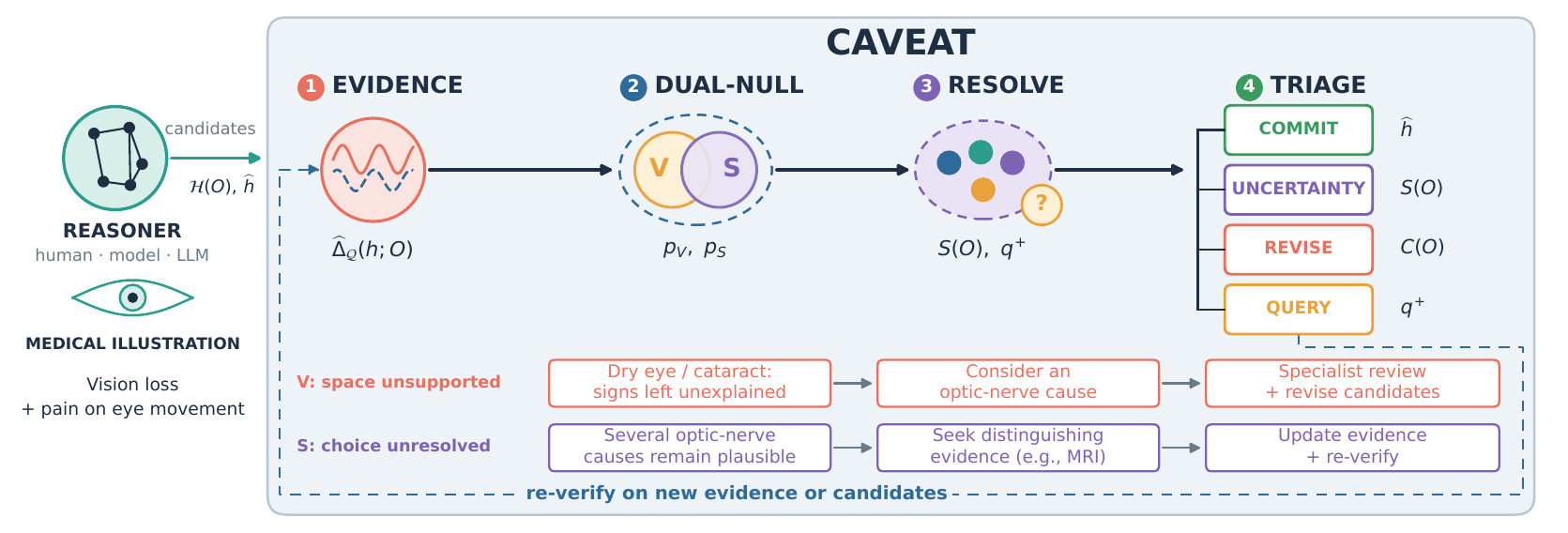}
\caption{\textbf{CAVEAT: verify the space, then resolve the choice.}
Two calibrated gates, space (V) then selection (S), guide repair.
Bottom: a hypothetical visual-loss case
\citep{medlineplus2026opticneuritis}.}
\label{fig:framework}
\end{figure*}

\CAVE{} checks the space and selection through two calibrated gates. In Figure~\ref{fig:framework}'s hypothetical visual-loss case, candidates predict pain on eye movement and MRI findings. The space gate compares the best candidate's fit with fit in historical inadequate lists. Insufficient support prompts revision. Once it passes, the selection gate compares the chosen candidate's advantage over alternatives with margins in historical wrong selections within adequate lists. The results guide revision or distinguishing evidence, such as an MRI, followed by reverification. Standard conformal calibration uses independently adjudicated past failures, not the new case's diagnosis or the proposer's internals. Under exchangeability within each failure type and the same workflow, it limits commitment separately for the two failures. A pooled test bounds acceptance across their mixture. On RCAEval, it accepts 16.22\% of inadequate spaces versus 7.74\% for separate gates at similar correct yield (Table~\ref{tab:real-verification}).

Open-set recognition, selective prediction, and conformal methods provide rejection rules or uncertainty sets \citep{chow1970optimum,bendale2016openmax,hendrycks2017baseline,geifman2019selectivenet,vovk2005algorithmic,angelopoulos2023conformal}. Extensions address unseen labels \citep{xie2025openset}, unsupported claims \citep{mohri2024factuality}, and budgeted evidence acquisition \citep{xu2026bcea}; related rejection methods combine out-of-distribution and misclassification signals \citep{franc2023oodreject}. Closest to our setting, \citet{li2026feasibility} study coverage limits for sampled sets with no semantically acceptable answer. SAFER separates failure to sample an admissible answer from failure to retain one \citep{revWang2026Safer}. \CAVE{} connects task-relative space and selection verification to different repairs, using separately calibrated gate results to guide candidate revision or distinguishing evidence. Causal discovery learns structures within a model class \citep{pearl2009causality,spirtes2000causation}; latent-variable and LLM-based methods propose variables and graphs \citep{dong2024rlcd,li2024latent,liu2024coat,abdulaal2024cma}. Causal falsification tests structures or effects \citep{faller2024selfcompatibility,su2022robustness,orchard2026falsifying}, sensitivity analysis examines unmeasured confounding \citep{cinelli2020sensitivity}, and posterior predictive checks assess model fit \citep{gelman1996posterior}. Constructing or rejecting individual candidates does not establish task-relative space adequacy.

Choosing repairs and evidence is a decision problem. Value of information (VoI) evaluates measurements by their expected improvement in decisions \citep{revHoward1966}. A closed-candidate model places all probability on represented mechanisms. A query with identical conditional outcome laws under these mechanisms leaves their posterior unchanged and has zero gross expected value of sample information (EVSI) for our candidate-choice problem. Its outcomes can nevertheless expose an omission if they distinguish inadequate from adequate cases (Appendix~\ref{app:rb-acquisition-extension}). Expanded-model experimental design can also value evidence about model discrepancy \citep{revCatanach2023}. Learning-to-defer methods hand difficult cases to an expert \citep{mozannar2020defer}, conformal risk control bounds expected losses \citep{angelopoulos2024crc}, and active intervention design distinguishes graphs within an equivalence class \citep{hauser2014active}. \CAVE{} uses the two calibrated gates in Figure~\ref{fig:framework} to guide the revision-versus-query decision. We value evidence by its expected improvement in correct commitment under separate failure limits.

\paragraph{Contributions.}
(i) We formalize task-relative hypothesis-space inadequacy and distinguish it from selection failure. We make space adequacy testable through predicted and observed consequences, and identify when admissible interventions distinguish candidates but cannot expose inadequacy. (ii) We introduce \CAVE{}, which routes cases needing repair to space revision or evidence acquisition according to its calibrated gate results. We formulate an acquisition objective based on correct commitment under separate failure limits and relate it to closed-candidate EVSI (Section~\ref{sec:method}, Appendix~\ref{app:rev-value}). We derive failure-specific commitment control and a sufficient condition for routing to outperform both fixed repairs, characterize finite-calibration limits, and extend verification to partially adjudicated history. (iii) On real-system telemetry with retrieval-produced omissions, separate gates yield about 76\% more correct commitments than a pooled test at comparable observed inadequate-case acceptance (Table~\ref{tab:real-verification}). In controlled LLM reasoning, routing recovers more correct answers than either fixed repair, with gains persisting under imperfect candidate supply but varying across reasoners.

\section{Problem setup: hypothesis-space inadequacy}
\label{sec:problem}

We ask whether any candidate can serve the downstream task. An \textbf{incident} is the case to be diagnosed, such as a patient presentation or system failure, with observed evidence \(O\) generated by an unknown \textbf{operative mechanism} \(h^\star\). An upstream proposer \(G\) constructs the \textbf{active hypothesis space} \(\mathcal H(O)=\{h_1,\ldots,h_M\}\) and selects \(\widehat h\in\mathcal H(O)\), so \(G(O)=(\mathcal H(O),\widehat h)\). Neither \(h^\star\) nor a task-compatible alternative is assumed to be represented.

The \textbf{task}, such as choosing a treatment, determines the \textbf{consequence queries} \(\mathcal Q=\{q_1,\ldots,q_K\}\). These concern intervention responses or diagnostic observations, such as pain on eye movement, optic-disc appearance, and MRI findings (Figure~\ref{fig:framework}). Observational measurements require a measurement model and are not interventions. For query \(q_k\), candidate \(h\) supplies a \textbf{predicted consequence} distribution \(P_{h,q_k}(\cdot\mid O)\), compared with the operative mechanism's \textbf{actual consequence} distribution \(P^\star_{q_k}(\cdot\mid O)\). Their \textbf{discrepancy} is \(r_k(h;O)=d_k(P_{h,q_k}(\cdot\mid O),P^\star_{q_k}(\cdot\mid O))\), normalized across queries. Not all task queries are measurable; \(\mathcal Q^+(O)\) denotes feasible follow-up measurements.

\begin{definition}[Task compatibility and hypothesis-space adequacy]
\label{def:adequacy}
With a tolerance \(\epsilon\geq0\) fixed, a candidate is \textbf{task-compatible} if its \textbf{worst-query discrepancy} is within tolerance; the space is \textbf{adequate} if it contains at least one such candidate:
\begin{equation}
\begin{aligned}
\Delta_{\mathcal Q}(h;O)&:=\max_{k=1,\ldots,K}r_k(h;O),\\
\mathcal A_\epsilon(O,\mathcal Q)&:=\{h\in\mathcal H(O):\Delta_{\mathcal Q}(h;O)\leq\epsilon\},
\qquad \text{adequate}\iff\mathcal A_\epsilon(O,\mathcal Q)\neq\varnothing.
\end{aligned}
\label{eq:task-relative-adequacy}
\end{equation}
\end{definition}
The tolerance \(\epsilon\) is set by domain requirements or independent development data.

\paragraph{Two failures, different responses.}
Two null hypotheses, indexed by V and S, identify the failures: 1) hypothesis-space inadequacy, \(H_0^V:\ \mathcal A_\epsilon(O,\mathcal Q)=\varnothing\); 2) selection failure, \(H_0^S:\ \mathcal A_\epsilon(O,\mathcal Q)\neq\varnothing,\ \widehat h\notin\mathcal A_\epsilon(O,\mathcal Q)\). Section~\ref{sec:method} calibrates the space gate (the inadequacy gate) for \(H_0^V\) and the selection gate for \(H_0^S\). Their results guide space revision or distinguishing evidence.

\section{CAVEAT: evidence, verification, and triage}
\label{sec:method}

\CAVE{} uses two calibrated gates within the four-stage workflow of Figure~\ref{fig:framework}. Stage I computes their evidence scores. Stage II applies the space gate and then the selection gate. Stage III uses their results to guide repair. Insufficient space support prompts revision; once the space gate passes, an unresolved selection calls for distinguishing evidence. Choosing that evidence is a VoI problem (Section~\ref{sec:method-triage}) posed after space support is assessed. Stage IV returns the decision. Revised candidates or acquired evidence re-enter scoring and verification before commitment. Figure~\ref{fig:feedback-trace-appendix} traces an archived CLadder case through these stages.

\subsection{Stage I: score agreement with incident evidence}
\label{sec:method-evidence}

\emph{Imagine an early COVID-19 case assessed against a list of familiar illnesses: the best match could still miss the cause.}
Ranking alone cannot reveal that all candidates fit poorly. We measure agreement with evidence for the space and the selected candidate.

\textbf{From evidence to discrepancy.}
Candidate \(h\) predicts the consequence distribution \(P_{h,q_k}(\cdot\mid O)\) for query \(q_k\). The corresponding distribution under the operative mechanism, \(P^\star_{q_k}(\cdot\mid O)\), is unknown, so we estimate it from available evidence as \(\widehat P^\star_{q_k}(\cdot\mid O)\). Repeated intervention measurements can supply this estimate directly. Replacing the unknown distribution in Section~\ref{sec:problem} gives \(\widehat\Delta_{\mathcal Q}(h;O)=\max_k d_k(P_{h,q_k}(\cdot\mid O),\widehat P^\star_{q_k}(\cdot\mid O))\).
Smaller discrepancies mean closer agreement (Appendix~\ref{app:evidence-estimation}). Mismatch can reflect an omitted explanation, unreliable observations, or a weak scorer; the gate alone cannot identify which. Jointly valid score intervals support conservative verification, while unknown bias can remain confounded with omission (Appendix~\ref{app:rb-observations}).

\textbf{Two scores from the same discrepancies.}
The space score \(A_V\) is the smallest estimated discrepancy among the candidates. A large value means that even the best-fitting candidate disagrees strongly with the observed evidence. The selection score \(A_S\) compares the proposer's choice \(\widehat h\) with its best alternative:
\begin{align}
A_V(O)&:=\min_{h\in\mathcal H(O)}\widehat\Delta_{\mathcal Q}(h;O),\label{eq:vocabulary-evidence}\\
A_S(O)&:=\widehat\Delta_{\mathcal Q}(\widehat h;O)-\min_{h\in\mathcal H(O)\setminus\{\widehat h\}}\widehat\Delta_{\mathcal Q}(h;O).
\label{eq:selection-evidence}
\end{align}
For \(A_S<0,=0,>0\), the selection fits better, ties, or fits worse than its best alternative. A negative margin alone does not establish compatibility, since a large \(A_V\) could still make the selected candidate a poor fit.

\subsection{Stage II: dual-null calibration}
\label{sec:method-verification}

\emph{A patient with COVID can look like a patient with flu, so matching flu alone does not establish the diagnosis.}
Limited or noisy evidence can give an incompatible candidate a favorable score. Calibration controls the risk of accepting such failures.

\textbf{Calibration rule.}
Let \(\{O_i^V\}_{i=1}^{n_V}\) and \(\{O_\ell^S\}_{\ell=1}^{n_S}\) be test-disjoint calibration incidents labeled as hypothesis-space inadequacy and selection failure. Membership in the selection-failure bank depends on an adequate space and an incompatible selection, not on the space-gate outcome. The lower-tail ranks count how often each failure type looked at least as supportive as the new incident:
\begin{align}
p_j(O)&:=\frac{1+\sum_{i=1}^{n_j}\mathbf1\{A_j(O_i^j)\leq A_j(O)\}}{n_j+1},\qquad j\in\{V,S\}.
\label{eq:vocabulary-rank}
\end{align}
Gate \(j\) passes when \(p_j\leq\alpha_j\), for a prespecified error level \(\alpha_j\). In words, at \(\alpha_j=0.10\), the gate passes only if the new incident looks better than 90\% of the past failures of the same type, because a failure that looks this good is rare. Conformal testing supplies the ranks \citep{vovk2005algorithmic,shafer2008tutorial,bates2023testing}; causal compatibility defines membership in each null.

\begin{assumption}[Null exchangeability and fixed pipeline]
\label{ass:pipeline-exchangeability}
Within each null population, calibration and test incidents are exchangeable. The same prespecified proposal, retrieval, scoring, selection, querying, and tie-breaking rules are applied throughout calibration and testing.
\end{assumption}

Calibration labels come from interventions, independent audit, SCMs, or finalized historical outcomes withheld from workflow evidence. Deployment needs no label. Appendix~\ref{app:rev-labels} handles unresolved history through sound sets of possible failure statuses. The smallest rank, \(1/(n_j+1)\), permits passing only if \(n_j\geq\lceil1/\alpha_j\rceil-1\), without ensuring power. Gate statistics may be learned on separate development data and frozen before calibration without changing the guarantee (Appendix~\ref{app:adaptive-calibration}). Section~\ref{sec:exp-power}'s \emph{learned-space} variant replaces only the space statistic.

\subsection{Stages III--IV: resolve uncertainty and return a decision}
\label{sec:method-separation}
\label{sec:method-triage}

\emph{If symptoms fit nothing on the list, reconsider the list; if flu and COVID both fit, seek evidence that distinguishes them before committing to a diagnosis.}
\CAVE{} uses the two gates' results to decide what happens next. If the space gate fails, it withholds commitment and requests revision. If the gate passes, several candidates may still fit, so it retains the \textbf{uncertainty set}
\begin{equation}
S(O):=\{h\in\mathcal H(O):\widehat\Delta_{\mathcal Q}(h;O)-A_V(O)\leq\tau_{\mathrm{set}}\}.
\label{eq:candidate-uncertainty-set}
\end{equation}
We calibrate \(\tau_{\mathrm{set}}\) from a designated compatible candidate's excess discrepancy on test-disjoint incidents. Under Appendix~\ref{app:set-calibration}'s conditions, the set retains that candidate with marginal probability at least \(1-\alpha_{\mathrm{set}}\). Commitment requires both gates to pass and \(S(O)=\{\widehat h\}\); otherwise \CAVE{} withholds commitment. The set supports acquisition or an optional action guard, which releases an action only if its estimated regret is within tolerance \(\rho\) under every retained candidate (Appendix~\ref{app:formal-policy}).

\textbf{Revision and evidence acquisition.}
Revision adds, replaces, or modifies candidates in \(\mathcal H(O)\). To guide it, the \textbf{certificate} \(C(O)\) reports the space-gate result, candidate-by-query discrepancies, closest-fitting candidates, and poorly explained queries (Appendix~\ref{app:revision-certificate}). To distinguish unresolved candidates, \CAVE{} chooses \(q^+(O)\in\arg\max_{q\in\mathcal Q^+(O)}\{U(q;S(O),O)-\lambda c(q)\}\), where \(\mathcal Q^+(O)\) contains feasible queries and \(U\) is a prespecified acquisition utility. The primary trials instantiate \(U\) with separation as a heuristic proxy for decision value. The acquisition cost is \(c\), and \(\lambda\geq0\) sets the trade-off. Revision changes the space, while queries augment \(O\). Both updates return to verification (Algorithm~1, Appendix~\ref{app:formal-policy}; practical requirements in Appendix~\ref{app:when-applies}).

\paragraph{Useful commitment under separate failure budgets.}
To evaluate both repair branches, we seek correct commitments at acceptable cost under separate failure limits. Let \(\varpi\) be a frozen proposal, revision, selection, acquisition, and stopping workflow, and \(\Gamma\) its terminal verifier calibrated on \(N\) independent historical incidents \(\mathcal D_N\). Correct-commitment probability is
\begin{equation}
J_N(\varpi):=\mathbb E_{\mathcal D_N,O}
\bigl[\mathbf1\{\widehat h_\varpi\in\mathcal A_\epsilon(O_\varpi,\mathcal Q),\ \Gamma(\mathcal D_N,O_\varpi)=\mathsf{Commit}\}\bigr].
\label{eq:finite_verified_yield}
\end{equation}
The objective is to maximize \(J_N(\varpi)-\lambda\mathbb E[c_\varpi]\) subject to \(\Pr(\mathsf{Commit}\mid H_0^{j,\varpi})\leq\alpha_j\) for \(j\in\{V,S\}\). The workflow may stop without further acquisition; the nulls refer to the complete workflow. \CAVE{} supplies the terminal verifier and failure constraints. Acquisition is valued by its expected gain in correct commitment under these constraints, net of cost. For fixed proposal and selection, Equation~\eqref{eq:rev-frontier} gives the ideal constrained frontier over terminal rules. Its net acquisition value compares the frontier with and without evidence, minus cost. Equation~\eqref{eq:rev-finite-yield} gives the finite-history two-gate yield.

This uses the standard VoI construction with a different terminal objective. Our closed-candidate greedy EVSI baseline assigns no probability to omission and uses Bayes-optimal terminal utility with payoffs \(+1\) for correct commitment, \(-4\) for wrong commitment, and \(0\) for deferral. It fixes the failure penalty at four; the constrained frontier instead derives separate dual penalties from the V/S budgets (Appendix~\ref{app:rev-value}). The primary trials use separation as a heuristic. Appendices~\ref{app:rev-sensing} and~\ref{app:rb-acquisition-extension} define standard EVSI, finite-horizon planning, and heuristic comparisons.

\section{Verification, evidence acquisition, and decision consequences}
\label{sec:theory}

The analysis follows the triage decisions. Standard rank calibration gives failure-specific control (Theorem~\ref{thm:dual-null-control}); Propositions~\ref{thm:operating-region}, \ref{prop:repair-identification}, and~\ref{prop:rev-restricted} characterize useful commitment, repair routing, and omission-revealing interventions. Appendix~\ref{app:rev-value} connects the constrained VoI objective to finite calibration history.

\paragraph{Stage II: finite-sample dual-null safety.}
Theorem~\ref{thm:dual-null-control} bounds how often each gate lets its own failure type through, for any calibration size \citep{vovk2005algorithmic,bates2023testing}.

\begin{theorem}[Finite-sample dual-null control]
\label{thm:dual-null-control}
Under Assumption~\ref{ass:pipeline-exchangeability},
the ranks in Equation~\eqref{eq:vocabulary-rank}
satisfy, for each \(j\in\{V,S\}\),
\begin{equation}
\Pr\!\left(
p_j(O)\leq\alpha_j\mid H_0^j
\right)
\leq
\beta_j
:=
\frac{\lfloor\alpha_j(n_j+1)\rfloor}{n_j+1}.
\label{eq:attainable-dual-null-control}
\end{equation}
\end{theorem}

The floor counts the ranks that can pass: \(\beta_j\leq\alpha_j\), with no passes when calibration is too small. Every incompatible selection belongs to exactly one failure type, \(H_0:=\{\widehat h\notin\mathcal A_\epsilon(O,\mathcal Q)\}=H_0^V\mathbin{\dot\cup}H_0^S\), where \(\dot\cup\) denotes disjoint union. Let \(\pi_j:=\Pr(H_0^j\mid H_0)\) be each type's proportion among incompatible selections, so \(\pi_V+\pi_S=1\). The gatewise bounds give
\begin{equation}
\Pr\!\left(\mathsf{Commit}\mid H_0\right)
\leq
\pi_V\beta_V+\pi_S\beta_S
\leq
\max\{\beta_V,\beta_S\}.
\label{eq:composite-inadequate-commitment-control}
\end{equation}
The probability of a commitment conditional on an incompatible selection is capped at \(\alpha\) when both levels are at most \(\alpha\).

\paragraph{Calibration follows the pipeline and its null.}
A stopping rule is needed for candidate expansion or revision, since unlimited revision raises the risk of false acceptance under reused calibration, and calibration must be consistent with the same revision and stopping rules. Under Lemma~\ref{lem:pipeline-transfer}'s conditions, reusing the threshold bounds the failure pass rate by \(\min\{1,\beta_n+d_+\}\). Here \(\beta_n\) is the attainable level from the \(n\) source calibration incidents, and \(d_+\) is the largest increase, over score cutoffs, in the probability that a failure passes once the procedure changes. If the distribution of failure scores is stable, then \(d_+=0\). If the change makes failures more aligned with evidence, the bound grows (Appendix~\ref{app:pipeline-transfer}; \citealp{barber2023beyond}). Section~\ref{sec:exp-power} tests this effect under adaptive search. Calibration must also match the failure type. A cutoff borrowed from the other failure type can withhold more compatible selections or increase false acceptance enough to exceed the level (Proposition~\ref{prop:null-matched}, Appendix~\ref{app:null-matched-proof}).

\paragraph{Stages I--III: proposal and evidence jointly determine power.}
Besides controlling wrong commitment, we also care about how often compatible selections can be accepted. This requires the proposer to supply one supported by the evidence. Let \(\gamma_{\mathrm a}\) be the probability of an adequate space, \(\gamma_{\mathrm s}\) be the probability of a compatible selection given adequacy, and \(\gamma_{\mathrm{prop}}=\gamma_{\mathrm a}\gamma_{\mathrm s}\) be their product. Let \(F(O)\) be the evidence available at commitment, with distributions \(P_1^F\) and \(P_0^F\) under compatible and incompatible selection (Appendix~\ref{app:operating-notation}).

\begin{proposition}[Proposal--verification operating region]
\label{thm:operating-region}
Let \(\beta\) be the maximum permitted commitment probability conditional on an incompatible selection, and \(\Phi_\beta\) the set of possibly randomized commitment rules \(\varphi(F)\in[0,1]\) with \(\mathbb E_{P_0^F}[\varphi(F)]\leq\beta\). Let \(\mathcal C_F(\beta)\) be the largest retention among them, attained by a Neyman--Pearson likelihood-ratio rule. Then
\begin{equation}
\begin{gathered}
\mathcal C_F(\beta):=\sup_{\varphi\in\Phi_\beta}\mathbb E_{P_1^F}[\varphi(F)]
\;\leq\;\min\!\left\{1,\beta+\operatorname{TV}(P_1^F,P_0^F)\right\},\\
\sup_{\varphi\in\Phi_\beta}\Pr\!\left(\widehat h\in\mathcal A_\epsilon(O,\mathcal Q),\mathsf{Commit}_{\varphi}\right)=\gamma_{\mathrm{prop}}\,\mathcal C_F(\beta).
\end{gathered}
\label{eq:proposal-verification-region}
\end{equation}
\end{proposition}

\textbf{Meaning.} The proposer selects a compatible candidate
with probability \(\gamma_{\mathrm{prop}}\); a verifier retains
at most a fraction \(\mathcal C_F(\beta)\) of these while accepting
at most a \(\beta\) fraction of incompatible selections.
Thus its false-refusal rate is at least \(1-\mathcal C_F(\beta)\).
Total variation \(\operatorname{TV}\) measures evidence separation
between compatible and incompatible selections; identical
evidence laws limit every rule's retention to at most \(\beta\).
The likelihood-ratio optimum is classical \citep{neyman1933efficient}.
Improved localization requires query outcomes with different
conditional laws under the unresolved candidates
(Corollary~\ref{cor:indistinguishability}, Appendix~\ref{app:proofs}).
\textbf{Lemma~\ref{lem:query-value}} quantifies the ideal value
of additional evidence. For a fixed task, incident distribution,
and selection, adding \(W\) gives \(F^+=(F,W)\) and gain
\(\gamma_{\mathrm{prop}}[\mathcal C_{F^+}(\beta)-\mathcal C_F(\beta)]\geq0\)
at the same error budget \citep{blackwell1953experiments}.
The gain is zero if the query's conditional law given existing
evidence is identical under compatible and incompatible selections.

\paragraph{Stage III: the space verdict guides repair and recovery.}
The \emph{failure-matched} repair revises an inadequate space
and queries an adequate one. We compare one-repair policies
with shared early stopping and identical downstream rules
for each branch, including terminal verification.
Appendix~\ref{app:repair-identification-proof} extends
the comparison to policy-specific terminal gates,
as used in the trial.
Let \(\beta_V\) be the routing gate's attainable level,
\(w_V:=\Pr(H_0^V)\), \(w_A:=1-w_V\), and
\(\phi_V:=\Pr(p_V>\alpha_V\mid(H_0^V)^c)\),
the space gate's false-rejection rate on adequate
initial spaces.
Let \(Y_{\mathrm R},Y_{\mathrm Q},Y_{\mathrm{route}}\in\{0,1\}\)
indicate correct commitment under revision, querying, and
gate-based routing, respectively. Define the repair advantages
\(\Delta_V:=\mathbb E[Y_{\mathrm R}-Y_{\mathrm Q}\mid H_0^V]\)
and
\(\Delta_A:=\mathbb E[Y_{\mathrm Q}-Y_{\mathrm R}\mid(H_0^V)^c]\).

\begin{proposition}[Repair identification and routing value]
\label{prop:repair-identification}
Under Assumption~\ref{ass:pipeline-exchangeability}, suppose
querying adds evidence without changing the candidate space,
task, or which represented candidates are task-compatible.
Then (i) under \(H_0^V\), querying cannot yield a correct
commitment; (ii) an inadequate space escapes revision with
probability at most \(\beta_V\); (iii) the space verdict
disagrees with the initial adequacy status with probability
at most \(w_V\beta_V+w_A\phi_V\); and (iv) under the shared
branch rules above,
\begin{equation}
\begin{aligned}
&\mathbb E[Y_{\mathrm{route}}]
-\max\{\mathbb E[Y_{\mathrm R}],\mathbb E[Y_{\mathrm Q}]\}\\
&\qquad\geq
\min\{w_V\Delta_V,w_A\Delta_A\}
-w_V\beta_V-w_A\phi_V .
\end{aligned}
\label{eq:routing-value-bound}
\end{equation}
\end{proposition}
Routing therefore beats the best fixed repair when the
benefit of matching repairs to space adequacy exceeds the
bound on routing mistakes. Calibration controls the
inadequate-space error, not the adequate-space
false-rejection rate \(\phi_V\) or repair effectiveness.
Appendix~\ref{app:repair-identification-proof} gives the
exact decomposition and an extension for policy-specific
terminal gates. The gold-chosen reference in
Section~\ref{sec:exp-resolution} additionally uses realized
repair outcomes and is not the failure-matched repair.

\paragraph{Stage IV: hypothesis-space and selection failures create distinct harm.}
Decision regret splits as \(R_D=R_V+R_S\): the best action supported by the space may be suboptimal, and selecting another action adds loss (Appendix~\ref{app:regret-definition}). This is an accounting identity, not a sensing-optimality theorem. Reranking cannot recover an unsupported action. The optional action guard instead checks that an action's estimated regret is at most \(\rho\) under every retained candidate; an actual-regret certificate additionally needs controlled action-conditional prediction error (Appendix~\ref{app:action-certificate}).

\paragraph{Candidate discrimination need not reveal inadequacy.}
Consider \(Y=\mathbf1\{U\leq\sigma(aX+bZ)\}\), with independent uniform noise and logistic \(\sigma\). Both candidates have \(b=0\) and differ only in \(a\in\{-2,2\}\). The task includes interventions on both \(X\) and \(Z\).
\begin{proposition}[A shared omission can remain invisible]
\label{prop:rev-restricted}
Compare an adequate population \(b=0\) with an inadequate population \(b\in\{-d,d\}\), equally likely, where \(d>0\). With total-variation discrepancy and \(\epsilon<\sigma(d)-1/2\), the latter spaces are inadequate. If \(a\) and initial information have the same joint law across populations, every finite-horizon adaptive policy restricted to \(\operatorname{do}(X=x,Z=0)\) has identical transcript laws in the two populations. Consequently, \(\Pr(\mathsf{Commit}\mid H_0^V)\leq\alpha_V\) implies \(\Pr(\text{correct commitment}\mid(H_0^V)^c)\leq\alpha_V\).
\end{proposition}
Changing \(X\) can distinguish the represented candidates but not their shared missing \(Z\) effect. Repeated responses to \(\operatorname{do}(X=0,Z=1)\) can expose it (proof and illustration: Appendix~\ref{app:rev-causal}). This information limit applies equally to VoI and \CAVE{}.

\section{Experiments: detection, repair, and the bounds in practice}
\label{sec:experiments}
We test protection and repair. RCAEval evaluates protection under retrieval-produced omissions; controlled LLM trials evaluate revision/query routing. SCMs and physical and biological measurements examine evidence and calibration limits. Standard VoI comparisons isolate acquisition and verification. LiveClin tests clinical retrieval omissions and the available workflow's ability to resolve them.

\subsection{Settings, protocol, and metrics}
\label{sec:exp-setup}
Table~\ref{tab:settings} lists three kinds of evidence. \emph{Simulated mechanisms} (SCMs and the CLadder extension) supply exact failure labels and probes. SCM incidents ask which mechanism produced intervention responses; CLadder worlds ask which graph explains a story and its probed effects, with open 3B--32B proposers \citep{jin2023cladder,qwen2024qwen25}. \emph{Real measurements under controlled interventions} include light and wind tunnels, CRISPRi screens, and RCAEval microservices under injected faults \citep{gamella2025chamber,nadig2025transcriptome,pham2025rcaeval}. Targets are the generating intervention family or injected service; K562 separates policy selection from reported outcomes. \emph{Real clinical records} (LiveClin) provide published cases with recorded diagnoses \citep{wang2026liveclin}, testing retrieval omission and scorer limitations. Inadequacy in LiveClin and RCAEval arises from retrieval, not deliberate deletion. Controlled studies instead withhold the true mechanism or family while keeping its response; model-proposed spaces are examined separately (Appendix~\ref{app:proposer}). Compatibility follows the declared family, service, or diagnosis target (Appendices~\ref{app:experiments}, \ref{app:rev-real}, \ref{app:rb-rcaeval}). SCMs separate \emph{detectable} omissions, which fit no observed consequence, from \emph{indistinguishable} ones, which differ only on an unmeasured task query.

\begin{table}[!htb]
\centering\scriptsize
\caption{\footnotesize\textbf{Evaluation settings.} Scoring is frozen within each reported split. Original protocols are in Appendix~\ref{app:experiments}; the K562 audit uses archived scores and family-disjoint policy-selection folds (Appendix~\ref{app:rev-real}); RCAEval uses 40 overlapping fit/calibration/test splits (Appendix~\ref{app:rb-rcaeval}).}
\label{tab:settings}
\setlength{\tabcolsep}{4pt}
\resizebox{\ifdim\width>\linewidth\linewidth\else\width\fi}{!}{
\begin{tabular}{@{}llll@{}}
\toprule
Setting & Units & Proposer & Frozen scorer \\
\midrule
Controlled SCMs & 8,000 incidents per omission type & fit ranking over the library & squared response error \\
CLadder extension & 120 worlds; matched trial 240 & Qwen2.5-7B (3B--32B ladder) & squared residual of predicted effect \\
Light / wind tunnel & 29 / 21 families; 203 / 105 omitted roles & fit ranking; fingerprint retrieval & standardized sensor error \\
Jurkat / HepG2 screens & 720 / 360 units; 180 families each & fit ranking over families & multiscale profile discrepancy \\
LiveClin & 171 test, 167 calibration cases & MedCPT cross-encoder, top 10 & negative cross-encoder support \\
K562 utility audit & 1,800 roles; 180 families & archived family ranking & profile / macro scores \\
RCAEval & 360 incidents; 120 test per split & top-five anomaly retrieval & six-channel signature discrepancy \\
\bottomrule
\end{tabular}
}
\end{table}

\paragraph{Baselines and ablations.}
Table~\ref{tab:wrong-commitment} compares forced choice with verified workflows; repair studies compare revise, query, and routed policies. Table~\ref{tab:real-verification} distinguishes LiveClin's prediction-set conformal from RCAEval's pooled scalar failure test, evaluated at fixed selections and telemetry. Ablations vary scores and components (Appendix~\ref{app:comparators}); stronger routers and selectors appear in Appendices~\ref{app:rev-routers}, \ref{app:rb-plugin}.

\paragraph{Metrics.}
Wrong and Correct are the fractions of all test units,
noncommitments included, committed to incompatible and
compatible candidates, respectively; ``under omission''
restricts the units to inadequate spaces.
For LLM repair workflows, retention and recovery are
the fractions of initially compatible and incompatible
selections, respectively, that end in correct commitment.
Chamber recovery instead measures correct retrieval among
omitted roles, before commitment.
Verification-only retention conditions on the fixed
selection (Appendix~\ref{app:experiments}).
V and S acceptance are commitment rates within their respective failure populations. Total wrong commitment uses all test incidents as its denominator.

\subsection{Detection: verification limits wrong commitment under inadequacy}
\label{sec:exp-safety}

\begin{table}[!htb]
\begin{minipage}[c]{0.68\linewidth}
\centering\scriptsize
\setlength{\tabcolsep}{3.5pt}
\begin{tabular}{@{}lrrcc@{}}
\toprule
Setting & Units & Omission units & Forced choice & CAVEAT, both gates \\
\midrule
Light tunnel & 638 & 203 (32\%) & 71.2\% [67.1, 75.2] & 0.5\% [0.0, 1.4] \\
Wind tunnel & 336 & 105 (31\%) & 49.1\% [46.1, 52.1] & 0.3\% [0.0, 0.9] \\
Jurkat & 720 & 360 (50\%) & 83.9\% [80.7, 86.8] & 1.1\% [0.3, 2.2] \\
HepG2 & 360 & 180 (50\%) & 75.3\% [71.7, 78.9] & 1.7\% [0.3, 3.6] \\
LiveClin & 171 & 133 (78\%) & 93.6\% [88.8, 96.7] & 0.0\% [0.0, 2.1] \\
CLadder & 120 & 60 (50\%) & 75.8\% [67.2, 83.2] & 0.8\% [0.0, 4.6] \\
Matched trial, 7B & 240 & 122 (51\%) & 76.2\% [70.5, 81.2] & 1.7\% [0.6, 4.2] \\
Matched trial, 14B & 240 & 122 (51\%) & 67.9\% [61.8, 73.5] & 2.1\% [0.9, 4.8] \\
SCM, detectable & 8,000 & 8,000 (100\%) & 100.0\% & 0.0\% [0.0, 0.05] \\
SCM, indistinguishable & 8,000 & 8,000 (100\%) & 100.0\% & 0.48\% [0.34, 0.65] \\
\bottomrule
\end{tabular}
\end{minipage}\hfill
\begin{minipage}[c]{0.30\linewidth}
\caption{\footnotesize
\textbf{Primary forced-choice versus verified workflows.}
Omission units lack task-compatible candidates,
so commitment is wrong. Rates use all test units; 95\% intervals
are archived (Wilson for the matched trial).
Chamber compares three-sensor forced choice with
all-sensor verification; LLM workflows include repair.
Sources: Appendix~\ref{app:comparators},
Table~\ref{tab:controlled-results}; verification-rule comparisons:
Table~\ref{tab:real-verification}.}
\label{tab:wrong-commitment}
\end{minipage}
\end{table}

\paragraph{Finding 1: forced choice pays for inadequacy; verification limits wrong commitment.}
Table~\ref{tab:wrong-commitment} compares forced choice with verified workflows. Omissions range from about a third in the chambers to 78\% on LiveClin. Forced choice is wrong on every omission, reaching 49--94\% wrong commitment across all units in the listed real-data settings. Omissions account for \InadShareMin--\InadShareMax\% of these errors. With \CAVE{}, wrong commitment falls to 0--2\% in these primary comparisons. At the tested operating points, LiveClin margin, entropy, and one-score gates commit wrongly in 8--28 of 171 cases, whereas \CAVE{} and ordinary conformal commit wrongly in none (Table~\ref{tab:clinical-main}A). In the SCMs, no detectable omission passes the space gate. Among the indistinguishable omissions 20.2\% pass it, but only 0.48\% are wrongly committed because the selection gate withholds the rest. The test panel mixes both kinds equally, giving an observed space-gate pass rate of 10.1\% at nominal 10\%.

\begin{table}[!htb]
\begin{minipage}[t]{0.50\linewidth}
\vspace{0pt}
\centering\small
\setlength{\tabcolsep}{2.5pt}
\begin{tabular}{lrrrr}
\toprule
Model & CAVEAT & Revise & Query & Random \\
\midrule
Qwen 3B & 79/1 & 53/2 & 73/3 & 61/2 \\
Qwen 7B & 100/1 & 57/1 & 90/5 & 70/5 \\
Qwen 14B & 123/2 & 77/2 & 109/4 & 95/3 \\
Qwen 32B & 131/5 & 84/4 & 111/5 & 100/5 \\
Phi-3.5 & 86/2 & 61/2 & 75/5 & 69/4 \\
OLMo-2 & 51/3 & 44/3 & 42/6 & 50/5 \\
\bottomrule
\end{tabular}

\end{minipage}\hfill
\begin{minipage}[t]{0.48\linewidth}
\vspace{0pt}
\caption{\footnotesize
\textbf{Routing when revision can fail.}
Correct/wrong commitment counts out of 240 worlds at .50
compatible-candidate supply probability. Revise and Query
always choose that repair; Random chooses between them.
Policies share one repair opportunity and receive matched
terminal calibration at .10/.10.
All models share the worlds; inference settings are in
Appendix~\ref{app:imperfect-repair}, and full supply curves
are in Figure~\ref{fig:imperfect-supply}.
}
\label{tab:imperfect-repair}
\end{minipage}
\end{table}

\subsection{Repair: recovery where the evidence allows}
\label{sec:exp-resolution}
\begin{figure}[!htb]
\begin{minipage}[c]{0.60\linewidth}
\centering
\includegraphics[width=\linewidth]{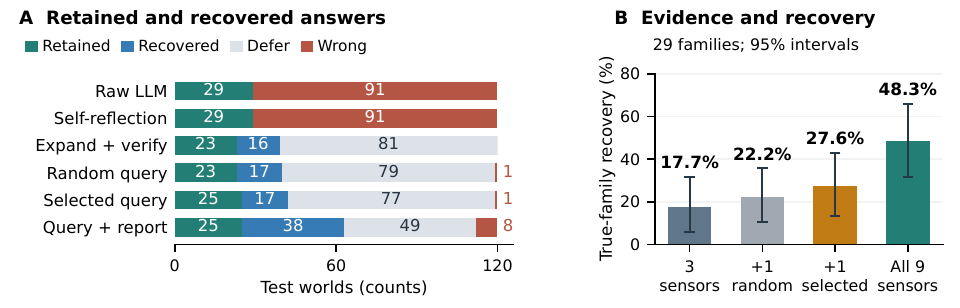}
\end{minipage}\hfill
\begin{minipage}[c]{0.37\linewidth}
\caption{\footnotesize\textbf{CLadder feedback and Chamber recovery.} A (CLadder): 120 worlds. Retained: the proposer's original correct choice is kept; recovered: a wrong choice is corrected by the repair. Query arms use 0.81 extra probes on average. B (Chamber): light tunnel, 203 omitted roles in 29 families; omitted families recovered with three sensors, one more sensor chosen at random or by \CAVE{}, or all nine.}
\label{fig:feedback-main}
\end{minipage}
\end{figure}

\paragraph{Finding 2: the space gate guides the repair, and both gates verify the result.}
In the controlled 120-world CLadder experiment, the 7B
model's self-reflection changes neither retained answers
nor wrong commitments (Figure~\ref{fig:feedback-main}A).
Raw errors remain frequent across 3B--32B models
(Appendix~\ref{app:llm-protocol}). Revision instead supplies
missing candidates, and queried evidence helps resolve
alternatives. \CAVE{} reaches 42 correct commitments,
comprising 25 retained and 17 recovered answers, with
one wrong against 91 wrong under raw forced choice
(Appendices~\ref{app:comparators}, \ref{app:proposer}).

We test Proposition~\ref{prop:repair-identification}'s routing benefit
against always revising, always querying, and random
repair on 240 new worlds, controlling candidate
supply and separating probes. Policies share initial
evidence, one repair opportunity, and at most one extra
model call. Routing yields 20 and 30 more correct commitments than
the stronger fixed repair at 7B and 14B, and stays five and
seven below the gold-chosen reference. Wrong commitments
match the fixed repairs; versus random repair, routing adds
one at 7B and none at 14B
(Tables~\ref{tab:repair-choice}--\ref{tab:matched-repair}).
The space-verdict audit is reported in
Appendix~\ref{app:matched-routing}.

To test imperfect repair on a fresh 240-world panel, we vary
the probability that revision supplies a compatible candidate,
recalibrating each policy for each condition.
At 50\% supply probability, routing adds 6--20 correct
commitments over the stronger fixed repair across
Qwen 3B--32B (Table~\ref{tab:imperfect-repair}).
For 7B, its gain over random repair is 12.5 percentage points
[7.9, 17.5] (95\% paired story-cluster interval).
Phi also improves over random repair, while OLMo is nearly
tied (51 versus 50 correct). At full supply, a post-hoc audit finds the
unique discrepancy minimizer task-compatible in 178 of 240 routed
worlds for every reasoner, versus 54--147 compatible LLM selections.
Recovery also depends on evidence-supported selection
(Appendix~\ref{app:imperfect-repair}).
Calibrated reselection and learned-router comparisons are reported in Appendix~\ref{app:rev-routers}.

Additional sensors improve light-tunnel recovery (Figure~\ref{fig:feedback-main}B), but the sealed wind-tunnel
study fails its prespecified recovery and query-utility criteria (Appendix~\ref{app:wind-tunnel}). On the light-tunnel panel, selected queries do not significantly improve recovery over random queries (Figure~\ref{fig:feedback-main}B, Table~\ref{tab:chamber-main}A).

\subsection{Useful commitment: evidence, calibration, and risk budgets}
\label{sec:exp-power}

\begin{table}[!htb]
\scriptsize\setlength{\tabcolsep}{3pt}
\caption{\footnotesize\textbf{Verification with retrieval-produced omissions.} A: sealed LiveClin counts; exact 95\% intervals and outputs in Appendix~\ref{app:rb-clinical-followup}. B: RCAEval means per 120 test incidents, over 40 overlapping splits of 360 injected-fault incidents. V/S are within-failure percentages. Pooled is a scalar failure test, distinct from A's prediction-set conformal. Fixed levels; curves in Figure~\ref{fig:rb-rcaeval-curves}.}
\label{tab:clinical-main}\label{tab:real-verification}
\begin{minipage}[t]{.47\linewidth}\vspace{0pt}\centering
\begin{tabular}{@{}lrr@{}}
\toprule
\multicolumn{3}{@{}l}{\textbf{A. LiveClin: counts / 171}} \\
Policy & Correct & Wrong \\
\midrule
Forced, initial evidence & 11 & 160 \\
Forced, full evidence & 12 & 159 \\
Margin abstention & 4 & 28 \\
Entropy abstention & 5 & 28 \\
One-score gate & 1 & 8 \\
Ordinary conformal & 2 & 0 \\
\textbf{CAVEAT} & 1 & 0 \\
\bottomrule
\end{tabular}
\end{minipage}\hfill
\begin{minipage}[t]{.51\linewidth}\vspace{0pt}\centering
\begin{tabular}{@{}lrrrr@{}}
\toprule
\multicolumn{5}{@{}l}{\textbf{B. RCAEval: mean counts / 120}} \\
Rule & Correct & Wrong & V (\%) & S (\%) \\
\midrule
Pooled .05 & 16.13 & 1.28 & 8.32 & 1.82 \\
Pooled .10 & 27.85 & 2.38 & 16.22 & 2.87 \\
Dual .10/.30 & 28.38 & 1.73 & 7.74 & 5.67 \\
Pooled .30 + space .10 & 27.80 & 1.93 & 7.74 & 7.05 \\
\bottomrule
\end{tabular}
\end{minipage}

\end{table}

\paragraph{Finding 3: useful commitment depends on evidence and the protection target.}
On RCAEval, dual $(.10,.30)$ lowers V acceptance versus pooled .10 at similar correct yield, with higher S acceptance (Table~\ref{tab:real-verification}B). Against pooled .05, dual releases about 76\% more correct commitments at comparable observed inadequacy risk. A pooled-plus-space rule is close to dual. At comparable observed V acceptance, dual .10/.30 has higher S acceptance and total wrong commitment than pooled .05 (Table~\ref{tab:rcaeval-three-way}, Figure~\ref{fig:rb-rcaeval-curves}).

Under LiveClin's tested clinical scorer, \CAVE{} withholds almost every exact commitment, returning uncertainty sets or standard hierarchical conformal directions (Appendix~\ref{app:rb-clinical-followup}). Even adding the missing diagnosis produces no exact singleton under this scorer (Appendix~\ref{app:liveclin-recovery}). The audits identify weak score separation as one bottleneck to exact commitment under the tested workflow (Appendices~\ref{app:rev-real}, \ref{app:liveclin-recovery}).

\paragraph{Finding 4: calibration, \(\alpha\), and the gate statistics govern correct commitment.}
In the exposed K562 sweep, increasing \(\alpha\) from .05 to .20
raises correct commitment from 11.6\% to 30.8\% and wrong
commitment under omission from 2.6\% to 17.2\%.
\CAVE{} exceeds matched dense-neighbor baselines (Figure~\ref{fig:level}).
Outcome-held-out selection at a 10\% development error budget
gives 12.76\% correct/10.05\% wrong versus 8.85\%/11.95\% for the selected baseline;
realized errors differ and gains are not uniform under isolated
decoys (Table~\ref{tab:rb-k562-heldout}). A learned space score
improves retention at fixed levels in fresh simulation
(Table~\ref{tab:fresh-power}). Reusing a pre-search cutoff instead
raises wrong commitment from 10.4\% to 43.7\% in the adaptive SCM
(bounds in Table~\ref{tab:bounds}).

\paragraph{Failure-specific protection within VoI workflows.}
With expanded-model VoI acquisition and a learned scalar fixed,
separate calibration reduces V acceptance from 12.60\% to 9.92\%,
while correct commitment changes from 72.37\% to 72.27\%, in the
less-inadequacy setting. Across six fixed-score workflows, the
typed learned router's S acceptance falls from 31.62\% to 9.27\%
in the inadequacy-dominated setting (yield trade-offs and
calibration shortages in Appendix~\ref{app:rb-plugin}).

With heterogeneous SCM queries, screen-first yields 41.28\% correct/3.96\% wrong commitments using 1.80 queries, versus 5.07\%/5.07\% and one query for non-adaptive closed-candidate greedy EVSI (all eight conditions and costs in Table~\ref{tab:rb-acquisition-extension}). Its screening query can expose a shared omission despite zero closed-model EVSI. Expanded-model VoI values this evidence and performs strongly in sequential tests (Appendix~\ref{app:rev-sensing}).

\paragraph{Finding 5: the action guard controls excess loss.}
Among 86,400 factorial SCM incidents, forced action exceeds regret tolerance \(\rho\) 10,780 times (12.5\%). The guard releases 1,332 actions, none exceeding \(\rho\), including 610 with two retained candidates (Equation~\eqref{eq:action-authorization}, Appendix~\ref{app:action-certificate}, Table~\ref{tab:controlled-results}). Some safe actions are withheld; larger \(\alpha\) or \(\rho\) releases more under looser guarantees.

\section{Impact, limitations, and conclusion}
\label{sec:limitations}

\CAVE{} couples separately calibrated verification to revision and querying, with standard VoI available for acquisition. Separate gates improve correct yield on RCAEval at comparable observed inadequacy risk. Under imperfect candidate supply, routing improves Qwen and Phi recovery, while OLMo remains near random repair. Our analysis characterizes when repair benefits outweigh routing errors. The LiveClin audits identify weak score separation as a bottleneck to useful commitment.
Guarantees require representative historical failures and recalibration under shift \citep{barber2023beyond}. Few physical families, retrospective cases, injected faults, and controlled LLM candidate supply and probes limit generalization (Appendix~\ref{app:limitations}). Diagnostic systems should test their hypothesis space before trusting its ranking.

\clearpage
\section*{AI use statement}
Generative AI tools (Anthropic Claude and OpenAI Codex) assisted with writing polish, prototyping code for experimental design, and debugging. We also used these tools as critical readers
to help check and simplify our theorem proofs. The authors made all final research decisions, checked citations, and reported values against primary sources and frozen archives, reviewed all AI-assisted text, code, and mathematics, and take responsibility for the final content.

\section*{Ethics statement}
LiveClin consists of published case reports released under a CC-BY-NC-SA license; no patient contact or clinical deployment is involved, and the study is a retrospective benchmark stress test, not clinical validation or medical advice. The CRISPRi screens and Causal Chamber data are public. \CAVE{} withholds rather than issues causal commitments when its tests fail; a deployment that removed the calibration or exchangeability conditions of Section~\ref{sec:method-verification} would forfeit the guarantee.

\section*{Reproducibility statement}
The appendices describe the experimental protocols, calibration
procedures, and additional results. This arXiv submission does
not include the reference implementation, frozen result archives,
or reproduction scripts.
Any change to the candidate generator, prompt, retrieval depth,
discrepancy score, query rule, or tie-breaking convention defines
a new pipeline and requires fresh calibration.

\bibliography{references,revision_20261108/references_additions,revision_20261111/references_additions}
\bibliographystyle{iclr2027_conference}


\appendix

\section{Proofs}
\label{app:proofs}

\subsection{Proof of Theorem~\ref{thm:dual-null-control}}
Fix \(j\in\{V,S\}\) and suppose the test incident is a
failure of type \(j\). Under
Assumption~\ref{ass:pipeline-exchangeability}, its score
and the \(n_j\) calibration scores are exchangeable.
Assign independent \(\mathrm{Uniform}(0,1)\) auxiliary
variables to all scores, independently of the scores,
and use them to break ties. The resulting test rank
\(R\) is uniform on \(\{1,\ldots,n_j+1\}\).
The weak rank used by \CAVE{} places the test score
at the end of its tie block, so
\(p_j(O)\geq R/(n_j+1)\). Therefore,
\[
\Pr(p_j(O)\leq\alpha_j\mid H_0^j)
\leq
\Pr\!\left(
R\leq\lfloor\alpha_j(n_j+1)\rfloor
\mid H_0^j
\right)
=
\frac{\lfloor\alpha_j(n_j+1)\rfloor}{n_j+1}
=\beta_j.
\]
The auxiliary variables are used only in the proof;
the implemented weak rank remains deterministic
and conservative under ties.

\paragraph{Composite consequence.}
Let \(E\) be the commitment event. By Algorithm~1 (Appendix~\ref{app:formal-policy}), commitment requires both gates to pass, so \(E\subseteq\{p_V\leq\alpha_V\}\) under \(H_0^V\) and \(E\subseteq\{p_S\leq\alpha_S\}\) under \(H_0^S\). The bound above then gives \(\Pr(E\mid H_0^V)\leq\beta_V\) and \(\Pr(E\mid H_0^S)\leq\beta_S\). Since every incompatible selection belongs to exactly one of \(H_0^V\) and \(H_0^S\), the law of total probability gives Equation~\eqref{eq:composite-inadequate-commitment-control}, and multiplying by \(\Pr(H_0)\) gives \(\Pr(\mathsf{Commit},H_0)\leq\Pr(H_0)\cdot\max\{\beta_V,\beta_S\}\).

\subsection{Null-matched calibration (Proposition~\ref{prop:null-matched})}
\label{app:null-matched-proof}
The selection gate needs its own bank of past selection failures, which are scarcer than space failures. One might be tempted to calibrate the selection threshold on the space-failure bank instead, so that both gates share one population. Proposition~\ref{prop:null-matched} shows that this shortcut carries no guarantee. Depending on where the borrowed threshold falls, it either refuses compatible selections it should accept or lets the level be exceeded, and Appendix~\ref{app:comparators} observes both outcomes on the chambers. This is why \CAVE{} calibrates each gate on its own failures.

We now state the proposition and its proof. Write \(M_S(O):=-A_S(O)\) for the selection margin oriented so that larger values support the selected candidate; it is positive when the selection fits better than its best alternative and negative when it fits worse. The gate passes when \(M_S\) exceeds a threshold. Call \(t_m\) the threshold calibrated on selection failures and \(t_b\) the one borrowed from space failures.
\begin{proposition}[Null-matched calibration]
\label{prop:null-matched}
Let \(P_0^S\) be the law of \(M_S\) under \(H_0^S\), and \(P_1\) its law under compatible selection, and write \(r_m=P_0^S(M_S>t_m)\) for the risk of the matched threshold. If \(t_b\geq t_m\), borrowing cannot increase risk and decreases power by \(P_1(t_m<M_S\leq t_b)\). If \(t_b<t_m\), its risk is \(r_m+P_0^S(t_b<M_S\leq t_m)\), which exceeds \(\alpha\) exactly when the added mass exceeds \(\alpha-r_m\).
\end{proposition}
\emph{Proof.} The gate accepts on \(\{M_S>t\}\). If \(t_b\geq t_m\), the borrowed acceptance event is a subset of the matched one and their difference is the strip \(\{t_m<M_S\leq t_b\}\). If \(t_b<t_m\), the borrowed event is the disjoint union of the matched one and the strip \(\{t_b<M_S\leq t_m\}\). Taking probabilities under \(P_1\) and \(P_0^S\) gives the two statements. For data-dependent thresholds the identities hold conditional on the calibration data and can be averaged. Theorem~\ref{thm:dual-null-control} is a marginal bound, so ties or conservative calibration do not justify replacing \(r_m\) by \(\alpha\).

\subsection{Calibration transfer for a frozen gate}
\label{app:pipeline-transfer}
A threshold is calibrated on the failure scores of one pipeline. Revision, adaptive search, or any other change to the pipeline changes the law of those scores, and recalibrating after every change is costly. Thus, the question is what happens if we reuse a threshold without any adjustment to the change. Lemma~\ref{lem:pipeline-transfer} answers it for either gate under its own null. Unlike Theorem~\ref{thm:dual-null-control}, the lemma uses independent calibration and test sampling, with training and design choices held fixed.

We now state the lemma and its proof, and first fix the notation. The \emph{source} is the pipeline that supplied the calibration scores and the \emph{target} is the changed pipeline. Their failure scores and curves are
\begin{align*}
\text{source: } \{A_1,\ldots,A_n\}\ &\rightarrow\ F_{\mathcal P}(t)=\Pr_{\mathcal P}(A_j<t\mid H_0^j),\\
\text{target: } \{A'_1,A'_2,\ldots\}\ &\rightarrow\ F_{\mathcal P'}(t)=\Pr_{\mathcal P'}(A_j<t\mid H_0^j),
\end{align*}
where \(F(t)\) is the fraction of failures scoring below \(t\). The gate keeps the source threshold \(T=A_{(k)}\), the \(k\)th smallest source score, and passes a target score when it falls strictly below \(T\). Calibration gives $\mathbb E[F_{\mathcal P}(T)]\leq\beta_n$;
the target pass rate at threshold $T$ is
$F_{\mathcal P'}(T)$; and
\begin{equation*}
d_+=\sup_t\,[F_{\mathcal P'}(t)-F_{\mathcal P}(t)]_+
\end{equation*}
is the largest amount by which the target curve rises above the source curve at any \(t\), so the target pass rate exceeds the source pass rate by at most \(d_+\).

\begin{lemma}[Finite-sample calibration transfer]
\label{lem:pipeline-transfer}
Fix gate $j\in\{V,S\}$ and frozen pipelines $\mathcal P,\mathcal P'$ with strict null distribution functions $F_{\mathcal P}(t)=\Pr_{\mathcal P}(A_j<t\mid H_0^j)$ and $F_{\mathcal P'}(t)=\Pr_{\mathcal P'}(A_j<t\mid H_0^j)$. Let $A_1,\ldots,A_n$ be iid source-null calibration scores and $A'$ an independent target-null score. For $\alpha\in(0,1)$ set $k=\lfloor\alpha(n+1)\rfloor$, $\beta_n=k/(n+1)$, and $T=A_{(k)}$ if $k\geq1$, otherwise $T=-\infty$; the transferred strict gate passes when $A'<T$. With $[x]_+=\max(x,0)$ and $d_+=\sup_t[F_{\mathcal P'}(t)-F_{\mathcal P}(t)]_+$,
\begin{equation}
\Pr(A'<T)=\mathbb E F_{\mathcal P'}(T)=\mathbb E F_{\mathcal P}(T)+\mathbb E\!\left[F_{\mathcal P'}(T)-F_{\mathcal P}(T)\right]\leq\min\{1,\beta_n+d_+\}.
\label{eq:calibration-transfer-bound}
\end{equation}
In particular $F_{\mathcal P'}\leq F_{\mathcal P}$ preserves the source attainable level, and for a continuous source law $\mathbb E F_{\mathcal P}(T)=\beta_n$.
\end{lemma}
\emph{Proof.} The target score is independent of the calibration scores, so conditioning on the threshold $T$ gives $\Pr(A'<T)=\mathbb E F_{\mathcal P'}(T)$, the first equality. Adding and subtracting $F_{\mathcal P}(T)$ gives the second. For the first term, take an independent source-null score $A_0$; its strict rank among the $n+1$ exchangeable source scores gives $\mathbb E F_{\mathcal P}(T)=\Pr(A_0<T)\leq k/(n+1)=\beta_n$, with ties conservative and equality for a continuous law. For the second term, the difference of the two laws at any threshold is at most $d_+$ by definition. The bound is also at most one, and the $k=0$ gate never passes.

The expectation is over calibration and test, so a realized threshold need not have source pass probability at most $\alpha$. The directional discrepancy $d_+$ quantifies transfer of this fixed score and must itself be justified or estimated before it supports deployment. The result is a direct score-law comparison, complementary to conformal robustness under nonexchangeability \citep{barber2023beyond}, and for \CAVE{} it separates the two null score laws that revision or search can change. Stochastic dominance is equivalent to non-increase of risk at every deterministic threshold and is not necessary for one conservative threshold to stay safe. For example, with $F_{\mathcal P}(t)=t$ and $F_{\mathcal P'}(t)=\sqrt t$ on $[0,1]$, the threshold $t_\alpha=\alpha^2/4$ has target pass probability $\alpha/2\leq\alpha$ although $F_{\mathcal P'}>F_{\mathcal P}$ in the interior.

\paragraph{Search and the actual pass probability.}
Adaptive search is one way the score law changes. When a proposer searches over $M$ candidates and keeps the best-fitting one, the score that reaches the gate is the minimum of $M$ discrepancies, which passes more easily than any single one. For a fixed threshold $t$ and $M$ candidate discrepancies with source-null marginal law $F_{\mathcal P}$, writing $p=F_{\mathcal P}(t)$,
\begin{equation}
p\leq\Pr\!\left(\min_{m\leq M}A_m<t\right)\leq\min(1,Mp),
\label{eq:search-pass-bound}
\end{equation}
by inclusion of each candidate event and the union bound; independence gives $1-(1-p)^M$ and perfectly dependent copies give $p$. For a random threshold independent of the candidates these hold conditional on the threshold and are then averaged. For $M$ independent continuous source-law candidates and the $k$th-order threshold above,
\begin{equation}
\Pr\!\left(\min_{m\leq M}A_m<T\right)=1-\prod_{j=0}^{M-1}\frac{n+1-k+j}{n+1+j},
\label{eq:finite-search-pass}
\end{equation}
since $F_{\mathcal P}(T)\sim\operatorname{Beta}(k,n+1-k)$ for $k\geq1$ and its $M$th complementary moment gives the product (zero when $k=0$). This generally differs from substituting $\alpha$ into the fixed-threshold formula. The adaptive SCM selects candidates with correlated proposal scores and family-shared evidence, so its inflation illustrates a changed null score law rather than this independent-candidate case.

\subsection{Operating-region notation}
\label{app:operating-notation}
Correct commitment needs a compatible candidate in the space, its selection, and evidence that distinguishes it from an incompatible one. Define
\begin{equation}
\gamma_{\mathrm a}:=\Pr\!\left(\mathcal A_\epsilon(O,\mathcal Q)\neq\varnothing\right),\qquad
\gamma_{\mathrm s}:=\Pr\!\left(\widehat h\in\mathcal A_\epsilon(O,\mathcal Q)\,\middle|\,\mathcal A_\epsilon(O,\mathcal Q)\neq\varnothing\right),\qquad
\gamma_{\mathrm{prop}}:=\gamma_{\mathrm a}\gamma_{\mathrm s},
\label{eq:proposal-success-probabilities}
\end{equation}
and let \(F(O)\) be everything available to the verifier at commitment (dual scores, uncertainty set, acquired evidence), with
\begin{equation}
P_1^F:=\mathcal L\!\left(F(O)\,\middle|\,\widehat h\in\mathcal A_\epsilon(O,\mathcal Q)\right),\qquad
P_0^F:=\mathcal L\!\left(F(O)\,\middle|\,\widehat h\notin\mathcal A_\epsilon(O,\mathcal Q)\right),
\label{eq:verification-evidence-distributions}
\end{equation}
both conditioning events of positive probability; a rule's expectations under \(P_0^F\) and \(P_1^F\) are its false-commitment rate and retention. The optimization fixes task, selection, and population and varies only the commitment rule.

\subsection{Proof of Proposition~\ref{thm:operating-region}}
For any commitment rule \(\varphi\) measurable in the final verification statistic, \(\Pr(\widehat h\in\mathcal A_\epsilon(O,\mathcal Q),\mathsf{Commit}_\varphi)=\gamma_{\mathrm{prop}}\mathbb E_{P_1^F}[\varphi(F)]\); maximizing subject to \(\mathbb E_{P_0^F}[\varphi(F)]\leq\beta\) gives \(\gamma_{\mathrm{prop}}\mathcal C_F(\beta)\). For every rule \(0\leq\varphi\leq1\),
\begin{equation*}
\mathbb E_{P_1^F}[\varphi]
\;\leq\;\mathbb E_{P_0^F}[\varphi]+\operatorname{TV}(P_1^F,P_0^F)
\;\leq\;\beta+\operatorname{TV}(P_1^F,P_0^F),
\end{equation*}
where the first inequality is the variational form of total variation for functions bounded by one and the second is the constraint defining \(\Phi_\beta\); the left side is also at most one. The Neyman--Pearson lemma gives the likelihood-ratio-optimal rule, with boundary randomization when required.

\subsection{Corollary~\ref{cor:indistinguishability} and its proof}
\begin{corollary}[Localization requires separating evidence]
\label{cor:indistinguishability}
If \(P_h^{\mathcal Q}=P_{h'}^{\mathcal Q}\), the joint laws of the available query evidence under \(h\) and \(h'\),
no evidence-based rule can distinguish candidates
\(h\) and \(h'\) better than chance under equal priors.
A follow-up query \(q^+\) can improve localization
only if the conditional inequality below holds on
a set of observations of positive probability:
\begin{equation}
P_h^{\mathcal Q}=P_{h'}^{\mathcal Q},
\qquad
P_{h,q^+}(\cdot\mid O)
\neq
P_{h',q^+}(\cdot\mid O).
\label{eq:separating-query-condition}
\end{equation}
\end{corollary}
\emph{Proof.} If \(P_h^{\mathcal Q}=P_{h'}^{\mathcal Q}\), the evidence has the same law under both candidates, so under equal priors any rule forced to choose between them succeeds with probability at most \(1/2\). If the query outcome also has the same conditional law given the original evidence under both candidates, the joint laws remain equal; changing the information bound therefore requires different conditional laws on a set of positive probability, as in Equation~\eqref{eq:separating-query-condition}.

\subsection{Query value at a fixed commitment stage}
\label{app:query-value}
A measurement is useful when it changes what the decision rule can retain at the required error level; we measure that ideal value with the Neyman--Pearson power function of Proposition~\ref{thm:operating-region}, a binary comparison of experiments \citep{blackwell1953experiments}.

\begin{lemma}[Budget-specific value of evidence]
\label{lem:query-value}
Fix the task, incident distribution, selected hypothesis, and compatibility event $C=\{\widehat h\in\mathcal A_\epsilon(O,\mathcal Q)\}$ with $0<\Pr(C)=\gamma_{\mathrm{prop}}<1$. Let $F^+=(F,W)$ retain the original information and add the outcome $W$ of a prespecified query policy ($W$ may include the queried variable and policy randomization; all information spaces standard Borel). With the laws of $F,F^+$ under $C$ and $C^c$ and power functions as in Equation~\eqref{eq:proposal-verification-region},
\begin{equation}
\Delta_{\mathrm{query}}(\beta):=\gamma_{\mathrm{prop}}\left[\mathcal C_{F^+}(\beta)-\mathcal C_F(\beta)\right]\geq0
\label{eq:query-power-value}
\end{equation}
is the difference between optimal correct-commitment probabilities at false-commitment budget $\beta$. If a common conditional kernel $K(dw\mid f)$ generates $W$ given $F=f$ under both $C$ and $C^c$, then $\Delta_{\mathrm{query}}(\beta)=0$ for every $\beta$; identical marginal laws of $W$ alone are insufficient.
\end{lemma}
\emph{Proof.} Every rule based on $F$ is available with $F^+$ by ignoring $W$, so optimal power cannot decrease, and Proposition~\ref{thm:operating-region} gives Equation~\eqref{eq:query-power-value} because $C$ and $\gamma_{\mathrm{prop}}$ are fixed. Under a common kernel, any randomized rule $\varphi^+(f,w)$ induces $\bar\varphi(f)=\int\varphi^+(f,w)K(dw\mid f)$ with the same expectation under each selection state, so every attainable risk--power pair after querying is attainable before it.

This is an information benchmark, not a guarantee that a learner or finite-calibration gate attains the frontier; query cost and the consumer's response determine realized utility, and if revision changes the selected hypothesis, task, or population, the compatibility event must be redefined for that stage. Two finite examples fix the meaning. Equal marginals can conceal a separating measurement: under $C^c$ let $(F,W)$ be $(0,0)$ or $(1,1)$ with equal probability and under $C$ be $(0,1)$ or $(1,0)$; both marginals are fair bits in both states, so $\mathcal C_F(\beta)=\beta$, while the pair identifies the state, $\mathcal C_{F^+}(\beta)=1$. Total variation is not a budget-specific value: for $P_0=(1/2,1/2)$, $P_1=(3/4,1/4)$ and a query refining the first outcome into two, $P_0^+=(1/10,4/10,1/2)$, $P_1^+=(3/10,45/100,1/4)$, both pairs have total variation $1/4$, yet at $\beta=1/10$ likelihood-ratio ordering gives $\mathcal C_F(\beta)=3/20$ and $\mathcal C_{F^+}(\beta)=3/10$, so ideal correct commitment improves by $3\gamma_{\mathrm{prop}}/20$ at zero total-variation increment. 

\subsection{Action losses and regret decomposition}
\label{app:regret-definition}
Let \(\mathcal U\) be the action set, \(Y\) the outcome, and \(P_h^u,P_\star^u\) its laws after action \(u\) under candidate \(h\) and the operative mechanism. For harm \(\ell(u,Y)\), let \(J_h(u):=\mathbb E_{Y\sim P_h^u}[\ell(u,Y)]\) (predicted harm), \(J_\star(u):=\mathbb E_{Y\sim P_\star^u}[\ell(u,Y)]\) (population harm), and \(u_h\in\arg\min_uJ_h(u)\) (candidate-induced action), with \(J^\star:=\min_uJ_\star(u)\), \(J_{\mathcal H}^\star:=\min_{h\in\mathcal H(O)}J_\star(u_h)\), and \(J_{\mathrm{sel}}:=J_\star(u_{\widehat h})\).
\begin{proposition}[Hypothesis-space--selection regret decomposition]
\label{thm:regret-decomposition}
\(R_V:=J_{\mathcal H}^\star-J^\star\), \(R_S:=J_{\mathrm{sel}}-J_{\mathcal H}^\star\), and \(R_D:=J_{\mathrm{sel}}-J^\star=R_V+R_S\).

\end{proposition}
\emph{Proof.} Add and subtract \(J_{\mathcal H}^\star\).

\subsection{Proof of Proposition~\ref{prop:repair-identification}}
\label{app:repair-identification-proof}
All probabilities refer to the same initial incident
population as the routing calibration, not a subgroup
selected by a previous gate. Calibration randomness is
included in the probabilities where relevant.
The task and compatibility criterion are fixed; querying
adds evidence but leaves the represented candidates and
their task compatibility unchanged. Let
\[
\mathsf B:=\mathbf1\{p_V>\alpha_V\},\qquad
e_V:=\Pr(\mathsf B=0\mid H_0^V).
\]
Thus \(\mathsf B=1\) is the revision verdict and
\(\phi_V=\Pr(\mathsf B=1\mid(H_0^V)^c)\).
The attainable level \(\beta_V\) belongs to this routing
gate, not a terminal gate.

(i) Under \(H_0^V\), no represented candidate is
task-compatible. Querying cannot change this, so
\(Y_{\mathrm Q}=0\) on \(H_0^V\). This does not assert a
terminal error bound conditional on the initial-inadequate,
query-selected subgroup.

(ii) Escaping revision requires \(p_V\leq\alpha_V\).
Theorem~\ref{thm:dual-null-control} therefore gives
\(e_V\leq\beta_V\).

(iii) The disagreement event is
\(\{H_0^V,\mathsf B=0\}\cup\{(H_0^V)^c,\mathsf B=1\}\).
Its probability is
\[
w_V e_V+w_A\phi_V
\leq w_V\beta_V+w_A\phi_V.
\]
This is an initial-population bound. Restricting attention
to incidents that reach repair would require a guarantee
for that restricted population.

(iv) Couple the policies so that the same repair on the
same incident has the same supplier or query outcome,
downstream selection, terminal verification, and
randomness. On incidents stopped by the common
early-stopping rule, set all policy outcomes to that
common outcome. Otherwise, gate-based routing has outcome
\[
Y_{\mathrm{route}}
=\mathsf B Y_{\mathrm R}+(1-\mathsf B)Y_{\mathrm Q}.
\]
Define the failure-matched outcome by
\[
Y_{\mathrm{match}}
=\mathbf1_{H_0^V}Y_{\mathrm R}
+\mathbf1_{(H_0^V)^c}Y_{\mathrm Q}.
\]
Then
\[
\mathbb E[Y_{\mathrm{match}}]-\mathbb E[Y_{\mathrm R}]
=w_A\Delta_A,\qquad
\mathbb E[Y_{\mathrm{match}}]-\mathbb E[Y_{\mathrm Q}]
=w_V\Delta_V.
\]
Let
\[
L_{\mathrm{route}}
:=
\mathbb E\!\left[
(\mathbf1_{H_0^V}-\mathsf B)
(Y_{\mathrm R}-Y_{\mathrm Q})
\right].
\]
This is the signed shortfall
\(\mathbb E[Y_{\mathrm{match}}]-\mathbb E[Y_{\mathrm{route}}]\).
It need not be nonnegative: the failure-matched repair
knows the adequacy status, not which branch succeeds in
each incident. Subtraction gives the exact identity
\begin{equation}
\begin{aligned}
&\mathbb E[Y_{\mathrm{route}}]
-\max\{\mathbb E[Y_{\mathrm R}],\mathbb E[Y_{\mathrm Q}]\}\\
&\qquad=
\min\{w_V\Delta_V,w_A\Delta_A\}-L_{\mathrm{route}}.
\end{aligned}
\label{eq:routing-value-identity}
\end{equation}
The integrand defining \(L_{\mathrm{route}}\) is zero
when the verdict agrees with adequacy and is at most one
otherwise. Hence
\[
L_{\mathrm{route}}
\leq w_V e_V+w_A\phi_V
\leq w_V\beta_V+w_A\phi_V,
\]
which proves Equation~\eqref{eq:routing-value-bound}.
No independence between the verdict and repair outcomes
is needed. A positive right-hand side is sufficient for
superiority over both fixed repairs; a nonpositive one
does not establish that routing is worse.
The conditional repair advantages are defined when their
conditioning events have positive probability; a
zero-probability type contributes zero to all weighted
expressions.

\paragraph{Policy-specific terminal verification.}
If the routed policy has a different terminal gate, write
\(Y_{\mathrm{route}}^{\mathrm{actual}}\) for its outcome and
retain \(Y_{\mathrm{route}}\) for the shared-branch
construction above. Define
\[
\eta_{\mathrm{term}}
:=\mathbb E[Y_{\mathrm{route}}^{\mathrm{actual}}
            -Y_{\mathrm{route}}],
\qquad
\kappa_{\mathrm{term}}
:=\Pr(Y_{\mathrm{route}}^{\mathrm{actual}}
       \neq Y_{\mathrm{route}}).
\]
Since the outcomes are binary,
\(\lvert\eta_{\mathrm{term}}\rvert\leq\kappa_{\mathrm{term}}\).
The exact identity becomes
\begin{equation}
\begin{aligned}
&\mathbb E[Y_{\mathrm{route}}^{\mathrm{actual}}]
-\max\{\mathbb E[Y_{\mathrm R}],\mathbb E[Y_{\mathrm Q}]\}\\
&\qquad=
\min\{w_V\Delta_V,w_A\Delta_A\}
-L_{\mathrm{route}}+\eta_{\mathrm{term}},
\end{aligned}
\label{eq:routing-value-terminal}
\end{equation}
and the lower bound in
Equation~\eqref{eq:routing-value-bound} decreases by at
most \(\kappa_{\mathrm{term}}\).
This separates routing losses from differences in terminal
acceptance. The interpretation as a terminal-gate
difference requires identical selected branches and
terminal model outputs; otherwise the discrepancy includes
those changes too.
The gold-chosen experimental reference uses realized
branch outcomes and may also use policy-specific terminal
gates. It is not the failure-matched comparator in this
proof.

\subsection{A total-variation action certificate}
\label{app:action-certificate}
Suppose \(0\leq\ell(u,Y)\leq B\) and let \(d_h:=\sup_{u\in\mathcal U}\operatorname{TV}(P_h^u,P_\star^u)\). If \(|\widehat d_h-d_h|\leq r\) simultaneously for all represented candidates with probability at least \(1-\delta\), then on this event
\begin{equation}
J_\star(u_h)-J^\star\leq 2B d_h\leq 2B(\widehat d_h+r),
\label{eq:action-regret-certificate}
\end{equation}
because for \(u^\star\in\arg\min_uJ_\star(u)\),
\begin{equation*}
J_\star(u_h)-J_\star(u^\star)
\;\leq\;\bigl|J_\star(u_h)-J_h(u_h)\bigr|+\bigl(J_h(u_h)-J_h(u^\star)\bigr)+\bigl|J_h(u^\star)-J_\star(u^\star)\bigr|
\;\leq\;2Bd_h,
\end{equation*}
where the middle term is nonpositive because \(u_h\) minimizes \(J_h\), and each absolute term is at most \(Bd_h\) since the loss is bounded by \(B\). Thus \(2B(\widehat d_h+r)\leq\rho\) certifies regret at most \(\rho\) (any simultaneously valid bound may replace it in Equation~\eqref{eq:action-authorization}). For a shared action \(u\) with \(|\widehat J_h(v)-J_h(v)|\leq\eta\) uniformly over feasible actions and retained candidates, estimated regret at most \(\rho\) under every retained candidate gives \(J_\star(u)-J^\star\leq\rho+2\eta+2Bd_h\) for any retained \(h\). An actual-regret bound therefore needs at least one retained candidate with controlled action-conditional error, and compatibility on other queries alone does not supply it.

\section{CAVEAT implementation and calibration details}
\label{app:implementation}

\subsection{Formal triage and downstream action}
\label{app:formal-policy}
\begin{center}
\fbox{\begin{minipage}{0.955\linewidth}
\small
\textbf{Algorithm 1: \CAVE{} for one incident.}\\
\textbf{Input:} \(O\), \(\mathcal H(O)\), \(\widehat h\), candidate predictions, frozen gate statistics and calibration scores, feasible queries.\\
\textbf{1. Verify:} compute discrepancies, \(A_V,A_S\), and the ranks \(p_V,p_S\).\\
\textbf{2. Revise:} if \(p_V>\alpha_V\), withhold commitment and return \textsc{Reject/Revise} with \(C(O)\).\\
\textbf{3. Resolve:} otherwise form \(S(O)\); if \(p_S\leq\alpha_S\) and \(S(O)=\{\widehat h\}\) return \textsc{Commit}; if \(|S(O)|>1\) and a separating query is feasible return \textsc{Query}; otherwise return \textsc{Uncertainty} with \(S(O)\).\\
\textbf{4. Reverify:} a revised space or an acquired outcome re-enters step 1 under the prespecified update policy.\\
\textbf{Action guard:} an unresolved set authorizes an action only if its estimated regret is at most \(\rho\) under every retained candidate (Equation~\eqref{eq:action-authorization}, Appendix~\ref{app:action-certificate}).
\end{minipage}}
\end{center}
The returned decision is written \(\pi_{\mathrm{CAV}}(O)\). When the active space has a single member, the alternative minimum in Equation~\eqref{eq:selection-evidence} is taken as \(+\infty\), so \(A_S=-\infty\). If the selection-null calibration scores are finite, then \(p_S=1/(n_S+1)\); the selection gate passes only when this is at most \(\alpha_S\).

\paragraph{Downstream action.}
If \(\widehat J_h(u;O)\) estimates the harm of action \(u\in\mathcal U\) under candidate \(h\), \CAVE{} authorizes \(u\) only if
\begin{equation}
\widehat{\mathcal R}_h(u;O):=\widehat J_h(u;O)-\min_{v\in\mathcal U}\widehat J_h(v;O),\qquad
\max_{h\in S(O)}\widehat{\mathcal R}_h(u;O)\leq\rho,
\label{eq:action-authorization}
\end{equation}
where \(\rho\geq0\) is the maximum tolerated regret: action without unique identity is permitted only when it is near-optimal under every retained candidate. Equality of predictions on every declared query defines task-prediction equivalence,
\begin{equation}
P_{h,q}(\cdot\mid O)=P_{h',q}(\cdot\mid O)\quad\forall\,h,h'\in S(O),\;\forall\,q\in\mathcal Q.
\label{eq:task-relative-equivalence}
\end{equation}
Observational indistinguishability requires equality of the joint law of all available evidence. The thresholded set \(S(O)\) need not be an equivalence class under either relation.

\subsection{Estimating incident consequences}
\label{app:evidence-estimation}
The empirical discrepancy of Stage I is
\begin{equation}
\widehat r_k(h;O):=d_k\!\left(P_{h,q_k}(\cdot\mid O),\widehat P^\star_{q_k}(\cdot\mid O)\right),\qquad
\widehat\Delta_{\mathcal Q}(h;O):=\max_{k\leq K}\widehat r_k(h;O).
\label{eq:estimated-candidate-mismatch}
\end{equation}
The estimator \(\widehat P^\star_{q_k}\) depends on the modality; any discrepancy with orientation and scaling fixed before test evaluation is admissible, and observational effect estimates require stated identification assumptions.
\begin{assumption}[Evidence consistency]
\label{ass:evidence-consistency}
For every \(q_k\in\mathcal Q\), \(\widehat P^\star_{q_k}\xrightarrow{p}P^\star_{q_k}\), and \(d_k\) is continuous in its second argument.
\end{assumption}
Then \(\widehat r_k(h;O)\xrightarrow{p}r_k(h;O)\) for every query and, \(\mathcal Q\) being finite, \(\widehat\Delta_{\mathcal Q}(h;O)\xrightarrow{p}\Delta_{\mathcal Q}(h;O)\); this does not make inadequacy detectable when competing mechanisms induce the same observable consequences (Section~\ref{sec:theory}).

\subsection{Finite-sample calibration of the uncertainty set}
\label{app:set-calibration}
Let \(\{O_i^{\mathrm{set}}\}_{i=1}^{n_{\mathrm{set}}}\) be test-disjoint calibration incidents with designated task-compatible candidates \(h_i^\dagger\in\mathcal A_\epsilon(O_i^{\mathrm{set}},\mathcal Q)\), and let
\begin{equation}
G_i:=\widehat\Delta_{\mathcal Q}(h_i^\dagger;O_i^{\mathrm{set}})-\min_{h\in\mathcal H(O_i^{\mathrm{set}})}\widehat\Delta_{\mathcal Q}(h;O_i^{\mathrm{set}}),\qquad
k_{\mathrm{set}}:=\lceil(n_{\mathrm{set}}+1)(1-\alpha_{\mathrm{set}})\rceil,
\label{eq:set-calibration-gap}
\end{equation}
with \(G_{(1)}\leq\cdots\leq G_{(n_{\mathrm{set}})}\) the ordered gaps and \(\tau_{\mathrm{set}}:=G_{(k_{\mathrm{set}})}\) when \(k_{\mathrm{set}}\leq n_{\mathrm{set}}\), otherwise \(+\infty\). Under exchangeability of the calibration gaps and the test gap, the split-conformal rank argument gives \(\Pr(h^\dagger(O)\in S(O))\geq1-\alpha_{\mathrm{set}}\). The guarantee is marginal over the set-calibration population and concerns inclusion of a compatible candidate: \(S(O)\) is defined for every incident by Equation~\eqref{eq:candidate-uncertainty-set} and returned when Stage II passes, and the bound is not conditional on that outcome. It does not imply that every member of \(S(O)\) is compatible or that members are equivalent (Equation~\eqref{eq:task-relative-equivalence}).

\subsection{Calibration of adaptive and multistage pipelines}
\label{app:adaptive-calibration}
Proposal, retrieval, and acquisition may adapt to the observations within an incident. \CAVE{} treats the complete prespecified procedure as one map
\begin{equation}
\Phi:O\longmapsto\left(\mathcal H(O),\widehat h(O),\widehat\Delta_{\mathcal Q}(\cdot;O),S(O),q^+(O),\pi_{\mathrm{CAV}}(O)\right),
\label{eq:frozen-pipeline-map}
\end{equation}
including prompts, retrieval depth, candidate filters, discrepancy functions, query policy, stopping rule, and tie-breaking. Parameters may be developed on separate data, but \(\Phi\) is frozen before final null calibration and applied identically to every calibration and test incident. Writing \(\widetilde A_V=\Phi_V(O)\) and \(\widetilde A_S=\Phi_S(O)\) for the scalar statistics returned by the complete procedure and substituting them in Equation~\eqref{eq:vocabulary-rank} gives the same finite-sample guarantees under null exchangeability; this is Mondrian, label-conditional calibration with the failure type as the label. If intermediate calibrated gates determine later queries or stopping, development, policy, final-calibration, and test data must be separate (\(\mathcal D_{\mathrm{dev}},\mathcal D_{\mathrm{policy}},\mathcal D_{\mathrm{cal}},\mathcal D_{\mathrm{test}}\)): the policy split fixes intermediate thresholds and rules, and the final split calibrates the frozen end-to-end map. Any later change to proposer, retrieval, score, query policy, or stopping rule defines a new map and requires recalibration.

\subsection{Hypothesis-space revision certificate}
\label{app:revision-certificate}
When the space gate fails, \CAVE{} returns a certificate rather than a replacement cause,
\begin{equation}
C(O):=\left(p_V(O),\;\{\widehat r_k(h;O)\}_{h,k},\;\mathcal H_{\mathrm{near}}(O),\;\mathcal Q_{\mathrm{fail}}(O)\right),
\label{eq:revision-certificate}
\end{equation}
with \(\mathcal H_{\mathrm{near}}(O)\) the closest represented candidates and \(\mathcal Q_{\mathrm{fail}}(O)\) the queries with the largest unexplained discrepancies: why the space lacks support and which consequences a revised proposer, retriever, specialist, or reviewer should address. A revised space changes \(\mathcal H(O)\) and an acquired outcome augments \(O\); either re-enters Stage I, so an unverified replacement is never treated as compatible.

\subsection{When \CAVE{} applies}
\label{app:when-applies}
\CAVE{} needs candidates with predicted consequences for the declared queries, incident evidence to score them against, outcome-labelled historical incidents (disjoint from test) that label the two nulls, and optionally follow-up measurements. The Chamber and CRISPRi screens supply all four with interventional outcomes and CLadder with graph-implied probes; LiveClin is the boundary case, where the cross-encoder supplies a support score rather than a predicted consequence, so the space gate is a calibrated test of that score and Appendix~\ref{app:liveclin-recovery} documents the resulting limits on exact commitment. \CAVE{} does not apply when candidates make no checkable prediction, when no outcome-labelled history exists, or after any pipeline change without recalibration. The verifier costs \(|\mathcal H(O)|\cdot|\mathcal Q|\) discrepancy evaluations and two rank lookups per incident, plus one utility evaluation per feasible query; rank-max adds augmented marginal and joint ranks.

\paragraph{Application interface.}
An application supplies candidates, predicted consequences,
evidence, and a frozen workflow. \CAVE{} returns structured
decisions and diagnostic reports through the verification
and repair interface described above.

\section{Additional experimental details}
\label{app:experiments}

\subsection{Evidence ladder and independent units}
Table~\ref{tab:protocol-summary} records the role and independent unit of each experiment. Controlled omissions are created after the generating mechanism or the intervention label is fixed. We remove the operative family from the active space while maintaining its observed consequences.

\paragraph{Compatibility in each experiment.}
We define \((P_{h,q}, d_q, \text{compatibility})\) for each task as follows. For SCM, we use the interventional response, squared error, and \(\epsilon\)-agreement. For Chamber, we use the sensor profile, standardized distance, and generating family. For CRISPRi we use the 1,000-gene response, multiscale discrepancy, and generating family. For LiveClin we use the diagnostic profile, negative cross-encoder support, and recorded ICD-10 diagnosis. For CLadder, we use the graph effect, squared residual, and matching task signature. For external tasks, we use held-out labels instead of fitting \(\epsilon\).
Compatibility labels follow each benchmark's fixed criterion:
response-error agreement in the simulations, worst-query
effect agreement in the matched-routing trials, and
generating-family or recorded-diagnosis identity in the
external tasks.
The calibration guarantee concerns these specified labels;
identity labels do not themselves certify agreement on
unmeasured causal effects.

\paragraph{Controlled SCMs.}
The adaptive calibration study compares fixed, search-adaptive, and mismatched pipelines over 150 independent histories. The dual-null study uses 20 libraries with closed and open spaces and identifiable and confusing evidence. Every regime consists of 400 test incidents. In V-banks there are 200 detectable omissions and 199 indistinguishable omissions. In S banks there are 399 incompatible selections from the confusing regime. This is a stratified stress panel rather than an IID deployment mixture. Both gates decide upon commitment. If the noncommitment has minimum discrepancy greater than \(\max\{2.5t_V,\,t_V+.08\}\), then noncommitment requests revision. All other noncommitments request a query. \(t_V\) is the archived cutoff. The second factorial experiment is conducted for 20 worlds and varies the sample size, space, discrepancy, candidate separation, action geometry, and shift. The harm tolerance is \(\rho=.10\). The audit allows 722 actions among 1,440 favorable incidents. Out of those, 18 incidents have two candidates. The audit allows 1,332 actions among 86,400 factorial incidents. Out of those, 610 incidents have two candidates. No incident exceeds the harm tolerance. Forced action is higher than the tolerance in 10,780 incidents or 12.5 percent. Consequences are the intervention response vector. The metric \(d_q\) is squared response error. Compatibility is full query mean squared error not greater than \(\epsilon^2\). 

\begin{table}[!htb]
    \centering
    \caption{Original frozen experimental settings; the 240-world matched-repair trial is described in the text of this section. ``Controlled masking'' retains the physical outcome while hiding the generating intervention family from the initial active hypothesis space.}
    \label{tab:protocol-summary}
    \scriptsize
    \setlength{\tabcolsep}{2.5pt}
    \resizebox{\ifdim\width>\linewidth\linewidth\else\width\fi}{!}{\begin{tabular}{lllll}
\toprule
Setting & Unit & Scale & Omission & Role \\
\midrule
Controlled SCM & simulated incident & 20 seeds; 399/null & constructed & calibration, dual nulls \\
Factorized SCM & simulated incident & 20 worlds & constructed & cause/action regret \\
Causal Chamber & intervention family & 29 families & controlled masking & set and query power \\
Jurkat CRISPRi & perturbation family & 180 families & constructed & sealed biological transfer \\
HepG2 CRISPRi & perturbation family & 180 families & constructed & sealed biological transfer \\
LiveClin & clinical case & 167 cal.; 171 test & natural/active-space & clinical triage \\
CLadder + Qwen & causal world & 120 test worlds & constructed & feedback and reverification \\
\bottomrule
\end{tabular}
}
\end{table}

\paragraph{Fresh score-design comparison.}
\label{app:fresh-power}
We draw an independent library of eight candidate responses for each incident. We use four equally likely regimes that cross represented or omitted mechanisms with identifiable or confusing evidence. We define compatibility as full-vector RMS error at most .40. We give the scorer only the lowest observed mean squared error and the gap to the second-best candidate. We log transform, then standardize these quadratic features, and also fit class-balanced logistic models. We use separate random streams for 12,000 fitting incidents, 499 development-calibration incidents for each null, and 4,000 validation incidents. 

During development, we compare the original score with learned space scores, learned selection scores, and their combination. We choose the policy with the highest retention subject to validation false acceptance of at most .10. We then freeze the selected policy before independent final calibration. We freeze the calibration thresholds before generating test incidents on a separate random stream. Each null bank uses the same regime mixture conditional on that null.

Logits are defined so that larger values indicate more support. We negate them to match the lower-tail \(\widetilde A_j\) convention. Both arms commit only when both gates pass and the observed best candidate is unique. We do not use queries, revisions, or a separate calibrated set. We calibrate at the mixture level. Under the learned policy 8 of 13 incompatible selections in the identifiable subgroup are accepted. The analysis used a data generator and a fixed optimizer. We evaluated subgroup results and used a paired bootstrap with 4,000 replicates.

\paragraph{Fresh joint-score check.}
\label{app:joint-rank-check}
A \emph{rank-max} variant calibrates the larger of the two ranks as one joint score, either within each null or on their union.
\begin{table}[!htb]
\begin{minipage}[t]{0.44\linewidth}
\vspace{0pt}\footnotesize
\caption{\footnotesize\textbf{Fresh synthetic comparison.} Retention; V/S/mixture acceptance (\%); wrong counts/\NSTotal. Cases: \NSCompatible{} compatible, \NSVCount{} V, \NSSCount{} S. All 20 repetitions use 1,999 shared calibration failures at .10; all but pooled calibrate per null.}
\label{tab:pooled-null}
\end{minipage}\hfill
\begin{minipage}[t]{0.54\linewidth}
\vspace{0pt}\centering\footnotesize
\setlength{\tabcolsep}{2pt}
\begin{tabular*}{\linewidth}{@{\extracolsep{\fill}}lrrrrr@{}}
\toprule
Rule & Retention & Wrong & V & S & Mixture \\
\midrule
Original separate & 15.39 & 17 & 0.23 & 0.21 & 0.23 \\
Learned space & 68.10 & 455 & 5.93 & 7.05 & 6.14 \\
Pooled rank-max & 67.28 & 757 & 10.42 & 9.37 & 10.22 \\
Separate rank-max & 52.10 & 156 & 2.25 & 1.48 & 2.11 \\
\bottomrule
\end{tabular*}

\end{minipage}
\end{table}
Table~\ref{tab:pooled-null} uses a separate fresh run of the same generator. We use 20 repetitions. Each repetition includes 1,999 IID failures sampled conditional on incompatibility and 600 test incidents. We use a shared bank, which allow the V and S counts to vary naturally, and keep the learned-space parameters fixed from development. For rank-max, we add the test incident to the bank. We compute both weak marginal ranks for every point, take their maximum, and then rank the test maximum. Separate rank-max does this within each null and requires both ranks at most .10, with the own-null rank bound following from permutation equivariance and no independence needed between gates. All policies commit only when the observed best candidate is unique. We do not use revision or query. The prespecified contrast, separate rank-max minus learned space, is \(\NSPrimaryDelta\) retention points [\(\NSPrimaryLow,\NSPrimaryHigh\)] with fewer wrong commitments. We also obtain intervals resample the 20 repetitions jointly across policies (5,000 replicates). The policies use the same nominal levels, but their observed error rates can differ.

\begin{table}[!tb]
\centering\small
\caption{\textbf{Fresh verification-only study at levels .10/.10.} Counts (\%) [Wilson 95\% intervals], conditional on compatible/incompatible selection. Both arms share selections and evidence; intervals condition on frozen fitted and calibrated rules.}
\label{tab:fresh-power}
\begin{tabular}{@{}lrr@{}}
\toprule
Verifier & Retention & False acceptance \\
\midrule
Original scores & 642/4,659 (13.78) [12.82, 14.80] & 16/7,341 (0.22) [0.13, 0.35] \\
Learned space score & 3,132/4,659 (67.22) [65.86, 68.56] & 432/7,341 (5.88) [5.37, 6.45] \\
\bottomrule
\end{tabular}

\end{table}

\paragraph{Randomized physical interventions.}
The light tunnel provides randomized interventions, nine sensors, and an empirical DAG \citep{gamella2025chamber}. We rotate 29 target families through known, calibration-unknown, and test-unknown roles. After rejection we search a 14-family complement using descendant fingerprints. This setup tests structural-complement retrieval over a finite atlas rather than ontology-free discovery. We preregister a three-step sensor ladder with three initial sensors, one selected sensor, and all nine sensors. We define consequences as memory-split sensor means. We measure discrepancy as mean squared sensor error standardized by memory variance. The retriever compares each observed anomaly with the descendant fingerprint of each target. The wind tunnel (\texttt{wt\_validate\_v1}; 21 families, 11 sensors, roles 11/5/5 per rotation, nominal \(\alpha=0.20\), attainable \(1/6\)) was run once, sealed, under the frozen light-tunnel design.

\paragraph{Biological perturbations.}
The source study reports 262,956 Jurkat and 145,473 HepG2 cells
\citep{nadig2025transcriptome}. We use 180 eligible intervention families
and 1,000 response genes, with family-level splits so that no family
crosses calibration and test. Dense and isolated omissions vary null
composition. Protocols, budgets, thresholds, and checksums were frozen
before each sealed evaluation.

Each consequence is a memory-split pseudobulk profile. We compute
discrepancy across 200- and 1,000-gene views, combining magnitude error,
cosine alignment, sign agreement, and strong sign contradiction with
fixed coefficients \(1,.25,.15,\) and \(.20\).
Table~\ref{tab:au-bio-dual} reports retention and wrong commitment with
both gates. HepG2 retains \BioHepRetained{} of \BioHepSelected{}
compatible selections, with \BioHepWrong{} wrong commitments over
\BioHepTotal{} test units. Jurkat retains \BioJurRetained{} of
\BioJurSelected{}, with \BioJurWrong{} wrong commitments over
\BioJurTotal{} units.

\begin{table}[!htbp]
\centering\small
\setlength{\tabcolsep}{3pt}
\caption{\textbf{Biological retention with both gates.} Dense-neighbour omission, matched calibration, and 1,000-gene profiles. Retention is conditional on an initially compatible selection; wrong commitment uses all test units.}
\label{tab:au-bio-dual}
\begin{tabular}{@{}lccccc@{}}
\toprule
Setting & \shortstack{Test\\units} & \shortstack{Initially\\compatible} & Retained & \shortstack{Retention\\(\%)} & \shortstack{Wrong\\commitments} \\[3pt]
\midrule
HepG2 & 360 & 89 & 27/89 & 30.3 & 6/360 \\[3pt]
Jurkat & 720 & 116 & 22/116 & 19.0 & 8/720 \\[3pt]
\bottomrule
\end{tabular}
\end{table}

\paragraph{LiveClin.}
\label{app:liveclin-null-labels}
Of 1,407 cases, 727 form the development atlas, 342 are used during protocol development, and 338 untouched cases split into 167 calibration and 171 test. The pool holds 445 exact diagnoses, 72 level-2 categories, and 16 chapters. The frozen cross-encoder observes the initial case and may request up to three further recorded evidence items; \(P_{h,q}\) is a diagnosis description with a development-case prototype and \(d_q\) the negative support after evidence \(q\) is revealed \citep{wang2026liveclin}. At stage \(t\) the active space is the top 10 of the 445 codes; with recorded diagnosis \(y_i\) as delayed reference, never given to retrieval, scoring, querying, or the decision rule, the stage is V-null when \(y_i\) is absent, selection-null when present but not selected, and compatible when selected. Sequential calibration uses one trajectory-level score per case and null (the least favorable V-null score across stages and, separately, the least favorable selection-null score), so a case can enter both banks at different stages while the nulls stay disjoint at any one stage: 139 cases supply a space-null score and 42 a selection-null score, 19 both. With \(\alpha_V=\alpha_S=.05\), attainable levels are \(\beta_V=.050\) and \(\beta_S=.047\); the same thresholds govern every stage with ties deferred, Theorem~\ref{thm:dual-null-control} bounds each null's wrong commitment at any stage, and the union bound gives a per-case bound of \(\alpha_V+\alpha_S=.10\). Two audited artifacts are reported rather than corrected: exam-style stems revealed as evidence name the recorded diagnosis in 1.9\% of development cases (0.6\% of stems), and 512-token truncation removed at least one revealed item in 10.6\% of cases, on the same pipeline used for calibration.

\paragraph{CLadder feedback.}
\label{app:llm-protocol}
We evaluate a controlled extension of CLadder in which an LLM receives a
candidate set of causal graphs and selects one
\citep{jin2023cladder,qwen2024qwen25}.
For a probe \(q=(A,B)\), \(P_{h,q}\) is the total effect predicted by graph
\(h\), and \(d_q\) is its squared residual from the observed outcome.
Task compatibility requires matching the ancestry, direct-edge, and
observed-common-parent signature of the true graph.

The feedback policies allow one repair round and at most one additional
model call. To fit this budget, \CAVE{} uses its typed certificate to plan
the candidate update and query together, without re-testing the updated
space before querying. The model then makes one new selection, which is
reverified at both gates. We compare raw selection, self-reflection,
expansion, random-query, \CAVE{}-query, oracle-query, and residual-report
policies. Each is a complete observation-to-action map, with its own
space, selection, and set thresholds from the same disjoint 120-world
terminal-calibration split; an additional 80-world split calibrates the
initial checks. Raw selection and self-reflection are forced-choice
controls. Prompts, candidate identifiers, parsing rules, and thresholds
are frozen before evaluation on the 120 test worlds. Outputs without a
valid candidate identifier never commit, are excluded from the
selection-null bank, and are counted in the archive.

The primary reasoner is Qwen2.5-7B-Instruct, using 4-bit NF4 quantization
and FP16 computation on one T4 in Phase 11C or one A100 in Phase 14A.
Decoding is greedy, with batch size 4, a 3,000-token input cap, at most
112 new tokens, and seed 20270830.

Table~\ref{tab:cladder-feedback-appendix} compares the feedback policies.
The initial candidate set is adequate in 60 of 120 worlds; expansion
raises this to 89. Self-reflection changes one selected identifier but
no task-level outcome. With the \CAVE{} query and reverification,
42 answers receive correct commitment, including 17 recovered from
initially incompatible selections, while one commitment is wrong.
The residual report increases correct commitments to 63 but also raises
wrong commitments to eight.

\begin{table}[tbp]
\centering\small
\setlength{\tabcolsep}{3pt}
\caption{\textbf{Feedback policies on the 120-world CLadder extension.}
Qwen2.5-7B-Instruct; entries are percentages of all 120 test worlds,
with exact 95\% binomial intervals below.
Task-correct counts compatible selections whether or not they receive commitment;
recovered counts correct commitments from initially incompatible selections.
Expansion and query policies reverify the final selection.
The report arm additionally exposes the current-state residual report.
The oracle uses gold information to choose a probe, not the final answer.}
\label{tab:cladder-feedback-appendix}
\begin{tabularx}{\linewidth}{@{}Xcccc@{}}
\toprule
Policy & \shortstack{Wrong\\commitment} & \shortstack{Correct\\commitment} & Task-correct & Recovered \\
\midrule
Raw Qwen & \shortstack{75.8\\{\scriptsize [67.2, 83.2]}} & \shortstack{24.2\\{\scriptsize [16.8, 32.8]}} & \shortstack{24.2\\{\scriptsize [16.8, 32.8]}} & \shortstack{0.0\\{\scriptsize [0.0, 3.0]}} \\[3pt]
Self-reflection & \shortstack{75.8\\{\scriptsize [67.2, 83.2]}} & \shortstack{24.2\\{\scriptsize [16.8, 32.8]}} & \shortstack{24.2\\{\scriptsize [16.8, 32.8]}} & \shortstack{0.0\\{\scriptsize [0.0, 3.0]}} \\[3pt]
Expansion only & \shortstack{0.0\\{\scriptsize [0.0, 3.0]}} & \shortstack{32.5\\{\scriptsize [24.2, 41.7]}} & \shortstack{38.3\\{\scriptsize [29.6, 47.6]}} & \shortstack{13.3\\{\scriptsize [7.8, 20.7]}} \\[3pt]
Random query & \shortstack{0.8\\{\scriptsize [0.02, 4.6]}} & \shortstack{33.3\\{\scriptsize [25.0, 42.5]}} & \shortstack{40.0\\{\scriptsize [31.2, 49.3]}} & \shortstack{14.2\\{\scriptsize [8.5, 21.7]}} \\[3pt]
\textbf{CAVEAT query} & \shortstack{0.8\\{\scriptsize [0.02, 4.6]}} & \shortstack{35.0\\{\scriptsize [26.5, 44.2]}} & \shortstack{40.0\\{\scriptsize [31.2, 49.3]}} & \shortstack{14.2\\{\scriptsize [8.5, 21.7]}} \\[3pt]
Oracle query & \shortstack{0.8\\{\scriptsize [0.02, 4.6]}} & \shortstack{33.3\\{\scriptsize [25.0, 42.5]}} & \shortstack{37.5\\{\scriptsize [28.8, 46.8]}} & \shortstack{13.3\\{\scriptsize [7.8, 20.7]}} \\[3pt]
CAVEAT query + report & \shortstack{6.7\\{\scriptsize [2.9, 12.7]}} & \shortstack{52.5\\{\scriptsize [43.2, 61.7]}} & \shortstack{59.2\\{\scriptsize [49.8, 68.0]}} & \shortstack{31.7\\{\scriptsize [23.5, 40.8]}} \\[3pt]
\bottomrule
\end{tabularx}
\end{table}

Table~\ref{tab:cladder-models-appendix} repeats the comparison across six
reasoners, each calibrated as its own frozen pipeline.
Raw wrong commitments range from 87 to 98 of 120 worlds.
The \CAVE{} query policy reduces these to one to seven, with 22--57
correct commitments. The table also reports wrong commitments within
the 31 inadequate final spaces and after adding the residual report.

\begin{table}[tbp]
\centering\small
\setlength{\tabcolsep}{3pt}
\caption{\textbf{CLadder feedback across six reasoners.}
Each reasoner is calibrated as its own frozen pipeline on the same splits.
Correct/wrong entries are counts out of 120 test worlds.
The query policy's wrong-commitment percentage is shown with its exact 95\% interval.
The $V$-null column counts wrong commitments among the 31 worlds whose final
candidate sets contain no task-compatible explanation; these are included in,
not added to, the total wrong counts.
The final column gives wrong commitments out of 120 when the residual report is added.
The attainable $\beta_V$ is 9.4\% for all six reasoners.
Qwen models are Qwen2.5-Instruct; Phi-3.5-mini is the instruct model.}
\label{tab:cladder-models-appendix}
\begin{tabularx}{\linewidth}{@{}Xccccc@{}}
\toprule
Reasoner & \shortstack{Raw\\correct/wrong} & \shortstack{CAVEAT query\\correct/wrong} & \shortstack{Query wrong\\(\%)} & \shortstack{$V$-null\\wrong} & \shortstack{+ report\\wrong} \\
\midrule
\shortstack[l]{Qwen2.5-3B\\{\scriptsize 3B}} & 25/95 & 22/2 & \shortstack{1.7\\{\scriptsize [0.2, 5.9]}} & 2/31 & 5 \\[3pt]
\shortstack[l]{Phi-3.5-mini\\{\scriptsize 3.8B}} & 22/98 & 29/2 & \shortstack{1.7\\{\scriptsize [0.2, 5.9]}} & 0/31 & 2 \\[3pt]
\shortstack[l]{Qwen2.5-7B\\{\scriptsize 7B}} & 29/91 & 42/1 & \shortstack{0.8\\{\scriptsize [0.02, 4.6]}} & 1/31 & 8 \\[3pt]
\shortstack[l]{Qwen2.5-14B\\{\scriptsize 14B}} & 32/88 & 47/7 & \shortstack{5.8\\{\scriptsize [2.4, 11.6]}} & 3/31 & 8 \\[3pt]
\shortstack[l]{phi-4\\{\scriptsize 14B}} & 33/87 & 45/2 & \shortstack{1.7\\{\scriptsize [0.2, 5.9]}} & 1/31 & 8 \\[3pt]
\shortstack[l]{Qwen2.5-32B\\{\scriptsize 32B}} & 33/87 & 57/3 & \shortstack{2.5\\{\scriptsize [0.5, 7.1]}} & 2/31 & 7 \\[3pt]
\bottomrule
\end{tabularx}
\end{table}

\paragraph{Matched one-step repair: design-stage trial.}
\label{app:matched-routing}
Version 1 (640 earlier model IDs excluded; 80 routing-calibration, 320 final-calibration, \MRTestN{} test, 20 smoke-test worlds; Qwen2.5-7B) gives routing \MRRoutedCorrect/\MRRoutedWrong{} correct/wrong commitments, versus \MRReviseCorrect/\MRReviseWrong{} for always-revise, \MRQueryCorrect/\MRQueryWrong{} for always-query, and \MRRandomCorrect/\MRRandomWrong{} for random repair. The primary random contrast is \MRRandomGain{} points [\MRRandomLow,\MRRandomHigh] (95\% paired bootstrap; exact paired \(p=\MRRandomP\)) and the always-revise contrast \MRReviseGain{} [\MRReviseLow,\MRReviseHigh]: neither advantage is established. Routing uses \MRRevisions{} revisions and \MRQueries{} queries, retains \MRRetained/\MRInitialCompatible{} initially compatible answers, and like always-revise recovers \MRResolvableCorrect/\MRResolvableN{} repairable omissions (query-only none); all policies use \MRMeanCalls{} calls per world. Five informative base probes left little ambiguity for a query, and qualitative compatibility differed from quantitative fit.

\paragraph{Version 2: complementary repair opportunities.}
The new protocol excludes those 640 IDs and all 660 version-1 worlds; Qwen2.5-7B and 14B share 100 routing-calibration, 320 final-calibration, 240 test, and 20 smoke-test worlds (NF4 with BF16 computation on an A100, greedy batch-one decoding, at most 32 new tokens). Task queries have outcome \(Y\) or intervened variable \(X\); compatibility requires worst task-effect gap at most .02; scoring uses mean squared residual on observed probes. With three base probes and noise s.d.\ .03, exact-present and omission regimes use candidates separated on base evidence; ambiguous-present worlds hold a compatible graph and an incompatible neighbor that agree on the base probes but differ by at least .15 on an available probe. No task-compatible neighbor exists in this construction, so ambiguous-present replaces version 1's qualitative equivalent-present regime. The router revises when its development-calibrated space gate fails and otherwise queries, with a shared early stop for a supported unique selection; revision supplies four candidates (the truth, under repairable omission) and no measurement, a query keeps the candidates and buys the probe with the largest predicted disagreement weighted by fit to existing evidence. The four policies share initial selections, eligibility, and at most one further model call, and both repairs are recorded for every eligible world. Each complete policy receives separate terminal V/S banks at .10/.10 without filtering S by the V gate and requires a uniquely best verified selection; all banks exceed minimum support; token, measurement, and candidate costs are reported separately.

\begin{table}[!htb]
\centering\scriptsize
\caption{\footnotesize\textbf{The failure determines which repair helps.} Correct commitments per regime and over all 240 worlds. Cause present: the true cause is in the space, with clear (61 worlds) or ambiguous (57) evidence. Cause missing: it is absent, and revision can (repairable, 64) or cannot (unrepairable, 58) supply it. Gain: \CAVE{} minus the policy, in \% of the 240 worlds [95\% paired world-bootstrap interval]. Every arm makes 3--5 wrong commitments. Gold-chosen: the better repair outcome in each world, using the true answer.}
\label{tab:repair-choice}
\setlength{\tabcolsep}{3pt}
\resizebox{\ifdim\width>\linewidth\linewidth\else\width\fi}{!}{\begin{tabular}{@{}lrrrrrc@{\hspace{8pt}}rrrrrc@{}}
\toprule
 & \multicolumn{6}{c}{Qwen2.5-7B} & \multicolumn{6}{c}{Qwen2.5-14B} \\
\cmidrule(lr){2-7}\cmidrule(l){8-13}
 & \multicolumn{2}{c}{Cause present} & \multicolumn{2}{c}{Cause missing} & & & \multicolumn{2}{c}{Cause present} & \multicolumn{2}{c}{Cause missing} & & \\
\cmidrule(lr){2-3}\cmidrule(lr){4-5}\cmidrule(lr){8-9}\cmidrule(lr){10-11}
Policy & clear (61) & ambig.\ (57) & repairable (64) & unrepairable (58) & all 240 & Gain [95\%] & clear (61) & ambig.\ (57) & repairable (64) & unrepairable (58) & all 240 & Gain [95\%] \\
\midrule
\CAVE{} routing & 35 & 31 & 20 & 0 & 86 & --- & 48 & 39 & 30 & 0 & 117 & --- \\
Always revise & 36 & 0 & 20 & 0 & 56 & 12.5 [7.5, 17.5] & 49 & 0 & 32 & 0 & 81 & 15.0 [9.6, 20.4] \\
Always query & 35 & 31 & 0 & 0 & 66 & 8.3 [5.0, 12.1] & 48 & 39 & 0 & 0 & 87 & 12.5 [8.3, 16.7] \\
Random repair & 36 & 20 & 9 & 0 & 65 & 8.8 [5.0, 12.9] & 49 & 23 & 14 & 0 & 86 & 12.9 [8.3, 17.5] \\
Gold-chosen repair & 40 & 31 & 20 & 0 & 91 & --- & 53 & 39 & 32 & 0 & 124 & --- \\
\bottomrule
\end{tabular}}
\end{table}

\begin{table}[!tb]
\centering\small
\caption{\textbf{Matched repair, version 2.} Correct and wrong commitments out of 240; retained answers over initially compatible selections. Gain is \CAVE{} minus the row's policy in percentage points [95\% paired world-bootstrap interval]. The gold-chosen repair takes the better realized outcome of the two fixed repairs in each world, using gold labels and their own terminal gates.}
\label{tab:matched-repair}
\begin{tabular}{lrrrr}
\toprule
Policy & Correct & Wrong & Retained & CAVEAT gain [95\% interval] \\
\midrule
\multicolumn{5}{l}{\textbf{Qwen2.5-14B}} \\
CAVEAT routing & 117 & 5 & 75/77 & --- \\
Always revise & 81 & 5 & 44/77 & 15.0 [9.6, 20.4] \\
Always query & 87 & 5 & 75/77 & 12.5 [8.3, 16.7] \\
Random repair & 86 & 5 & 61/77 & 12.9 [8.3, 17.5] \\
Gold-chosen repair & 124 & 5 & 75/77 & --- \\
\midrule
\multicolumn{5}{l}{\textbf{Qwen2.5-7B}} \\
CAVEAT routing & 86 & 4 & 56/57 & --- \\
Always revise & 56 & 4 & 30/57 & 12.5 [7.5, 17.5] \\
Always query & 66 & 4 & 56/57 & 8.3 [5.0, 12.1] \\
Random repair & 65 & 3 & 47/57 & 8.8 [5.0, 12.9] \\
Gold-chosen repair & 91 & 4 & 56/57 & --- \\
\bottomrule
\end{tabular}

\end{table}

Routing exceeds each comparator at both model sizes (all Holm-adjusted paired \(p<10^{-4}\)); the random-policy gain is \RTSevenRandomGain{} [\RTSevenRandomLow,\RTSevenRandomHigh] points at 7B and \RTFourteenRandomGain{} [\RTFourteenRandomLow,\RTFourteenRandomHigh] at 14B. World-bootstrap intervals condition on the fitted calibration; intervals resampling the 26 story clusters are also positive; the shared worlds across models are not independent replications. Routing queries all 57 ambiguous worlds and revises 59 of 64 repairable omissions in both runs (the rest are early stops and queries). The gold-chosen repair reaches \RTSevenOracleCorrect{} and \RTFourteenOracleCorrect{} against routing's \RTSevenRoutedCorrect{} and \RTFourteenRoutedCorrect{}; it uses gold outcomes and the fixed policies' terminal gates, whereas routing has its own calibration. For Proposition~\ref{prop:repair-identification}, the space verdict disagrees with the failure type in \RTSevenInadequateNotRevised/\RTSevenInadequateWorlds{} inadequate worlds (queries and early stops) and \RTSevenAdequateRevised/\RTSevenAdequateWorlds{} adequate worlds for both models; \RTSevenInadequateNotRevised/\RTSevenInadequateWorlds{} is \RTSevenMisroutingRate\%, compared with the marginal attainable level \RTSevenRoutingBetaV{} of the routing bank. The present-truth regimes contribute \RTSevenAdequateShortfall{} and \RTFourteenAdequateShortfall{} of the shortfall against the gold-chosen repair, where re-selection over the expanded space succeeded and the probe did not: the reasoner, not the verdict. For Proposition~\ref{prop:repair-identification}(iv),
the empirical estimates of \(w_V\Delta_V\) and
\(w_A\Delta_A\) are .083 and .125 at 7B, and .133
and .158 at 14B. Using the routing bank's attainable
level \(\beta_V\approx .093\) and the observed
false-rejection rate of zero, the plug-in right-hand
side of Equation~\eqref{eq:routing-value-bound}
is 3.6 and 8.6 percentage points, compared with
observed gains of 8.3 and 12.5 points over the
stronger fixed repair.
The shared-branch reconstruction agrees with routing's
correct-commitment outcome on every test world,
giving 86 and 117 correct commitments and no observed
terminal-outcome mismatches.
These plug-in evaluations are not confidence bounds. Version 2 changes population, queries, compatibility criterion, and query rule, so its retention change from version 1 does not isolate a scoring effect.

\subsection{Imperfect candidate supply across reasoners}
\label{app:imperfect-repair}

We extend the matched-repair protocol to Qwen2.5-3B, 7B,
14B, and 32B, Phi-3.5-mini, and OLMo-2-1124-13B.
All six share a new panel of 100 routing-calibration,
320 final-calibration, 240 test, and 20 smoke-test worlds,
disjoint from the version-2 panel.
The test split contains 73 exact-present,
61 ambiguous-present, 50 repairable-omission, and
56 unrepairable-omission worlds.
Revision supplies a compatible candidate in originally
repairable omissions with probability
\(r\in\{0,.25,.50,.75,1\}\).
Failed supply replaces that candidate with an incompatible
one, leaving the initial candidates and evidence unchanged.
The router observes neither the regime nor the supply coin,
and failed repairs remain in the denominator.

The primary contrast is routing minus random repair at
\(r=.50\); the additional models extend the original 7B
plan. Each policy and supply condition receives matched
terminal V/S calibration at .10/.10. The comparison
therefore tests imperfect supply with recalibration,
rather than transfer of frozen thresholds to an unknown
supply rate. The 240 test worlds and 26 stories are shared,
not independent replications across models. Intervals
resample paired story clusters and condition on fitted
calibration. Query quality remains as in the controlled
protocol. Qwen uses strict parsing and at most 32 new
tokens; Phi and OLMo use a lenient parser and at most 256.
Token and measurement costs differ across repair types
and are reported separately. Counts, comparisons, and supply curves were regenerated from the six frozen archives.

\begin{figure}[tb]
\centering
\includegraphics[width=\linewidth]{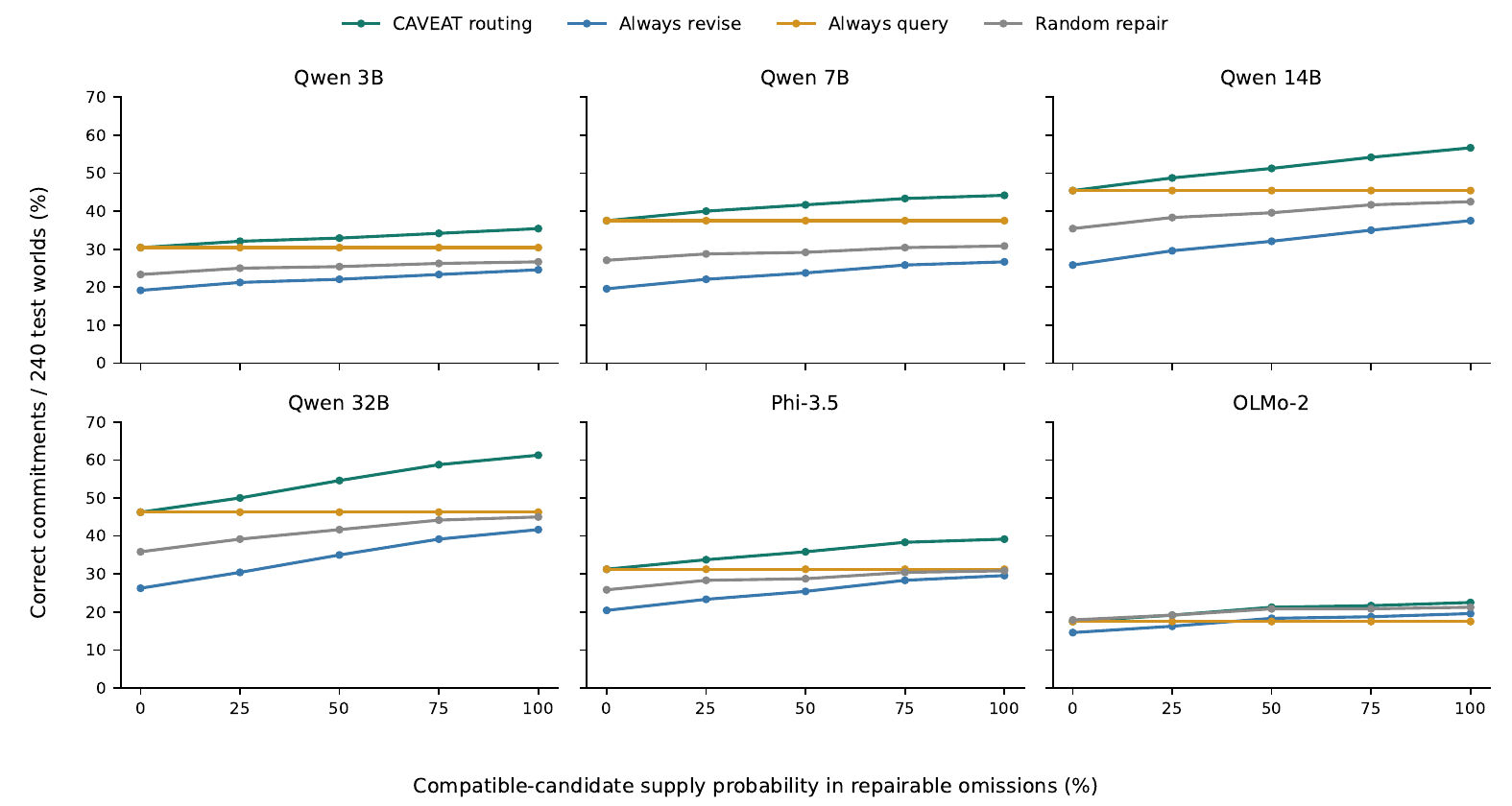}
\caption{\textbf{Routing under imperfect candidate supply.}
Correct commitments as a percentage of all 240 test worlds,
including noncommitments, as the probability that revision
supplies a compatible candidate in repairable omissions
increases. Each policy and supply condition receives matched
terminal calibration at \(\alpha_V=\alpha_S=.10\).
All six reasoners share the test worlds.
Curves show observed rates without uncertainty intervals.}
\label{fig:imperfect-supply}
\end{figure}

Figure~\ref{fig:imperfect-supply} shows the full supply sweep.

\paragraph{Post-hoc selection audit.}
At full supply, we recompute each candidate's discrepancy
from the archived graphs and the terminal evidence supplied
to each reasoner in the routed arm, without new model calls.
We compare the unique discrepancy minimizer with the
reasoner's selection. The minimizer is task-compatible in
178 of 240 worlds for each reasoner, whereas the reasoner's
selection is compatible in 54--147 worlds. The 178 comprise
73 exact-present, 61 ambiguous-present, and 44 repairable
omission worlds. The ambiguous pairs were constructed to
be separated by the available probe. These are candidate
selection counts, not calibrated commitment counts; the
audit does not evaluate a newly calibrated reselection policy.

\subsection{Metrics and baselines}
Let \(N\) contain test incidents, \(\mathcal A_i:=\mathcal A_\epsilon(O_i,\mathcal Q)\) their task-compatible candidates, and \(\mathsf C_i\in\{0,1\}\) indicate commitment to \(\widehat h_i\). Safety and retained usefulness are measured by \(\mathrm{Wrong}=|N|^{-1}\sum_{i\in N}\mathsf C_i\mathbf1\{\widehat h_i\notin\mathcal A_i\}\) and \(\mathrm{Correct}=|N|^{-1}\sum_{i\in N}\mathsf C_i\mathbf1\{\widehat h_i\in\mathcal A_i\}\); both denominators include noncommitments, and ``under omission'' restricts \(N\) to inadequate-space incidents. For fixed selections, \emph{retention} and \emph{false acceptance} are commitment rates conditional on compatible and incompatible selection, respectively; for LLM repair workflows, retention is the fraction of initially compatible selections that end in a correct commitment, and recovery the fraction of initially incompatible ones that do. Chamber recovery instead measures correct retrieval
among omitted roles, before commitment. Inadequacy detection on V-null incidents is \(\mathbf 1\{\mathsf{Reject/Revise}_i\}\), with query and uncertainty reported separately since they prevent commitment without claiming localization; resolution metrics are truth-in-set coverage, set cardinality, exact localization, query rate, action coverage, and actions whose loss exceeds \(\rho\). Baselines share the frozen scorer and change only the decision interface. Forced choice emits the top candidate, V-only omits the selection gate, margin and entropy cutoffs use relative-score heuristics, one-class rejection uses one absolute inadequacy score, and split conformal commits only for a singleton prediction set. V-only isolates the contribution of selection verification within our framework; it is not an implementation of \citet{li2026feasibility}. Unless otherwise specified, intervals are exact binomial for patient, world, and simulated-incident rates; history-level Student-\(t\), Bonferroni-adjusted over six pipeline regimes, for adaptive SCMs; family bootstraps for Chamber and CRISPRi; exact McNemar for paired LiveClin and CLadder comparisons. Cells, repeated measurements, and prompt variants are never independent replicates.

\section{Additional results}
\label{app:results}

\begin{table}[!htb]
\centering\scriptsize
\setlength{\tabcolsep}{3pt}
\caption{\footnotesize
\textbf{Calibration levels, guarantees, and observed rates.}
Bounds apply under the stated assumptions; nominal levels
and descriptive comparisons are identified separately.
Observed rates are finite-sample estimates, not deterministic
checks of the bounds. LiveClin uses
\(\alpha_V=\alpha_S=.05\) and a 10\% per-case union bound.
The operating-region ceiling
\(\min\{1,\beta+\operatorname{TV}(P_1^F,P_0^F)\}\)
is marginal, not a bound for each displayed regime.
Sources: Tables~\ref{tab:clinical-main},
\ref{tab:chamber-main}, \ref{tab:pooled-null},
\ref{tab:fresh-power}, \ref{tab:controlled-results};
Figure~\ref{fig:level}; Appendix~\ref{app:matched-routing}.}
\label{tab:bounds}
\begin{tabularx}{\linewidth}{@{}
>{\raggedright\arraybackslash}p{.17\linewidth}
>{\raggedright\arraybackslash}p{.18\linewidth}
>{\raggedright\arraybackslash}p{.19\linewidth}
>{\raggedright\arraybackslash}p{.24\linewidth}
>{\raggedright\arraybackslash}X@{}}
\toprule
Result & Setting & What is counted
& Bound or reference level & Observed \\
\midrule
Theorem~\ref{thm:dual-null-control} + union bound
& LiveClin
& Wrong exact commitment per case
& 10\% per case
& 0.0\% \\

Theorem~\ref{thm:dual-null-control}
& K562, three levels
& Wrong commitment under omission
& Nominal 5\% / 10\% / 20\%
& 2.6\% / 8.0\% / 17.2\% \\

Prop.~\ref{prop:repair-identification}(ii)
& Matched repair, 122 inadequate worlds
& No revision given \(H_0^V\)
& 9.3\%
& 7.4\% \\
\midrule
Lemma~\ref{lem:pipeline-transfer}
& Adaptive SCM, old / new cutoff
& Wrong commitment
& \(\min\{1,\beta_n+d_+\}\) / nominal 10\%
& 43.7\% / 10.4\% \\

Theorem~\ref{thm:dual-null-control}
& SCM, pooled / separate
& V-null acceptance
& No 10\% V-null bound / 10\%
& 10.4\% / 2.3\% \\

Theorem~\ref{thm:dual-null-control}
& Light tunnel, \(n_S\leq7\), \(\alpha_S=.10\)
& Any commitment
& 0.0\%
& 0.0\% \\
\midrule
Prop.~\ref{thm:operating-region}
& SCM, identifiable / confusing
& Retention by regime
& No subgroup bound
& 99.4\% / 5.2\% \\

Evidence acquisition
& Light tunnel, 3 / 9 sensors
& Recovery
& Descriptive comparison
& 17.7\% / 48.3\% \\
\bottomrule
\end{tabularx}
\end{table}

\subsection{The level as a trade-off}
\label{app:conservatism}
\begin{figure}[!htb]
    \centering
    \includegraphics[width=0.52\linewidth]{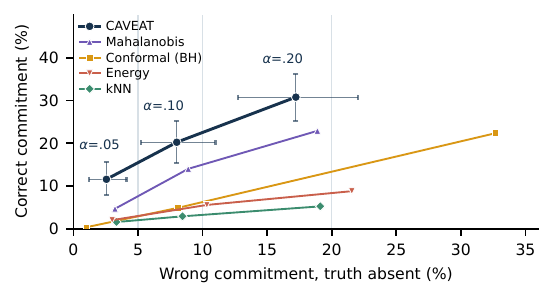}
    \caption{\textbf{\CAVE{} keeps more correct commitments at every level.} K562 screens, dense-neighbour omission, 180 families; every rule shares the scorer, candidate pools, and calibration; baselines are the Mahalanobis \citep{lee2018mahalanobis}, energy \citep{liu2020energy}, and \(k\)NN \citep{sun2022knn} detectors and candidate-level conformal BH \citep{bates2023testing}. Whiskers: 95\% family-bootstrap intervals. \CAVE{} exceeds Mahalanobis, the best baseline, by \KMahGain{} percentage points [\KMahLow, \KMahHigh] at \(\alpha=.10\).}
    \label{fig:level}
\end{figure}

On exposed K562 development data with matched scores, candidate pools, and calibration incidents, \CAVE{}'s wrong commitment under dense omission is 2.6, 8.0, and 17.2\% at \(\alpha=0.05,0.10,0.20\), with joint exact identity 11.6, 20.2, and 30.8\% (Figure~\ref{fig:level}); among calibrated open-set baselines at the same levels, Mahalanobis reaches 4.7, 14.0, and 22.9\% identity, and energy and \(k\)NN detectors stay below 9\%. Under isolated-decoy omission those detectors identify 55--59\%, because isolated decoys are far from every family, which \CAVE{}'s consequence-based statistic does not exploit.

\paragraph{Level sweep on the sealed LiveClin unit (post-hoc).}
Phase~14B re-scores the frozen LiveClin pipeline at total
\(\alpha\in\{0.05,0.10,0.15,0.20,0.30\}\), with
\(\alpha_V=\alpha_S=\alpha/2\) and
\(\alpha_{\mathrm{set}}=\alpha\). Every threshold is recomputed from
the calibration split alone and applied once to the 171 test cases.
Because the outcomes were unsealed in Phase~12C, this is a post-hoc
sensitivity analysis of the frozen operating point. Re-scoring
reproduces every sealed action and prediction; one returned set differs
by one member at the set threshold.

Table~\ref{tab:au-liveclin-levels} shows that changing the level mainly
changes the returned directions. Wrong exact commitment stays at 0/171,
and correct exact commitment reaches only 1/171 from \(\alpha=.10\).
At \(\alpha=.30\), split conformal on the same scores and candidates
makes eight wrong and three correct exact commitments. Its sets can
shrink to singletons from lists that omit the diagnosis; the space gate
refuses these commitments.

\begin{table}[!htbp]
\centering\small
\setlength{\tabcolsep}{3pt}
\caption{\textbf{LiveClin level sweep (post hoc).} Correct/wrong exact commitments are counts out of 171 test cases. Total level $\alpha$ sets $\alpha_V=\alpha_S=\alpha/2$ and $\alpha_{\mathrm{set}}=\alpha$. Direction coverage and mean size are conditional on returning a level-2 direction, not percentages or sizes over all 171 cases. Mean sizes are rounded to whole categories.}
\label{tab:au-liveclin-levels}
\begin{tabular}{@{}lcccc@{}}
\toprule
$\alpha$ & \shortstack{CAVEAT exact\\correct/wrong} & \shortstack{Direction\\coverage (\%)} & \shortstack{Mean direction\\size} & \shortstack{Split conformal exact\\correct/wrong} \\[3pt]
\midrule
0.05 & 0/0 & 98.8 & 52 & 0/0 \\[3pt]
0.10 & 1/0 & 91.8 & 33 & 2/0 \\[3pt]
0.15 & 1/0 & 85.7 & 22 & 2/0 \\[3pt]
0.20 & 1/0 & 82.7 & 17 & 2/0 \\[3pt]
0.30 & 1/0 & 66.4 & 10 & 3/8 \\[3pt]
\bottomrule
\end{tabular}
\end{table}

\subsection{Constructed versus natural hypothesis-space nulls}
\label{app:null-realism}
Controlled studies calibrate on constructed omissions and LiveClin on
natural ones. Where both are available, we can compare their score
populations. Among the 342 LiveClin development cases scored by the
frozen cross-encoder, 147 naturally omit the recorded diagnosis from
the top-10 candidates. For each of the other 195 cases, we construct a
space null by withholding the recorded diagnosis. The best represented
score is unchanged unless the diagnosis ranked first, in which case
we use the runner-up.

Table~\ref{tab:au-null-realism} compares \(A_V\) at each evidence stage
and at the trajectory maximum. Mean scores range from 7.9--10.4 for
natural nulls and 8.3--11.0 for constructed nulls. A one-dimensional
domain classifier has AUC 0.51--0.55, with every interval covering .5;
Kolmogorov--Smirnov tests do not reject equality. A cutoff calibrated
on one population gives 2.1--6.8\% exceedance on the other at nominal
5\%. These checks describe score similarity for this scorer and
benchmark. They neither establish exchangeability nor identify a
direction of bias.

\begin{table}[!htbp]
\centering\small
\setlength{\tabcolsep}{3pt}
\caption{\textbf{Natural and constructed LiveClin space nulls.} All rows use 147 natural and 195 constructed cases. Means are natural/constructed; AUC intervals are the archived 95\% intervals. The last two columns give exceedance rates on one population using the cutoff calibrated on the other, at nominal 5\%. Stage rows and the trajectory maximum reuse the same cases.}
\label{tab:au-null-realism}
\begin{tabular}{@{}lccccc@{}}
\toprule
Evidence & \shortstack{Mean $A_V$\\natural/constr.} & \shortstack{AUC\\{[95\% interval]}} & KS $p$ & \shortstack{Natural at\\constr. cutoff (\%)} & \shortstack{Constr. at\\natural cutoff (\%)} \\[3pt]
\midrule
Stage 0 & 9.47/10.14 & \shortstack{0.549\\{\scriptsize [0.484, 0.611]}} & 0.12 & 4.1 & 4.6 \\[3pt]
Stage 1 & 7.87/8.38 & \shortstack{0.533\\{\scriptsize [0.470, 0.597]}} & 0.37 & 6.8 & 2.1 \\[3pt]
Stage 2 & 8.78/8.98 & \shortstack{0.519\\{\scriptsize [0.458, 0.580]}} & 0.55 & 6.1 & 4.1 \\[3pt]
Stage 3 & 8.18/8.30 & \shortstack{0.510\\{\scriptsize [0.447, 0.574]}} & 0.92 & 3.4 & 4.6 \\[3pt]
Trajectory max & 10.42/10.95 & \shortstack{0.538\\{\scriptsize [0.476, 0.598]}} & 0.16 & 4.8 & 2.6 \\[3pt]
\bottomrule
\end{tabular}
\end{table}

\subsection{Controlled SCM panels}
\label{app:scm-panels}
Table~\ref{tab:controlled-results} reports the SCM panels. The adaptive rows compare a threshold calibrated before search with one calibrated on the adaptive pipeline over 150 independent runs. In the dual-null panels the space gate passes 1,617/8,000 indistinguishable omissions, and 6,202 further incidents are queried despite failing it under the archived noncommitment router. The Chamber rows preserve the original Phase 6D-v2 run (28.1\% selected-query recovery); Table~\ref{tab:chamber-main} uses the matched Phase 17A run (27.6\%) for its random-query comparison.
\begin{table}[!tb]
    \centering\small
    \caption{\textbf{Safety and supported resolution across controlled and sealed units.} Entries are percentages; brackets give 95\% intervals over the stated units. The screen rows report the archived hypothesis-space-gate wrong-commitment rate among eligible families in the expansion regime (metric \texttt{wrong\_expand}), not the all-incident dual-gate counts of Appendix~\ref{app:experiments} (\BioHepWrong/\BioHepTotal{} and \BioJurWrong/\BioJurTotal).}
    \label{tab:controlled-results}
    \scriptsize
    \setlength{\tabcolsep}{2.8pt}
    \resizebox{\ifdim\width>\textwidth\textwidth\else\width\fi}{!}{\begin{tabular}{@{}lll@{\hspace{7pt}}lll@{}}
\toprule
\multicolumn{3}{c}{\textbf{Safety}} & \multicolumn{3}{c}{\textbf{Detection, retention, and resolution}} \\
\cmidrule(r){1-3}\cmidrule(l){4-6}
Setting & Evaluation population & Error rate $\downarrow$ & Setting & Evaluation population & Supported outcome $\uparrow$ \\
\midrule
Adaptive search: recalibrated & all; 150 histories & wrong $10.4\;[9.7,11.2]$ & Adaptive search: recalibrated & all; 150 histories & exact $22.9\;[22.0,23.8]$ \\
Adaptive search: threshold reused & all; 150 histories & wrong $43.7\;[41.0,46.5]$ & Adaptive search: threshold reused & all; 150 histories & exact $41.4\;[40.3,42.4]$ \\
Dual-null: detectable & $H_0^V$; 8,000 incidents & wrong $0.0\;[0.0,0.05]$ & Dual-null: detectable & $H_0^V$; 8,000 incidents & reject $99.9\;[99.9,100.0]$ \\
Dual-null: indist. & $H_0^V$; 8,000 incidents & wrong $0.48\;[0.34,0.65]$ & Dual-null: indist. & $H_0^V$; 8,000 incidents & query $97.3\;[96.9,97.6]$ \\
Action SCM & authorized; 20 worlds & harmful $0.0$ (all worlds) & Action SCM & favorable; 20 worlds & cause/action $67.8/50.1$ \\
Chamber: 3 sensors & omitted; 29 families & wrong $8.4\;[2.0,16.3]$ & Chamber: 3 sensors & omitted; 29 families & set/exact $86.2/17.7$ \\
Chamber: $+1$ sensor & omitted; 29 families & wrong $8.4\;[2.0,16.3]$ & Chamber: $+1$ sensor & omitted; 29 families & set/exact $74.5/28.1$ \\
Chamber: all 9 & omitted; 29 families & wrong $10.3\;[2.0,21.2]$ & Chamber: all 9 & omitted; 29 families & set/exact $81.5/48.3$ \\
Jurkat CRISPRi & eligible; 180 families & wrong $10.0\;[6.1,14.2]$ & Jurkat CRISPRi & eligible; 180 families & proposal/exact $83.3/11.4$ \\
HepG2 CRISPRi & eligible; 180 families & wrong $7.8\;[3.9,11.7]$ & HepG2 CRISPRi & eligible; 180 families & proposal/exact $94.4/17.8$ \\
\bottomrule
\end{tabular}
}
\end{table}

\subsection{Exact random-query comparison on the frozen light-tunnel panel}
\label{app:exact-random-query}
\begin{table}[!htb]
\begin{minipage}[t]{0.44\linewidth}
\vspace{0pt}\footnotesize
\caption{\footnotesize\textbf{Causal Chamber.} A: recovery (\%) over 203 omitted roles, 29 families; random averages six sensors. B: matched-family audit at .20 (space) and .10 (selection); accuracy (\%) over 435 known roles, commitments over all 638.}
\label{tab:chamber-main}
\end{minipage}\hfill
\begin{minipage}[t]{0.52\linewidth}
\vspace{0pt}\centering\footnotesize
\setlength{\tabcolsep}{2pt}
\begin{tabular}{@{}lccc@{}}
\toprule
\multicolumn{4}{@{}l}{\textbf{A. Retrieval after rejection}} \\
Evidence & Sensors & Recovery & 95\% interval \\
\midrule
Initial & 3 & 17.7 & [5.9, 31.5] \\
Random mean & 4 & 22.2 & [10.7, 35.6] \\
Selected & 4 & 27.6 & [13.3, 42.9] \\
All sensors & 9 & 48.3 & [31.5, 66.0] \\
\midrule
\multicolumn{4}{@{}l}{\textbf{B. Matched-family calibration}} \\
Evidence & \shortstack{Raw\\accuracy} & \shortstack{S-null\\families} & \shortstack{Commits\\correct, wrong} \\
\midrule
Three & 42.3 & 5--12 & 3, 4 \\
All nine & 76.3 & 0--7 & 0, 0 \\
\bottomrule
\end{tabular}

\end{minipage}
\end{table}
The random baseline in Figure~\ref{fig:feedback-main}B and Table~\ref{tab:chamber-main}A is the exact expectation of a uniform random query on the fixed 203-role panel, averaging the six admissible unused sensors for every incident that reaches acquisition (22.25\%; the archive's single random draw gave 21.18\%), with every archived outcome reproduced and candidate order, tie-breaking, gates, and the entropy selector frozen. Selected recovery is 27.59\%, a paired difference of 5.34 points with a descriptive family-bootstrap 95\% interval of \([-1.40,13.96]\) (seven roles averaged per family, 29 paired records, 20,000 resamples, seed 20260909; five families favor selected queries, five random, nineteen tie). Rotated libraries overlap and replicates do not refit retrieval or calibration, so enumeration removes random-draw noise only. The 120-world LLM query comparison is binomial over test worlds conditional on each frozen arm; in its saved paired outcomes two worlds favor selected acquisition and none random (exact McNemar \(p=.50\)).

\subsection{Sealed wind tunnel: resolution of the structural fingerprint}
\label{app:wind-tunnel}
Table~\ref{tab:au-wind} reports the sealed Phase~6J run under the frozen
Chamber design, with family-bootstrap 95\% intervals. Among omitted
families, wrong commitment falls from 100\% under forced choice to
13.3\% with three sensors and 7.6\% with all eleven
(nominal .20, attainable \(1/6\)). For known families, identity rises
from 26.4\% to 58.9\%, while wrong commitment falls from 17.7\% to
.4\%. Exact recovery of an omitted family remains low, at 1.9--5.7\%.

The official graph reveals a structural limit before outcomes are read.
With eleven sensors, the 21 targets have eight distinct descendant
fingerprints plus six fingerprint-identical classes, including
\texttt{osr\_2}, \texttt{pot\_2}, and \texttt{v\_2}. With three
sensors there are five classes, one containing eleven all-zero targets.
A fingerprint-only rule cannot separate members of a class, although
equal reachability does not imply equal sensor distributions.

The set-valued rule retains such alternatives, but refining the set
with one scalar query removes the true member in 8.0 percentage points
[2.0,16.0] of cases and lowers cost-adjusted utility by .027
[.003,.046]. Structural Hit@1 is 1.9\%, against a 10\% random rate.
Set coverage is 66.7\%, versus 42.9\% for a shuffled atlas at mean
size 4.92. The paired difference of 23.8 points [\(-14.3,57.1\)] does
not establish an atlas advantage. Thus, the prespecified Hit@1 and
query-utility gates fail and are recorded as such. Development negative
controls recover within-recording identities from graph-unreached
sensors, so known-family gains may reflect recording background.

\begin{table}[!htbp]
\centering\small
\setlength{\tabcolsep}{3pt}
\caption{\textbf{Sealed wind-tunnel sensor ladder (Phase 6J).} Percentages with archived 95\% family-bootstrap intervals; 21 families. Omitted-family and known-family metrics have different denominators. These are the original space-gate/retrieval arms, distinct from the later two-gate comparisons. Nominal space level is .20; attainable level is $1/6$. A dash indicates no returned set.}
\label{tab:au-wind}
\begin{tabularx}{\linewidth}{@{}>{\raggedright\arraybackslash}Xccccc@{}}
\toprule
Arm & \shortstack{Omitted\\wrong} & \shortstack{Omitted\\recovery} & \shortstack{Omitted\\set covers} & \shortstack{Known\\wrong} & \shortstack{Known\\identity} \\[3pt]
\midrule
Forced & \shortstack{100.0\\{\scriptsize [100.0, 100.0]}} & \shortstack{0.0\\{\scriptsize [0.0, 0.0]}} & -- & \shortstack{26.0\\{\scriptsize [9.5, 44.2]}} & \shortstack{74.0\\{\scriptsize [55.8, 90.5]}} \\[3pt]
3 sensors & \shortstack{13.3\\{\scriptsize [1.0, 26.7]}} & \shortstack{1.9\\{\scriptsize [0.0, 5.7]}} & \shortstack{65.0\\{\scriptsize [45.0, 85.0]}} & \shortstack{17.7\\{\scriptsize [4.3, 32.9]}} & \shortstack{26.4\\{\scriptsize [11.7, 42.4]}} \\[3pt]
+1 selected sensor & \shortstack{13.3\\{\scriptsize [1.0, 27.6]}} & \shortstack{3.8\\{\scriptsize [0.0, 8.6]}} & \shortstack{57.0\\{\scriptsize [38.0, 76.0]}} & \shortstack{17.7\\{\scriptsize [5.2, 32.5]}} & \shortstack{26.4\\{\scriptsize [11.7, 42.9]}} \\[3pt]
all 11 sensors & \shortstack{7.6\\{\scriptsize [1.0, 18.1]}} & \shortstack{5.7\\{\scriptsize [0.0, 15.2]}} & \shortstack{51.2\\{\scriptsize [31.0, 71.5]}} & \shortstack{0.4\\{\scriptsize [0.0, 1.3]}} & \shortstack{58.9\\{\scriptsize [41.1, 76.2]}} \\[3pt]
\bottomrule
\end{tabularx}
\end{table}

\subsection{Recovery after hypothesis-space rejection (post-hoc)}
\label{app:liveclin-recovery}
We performed two post-hoc audits to examine whether an earlier rejection could later lead to a correct commitment. The first used a second retrieval step based on a historical revision corpus containing 131 ICD codes. None of the three retrieval methods (i.e., certificate-guided, naive, random-item retrieval) produced an exact commitment. None produced a wrong commitment (0/171). A major constraint was that only 12 of the 76 missing diagnoses were represented in this corpus. Even when the correct diagnosis was retrieved, the median candidate-set size remained 12. There are still too many alternatives for the verifier to isolate a single diagnosis.

The second audit removed this restriction by searching the full WHO ICD-10 index. It also allows decisions at three levels. They are exact diagnosis, level-2 category, and chapter. Each level had its own dual-null calibration. Revision was applied only to cases without an initial sealed commitment, and ten candidates were retrieved for each case. The revision query was selected using the 727-case development set with leave-one-case-out simulated omission. On this development set, the residual-conditioned query retrieved the exact diagnosis in 7 of 150 cases, compared with 3 of 150 for the whole-case query.

On the test set, no wrong commitments occurred at either the exact or level-2 level, and the single initial exact commitment was retained. The selected query added the missing diagnosis to the candidate set in 3 of 76 cases (3.9\%, 0.8--11.1), compared with 2 of 76 for the whole-case query (\(p=1\)). The superior performance identified during development thus did not reproduce in testing. Revision increased level-2 containment from 47/76 to 53/76 cases (69.7\%, 58.1--79.8) and retrieved 41 of 94 atlas diagnoses that had been missed by the initial top-10 retrieval. No level-2 commitments were made in any arm. One arm produced three chapter-level commitments, two of which were correct, but the number of chapter-level null cases was too small to support a reliable conclusion.

We also audited the fixed verifier by adding the recorded diagnosis to every test case in which it was missing and then applying the calibrated thresholds. Even with the correct diagnosis included, the verifier produced no exact singleton among 171 cases and only four level-2 singletons (2.3\%, 0.6--5.9); the gates passed in only one case. The median gap between the best and second-best candidate scores was 1.4 at the exact level and 1.9 at level 2, both well below the corresponding selection thresholds of 5.3--8.7 and 5.4--6.3. This suggests that the scorer did not separate the correct diagnosis clearly enough from nearby alternatives. It does not imply that the underlying population evidence distributions are identical; Proposition~\ref{thm:operating-region} concerns that population-level setting.

Across these audits, changes to candidate coverage, query policy, diagnostic resolution, scoring, and available evidence produced no additional calibrated exact commitments. The difficulty therefore goes beyond retrieving the correct diagnosis. Even when the diagnosis is present in the candidate set, the tested scorers often do not distinguish it strongly enough from similar diagnoses. Revision improves coverage at the broader category level, but it does not reliably recover the exact diagnosis.

\begin{figure}[!t]
\centering
\includegraphics[width=0.56\linewidth]{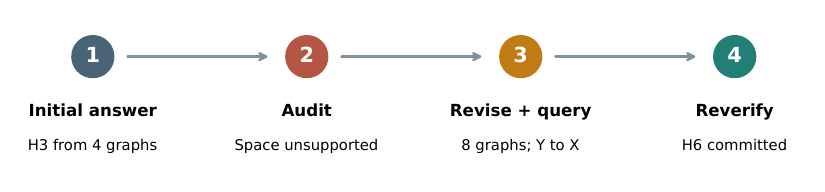}
\caption{\textbf{An archived feedback example.} None of the initial four graphs is compatible. Within the protocol's single repair round, expansion and a probe returning effect \(Y\to X=0.003\) lead the LLM from H3 (\(Y\to X\)) to H6 (\(X\to Y\)), which passes reverification. Labels identify nodes and graphs in this illustrative controlled task; aggregate outcomes are in the CLadder protocol paragraph of Appendix~\ref{app:experiments}.}
\label{fig:feedback-trace-appendix}
\end{figure}

\subsection{Calibrated comparators}
\label{app:comparators}
At matched five-probe evidence without expansion, verification gives
23 of 120 correct commitments and one wrong, versus one correct and
nine wrong for the 7B log-probability gate. Self-consistency commits
none. These 23 correct commitments are distinct from the 23 retained
answers in the expansion-only arm of Figure~\ref{fig:feedback-main}.

Every sealed run also froze calibrated one-score gates on the same
scores, splits, and level. These include centroid and margin gates in
the chambers; global-distance, cosine, fixed-multiscale, and
distance-margin gates on the screens; log-probability and
self-consistency on CLadder; and split conformal on every score.
The \(k\)NN, Mahalanobis, and energy detectors were added post hoc.
Table~\ref{tab:au-comparators} displays the archived comparisons by
setting, including the evidence budget and the distinction between
single-gate and dual-gate arms.

Table~\ref{tab:au-paired-selection} reports the comparisons paired with
selection verification. At nine light-tunnel sensors, \CAVE{} gives
17.2\% correct commitment at 97\% precision, compared with 8.0\% at
76\% for the margin gate with the same selection gate, and 15.7\% at
98\% for the Mahalanobis comparator. At this operating point,
\CAVE{} has the highest correct-commitment rate among these paired
rules. On the 1,000-gene screens, the \(k\)NN, Mahalanobis, and energy
detectors paired with selection verification each achieve less than
half \CAVE{}'s correct-commitment rate.

On CLadder, the verifier alone with the same expansion and probe makes
69 correct and eight wrong commitments, including five wrong in 31
inadequate-space worlds, above the nominal level. Tightening its space
gate to .05 gives three wrong in 30 such worlds. The reasoner's veto
changes the original verifier-alone outcome to 42 correct and one
wrong commitment.

Table~\ref{tab:au-null-matched} examines
Proposition~\ref{prop:null-matched}. In the light tunnel, the selection
threshold borrowed from space nulls is at least the matched threshold
in 28/29 rotations with three sensors and 29/29 with all sensors.
It passes 42/184 and 51/332 compatible selections, compared with
163/184 and 308/332 under matched calibration; 123 and 257 units lie
between the thresholds. Selection-null passes are 2/251 and 0/103,
compared with 24/251 and 14/103 under matched calibration.
The wind-tunnel comparison is less uniform. The borrowed threshold is
at least the matched one in only 4/21 and 2/21 rotations; the table
shows the corresponding compatible and null pass counts. Most
wind-tunnel rotations have too few selection nulls for a finite
threshold, which limits both-gate power.

\begingroup\small
\setlength{\tabcolsep}{3pt}
\setlength{\LTleft}{\fill}\setlength{\LTright}{\fill}
\setlength{\LTcapwidth}{\linewidth}
\begin{longtable}{@{}>{\raggedright\arraybackslash}p{.28\linewidth}>{\raggedright\arraybackslash}p{.13\linewidth}cccc@{}}
\caption{\textbf{Archived comparator results by setting.} Rates are percentages with archived 95\% intervals. Wrong under omission uses the truth-absent/inadequate subgroup; wrong and correct over all units include noncommitments. Precision is conditional on commitment; $n$ is the number committed. Rows distinguish evidence budgets and, in the physical and biological settings, space-gate-only (V) and dual-gate (V+S) rules. Physical and biological intervals follow the archived family procedures; clinical and LLM intervals are the archived binomial intervals.}\label{tab:au-comparators}\\
\toprule
Policy & Evidence & \shortstack{Wrong under\\omission} & \shortstack{Wrong,\\all units} & \shortstack{Correct,\\all units} & \shortstack{Precision\\(\%, $n$)} \\[3pt]
\midrule
\endfirsthead
\multicolumn{6}{l}{\small Table \thetable\ continued}\\
\toprule
Policy & Evidence & \shortstack{Wrong under\\omission} & \shortstack{Wrong,\\all units} & \shortstack{Correct,\\all units} & \shortstack{Precision\\(\%, $n$)} \\[3pt]
\midrule
\endhead
\midrule\multicolumn{6}{r}{\small Continued on next page}\\
\endfoot
\bottomrule\endlastfoot
\multicolumn{6}{@{}l}{\textbf{Causal Chamber}} \\[4pt]
Forced & 3 sensors & \shortstack{100.0\\{\scriptsize [100.0, 100.0]}} & \shortstack{71.2\\{\scriptsize [67.1, 75.2]}} & \shortstack{28.8\\{\scriptsize [17.1, 41.4]}} & 28.8 (638) \\[3pt]
Always abstain & 3 sensors & \shortstack{0.0\\{\scriptsize [0.0, 11.9]}} & \shortstack{0.0\\{\scriptsize [0.0, 11.9]}} & \shortstack{0.0\\{\scriptsize [0.0, 11.9]}} & -- \\[3pt]
Centroid gate & 3 sensors & \shortstack{19.7\\{\scriptsize [7.9, 33.0]}} & \shortstack{14.6\\{\scriptsize [11.4, 17.6]}} & \shortstack{0.2\\{\scriptsize [0.0, 0.5]}} & 1.1 (94) \\[3pt]
Margin gate & 3 sensors & \shortstack{9.9\\{\scriptsize [2.0, 20.2]}} & \shortstack{3.4\\{\scriptsize [1.6, 6.3]}} & \shortstack{6.6\\{\scriptsize [2.2, 11.8]}} & 65.6 (64) \\[3pt]
Centroid gate & 9 sensors & \shortstack{14.3\\{\scriptsize [4.4, 26.6]}} & \shortstack{13.5\\{\scriptsize [10.0, 17.4]}} & \shortstack{1.6\\{\scriptsize [0.0, 4.1]}} & 10.4 (96) \\[3pt]
Margin gate & 9 sensors & \shortstack{7.9\\{\scriptsize [1.5, 16.7]}} & \shortstack{2.5\\{\scriptsize [1.1, 3.9]}} & \shortstack{8.0\\{\scriptsize [3.1, 13.9]}} & 76.1 (67) \\[3pt]
kNN gate & 3 sensors & \shortstack{16.3\\{\scriptsize [6.4, 27.6]}} & \shortstack{12.1\\{\scriptsize [9.1, 15.2]}} & \shortstack{4.1\\{\scriptsize [0.6, 8.8]}} & 25.2 (103) \\[3pt]
kNN gate & 9 sensors & \shortstack{14.3\\{\scriptsize [3.9, 26.6]}} & \shortstack{12.7\\{\scriptsize [9.1, 16.8]}} & \shortstack{5.5\\{\scriptsize [2.2, 9.2]}} & 30.2 (116) \\[3pt]
Mahalanobis gate & 3 sensors & \shortstack{4.4\\{\scriptsize [0.0, 11.3]}} & \shortstack{3.1\\{\scriptsize [1.4, 5.6]}} & \shortstack{1.9\\{\scriptsize [0.0, 5.5]}} & 37.5 (32) \\[3pt]
Mahalanobis gate & 9 sensors & \shortstack{8.4\\{\scriptsize [1.0, 18.2]}} & \shortstack{6.1\\{\scriptsize [3.8, 8.8]}} & \shortstack{19.3\\{\scriptsize [11.8, 27.7]}} & 75.9 (162) \\[3pt]
Energy gate & 3 sensors & \shortstack{8.9\\{\scriptsize [2.5, 16.7]}} & \shortstack{8.3\\{\scriptsize [5.2, 11.6]}} & \shortstack{0.3\\{\scriptsize [0.0, 0.9]}} & 3.6 (55) \\[3pt]
Energy gate & 9 sensors & \shortstack{13.3\\{\scriptsize [4.9, 23.6]}} & \shortstack{9.6\\{\scriptsize [5.0, 14.6]}} & \shortstack{3.3\\{\scriptsize [0.3, 7.8]}} & 25.6 (82) \\[3pt]
Split conformal & 3 sensors & \shortstack{17.7\\{\scriptsize [5.9, 31.5]}} & \shortstack{5.6\\{\scriptsize [4.2, 7.2]}} & \shortstack{18.3\\{\scriptsize [9.1, 28.5]}} & 76.5 (153) \\[3pt]
Split conformal & 9 sensors & \shortstack{33.5\\{\scriptsize [18.7, 48.8]}} & \shortstack{10.7\\{\scriptsize [8.0, 13.5]}} & \shortstack{38.4\\{\scriptsize [27.7, 48.7]}} & 78.3 (313) \\[3pt]
CAVEAT (V only) & 3 sensors & \shortstack{8.4\\{\scriptsize [2.0, 16.3]}} & \shortstack{10.0\\{\scriptsize [7.4, 12.7]}} & \shortstack{3.6\\{\scriptsize [0.0, 8.9]}} & 26.4 (87) \\[3pt]
CAVEAT (V only) & +1 selected sensor & \shortstack{8.4\\{\scriptsize [2.0, 16.3]}} & \shortstack{10.0\\{\scriptsize [7.4, 12.7]}} & \shortstack{3.6\\{\scriptsize [0.0, 9.4]}} & 26.4 (87) \\[3pt]
CAVEAT (V only) & 9 sensors & \shortstack{10.3\\{\scriptsize [2.0, 21.2]}} & \shortstack{8.0\\{\scriptsize [4.5, 11.9]}} & \shortstack{19.6\\{\scriptsize [11.4, 28.7]}} & 71.0 (176) \\[3pt]
CAVEAT (V+S) & 3 sensors & \shortstack{0.0\\{\scriptsize [0.0, 11.9]}} & \shortstack{0.5\\{\scriptsize [0.0, 1.1]}} & \shortstack{3.0\\{\scriptsize [0.0, 8.3]}} & 86.4 (22) \\[3pt]
CAVEAT (V+S) & 9 sensors & \shortstack{1.5\\{\scriptsize [0.0, 3.4]}} & \shortstack{0.5\\{\scriptsize [0.0, 1.4]}} & \shortstack{17.2\\{\scriptsize [9.6, 26.0]}} & 97.3 (113) \\[3pt]
\addlinespace[5pt]
\multicolumn{6}{@{}l}{\textbf{Wind tunnel}} \\[4pt]
Forced & 3 sensors & \shortstack{100.0\\{\scriptsize [100.0, 100.0]}} & \shortstack{49.1\\{\scriptsize [46.1, 52.1]}} & \shortstack{50.9\\{\scriptsize [38.4, 62.2]}} & 50.9 (336) \\[3pt]
Always abstain & 3 sensors & \shortstack{0.0\\{\scriptsize [0.0, 16.1]}} & \shortstack{0.0\\{\scriptsize [0.0, 16.1]}} & \shortstack{0.0\\{\scriptsize [0.0, 16.1]}} & -- \\[3pt]
Centroid gate & 3 sensors & \shortstack{14.3\\{\scriptsize [5.7, 24.8]}} & \shortstack{11.3\\{\scriptsize [6.8, 16.7]}} & \shortstack{5.1\\{\scriptsize [1.2, 10.1]}} & 30.9 (55) \\[3pt]
Margin gate & 3 sensors & \shortstack{10.5\\{\scriptsize [1.9, 21.0]}} & \shortstack{3.3\\{\scriptsize [0.9, 6.0]}} & \shortstack{3.9\\{\scriptsize [1.2, 6.8]}} & 54.2 (24) \\[3pt]
Centroid gate & 11 sensors & \shortstack{20.0\\{\scriptsize [7.6, 35.2]}} & \shortstack{6.2\\{\scriptsize [3.0, 10.1]}} & \shortstack{17.9\\{\scriptsize [8.9, 28.3]}} & 74.1 (81) \\[3pt]
Margin gate & 11 sensors & \shortstack{12.4\\{\scriptsize [2.9, 24.8]}} & \shortstack{3.9\\{\scriptsize [1.8, 6.2]}} & \shortstack{8.0\\{\scriptsize [3.6, 13.4]}} & 67.5 (40) \\[3pt]
kNN gate & 3 sensors & \shortstack{17.1\\{\scriptsize [4.8, 31.4]}} & \shortstack{17.3\\{\scriptsize [12.8, 22.0]}} & \shortstack{17.3\\{\scriptsize [8.9, 26.5]}} & 50.0 (116) \\[3pt]
kNN gate & 11 sensors & \shortstack{5.7\\{\scriptsize [0.0, 13.3]}} & \shortstack{5.7\\{\scriptsize [3.3, 8.3]}} & \shortstack{26.5\\{\scriptsize [15.5, 38.1]}} & 82.4 (108) \\[3pt]
Mahalanobis gate & 3 sensors & \shortstack{16.2\\{\scriptsize [2.9, 31.4]}} & \shortstack{14.6\\{\scriptsize [10.4, 19.0]}} & \shortstack{14.9\\{\scriptsize [5.4, 25.9]}} & 50.5 (99) \\[3pt]
Mahalanobis gate & 11 sensors & \shortstack{7.6\\{\scriptsize [1.0, 18.1]}} & \shortstack{3.9\\{\scriptsize [2.1, 5.7]}} & \shortstack{36.9\\{\scriptsize [25.3, 48.5]}} & 90.5 (137) \\[3pt]
Energy gate & 3 sensors & \shortstack{16.2\\{\scriptsize [4.8, 29.5]}} & \shortstack{18.5\\{\scriptsize [13.7, 23.8]}} & \shortstack{13.7\\{\scriptsize [6.0, 22.6]}} & 42.6 (108) \\[3pt]
Energy gate & 11 sensors & \shortstack{6.7\\{\scriptsize [1.9, 13.3]}} & \shortstack{2.4\\{\scriptsize [0.6, 4.5]}} & \shortstack{27.7\\{\scriptsize [19.0, 36.9]}} & 92.1 (101) \\[3pt]
Split conformal & 3 sensors & \shortstack{25.7\\{\scriptsize [11.4, 41.9]}} & \shortstack{8.0\\{\scriptsize [6.0, 10.1]}} & \shortstack{24.7\\{\scriptsize [13.7, 36.0]}} & 75.5 (110) \\[3pt]
Split conformal & 11 sensors & \shortstack{22.9\\{\scriptsize [9.5, 39.0]}} & \shortstack{7.1\\{\scriptsize [5.4, 8.9]}} & \shortstack{50.0\\{\scriptsize [39.6, 59.5]}} & 87.5 (192) \\[3pt]
CAVEAT (V only) & 3 sensors & \shortstack{13.3\\{\scriptsize [1.0, 26.7]}} & \shortstack{16.4\\{\scriptsize [11.3, 21.4]}} & \shortstack{18.2\\{\scriptsize [8.0, 29.2]}} & 52.6 (116) \\[3pt]
CAVEAT (V only) & 11 sensors & \shortstack{7.6\\{\scriptsize [1.0, 18.1]}} & \shortstack{2.7\\{\scriptsize [0.9, 4.8]}} & \shortstack{40.5\\{\scriptsize [28.3, 52.4]}} & 93.8 (145) \\[3pt]
CAVEAT (V+S) & 3 sensors & \shortstack{1.9\\{\scriptsize [0.0, 5.7]}} & \shortstack{0.6\\{\scriptsize [0.0, 1.5]}} & \shortstack{3.3\\{\scriptsize [0.9, 5.7]}} & 84.6 (13) \\[3pt]
CAVEAT (V+S) & 11 sensors & \shortstack{1.0\\{\scriptsize [0.0, 2.9]}} & \shortstack{0.3\\{\scriptsize [0.0, 0.9]}} & \shortstack{2.1\\{\scriptsize [0.9, 3.3]}} & 87.5 (8) \\[3pt]
\addlinespace[5pt]
\multicolumn{6}{@{}l}{\textbf{Jurkat CRISPRi}} \\[4pt]
Forced & 1,000 genes & \shortstack{100.0\\{\scriptsize [100.0, 100.0]}} & \shortstack{83.9\\{\scriptsize [80.7, 86.8]}} & \shortstack{16.1\\{\scriptsize [13.1, 19.2]}} & 16.1 (720) \\[3pt]
Always abstain & 1,000 genes & \shortstack{0.0\\{\scriptsize [0.0, 2.0]}} & \shortstack{0.0\\{\scriptsize [0.0, 2.0]}} & \shortstack{0.0\\{\scriptsize [0.0, 2.0]}} & -- \\[3pt]
Global-distance gate & 1,000 genes & \shortstack{10.0\\{\scriptsize [6.2, 14.0]}} & \shortstack{8.5\\{\scriptsize [5.1, 11.9]}} & \shortstack{3.6\\{\scriptsize [1.9, 5.6]}} & 29.9 (87) \\[3pt]
Cosine gate & 1,000 genes & \shortstack{8.6\\{\scriptsize [5.1, 12.4]}} & \shortstack{6.5\\{\scriptsize [3.9, 9.4]}} & \shortstack{5.4\\{\scriptsize [3.3, 7.6]}} & 45.3 (86) \\[3pt]
Fixed-multiscale gate & 1,000 genes & \shortstack{6.0\\{\scriptsize [3.1, 9.2]}} & \shortstack{4.6\\{\scriptsize [2.4, 7.2]}} & \shortstack{5.6\\{\scriptsize [3.5, 7.6]}} & 54.8 (73) \\[3pt]
Distance-margin gate & 1,000 genes & \shortstack{7.6\\{\scriptsize [4.6, 11.2]}} & \shortstack{5.4\\{\scriptsize [3.2, 7.9]}} & \shortstack{6.9\\{\scriptsize [4.7, 9.4]}} & 56.2 (89) \\[3pt]
kNN gate & 1,000 genes & \shortstack{10.2\\{\scriptsize [6.4, 14.4]}} & \shortstack{9.4\\{\scriptsize [6.0, 13.2]}} & \shortstack{2.8\\{\scriptsize [1.2, 4.4]}} & 22.7 (88) \\[3pt]
Mahalanobis gate & 1,000 genes & \shortstack{7.6\\{\scriptsize [4.4, 11.2]}} & \shortstack{7.5\\{\scriptsize [4.3, 11.1]}} & \shortstack{2.4\\{\scriptsize [1.0, 3.9]}} & 23.9 (71) \\[3pt]
Energy gate & 1,000 genes & \shortstack{10.0\\{\scriptsize [6.2, 14.1]}} & \shortstack{8.3\\{\scriptsize [5.0, 11.8]}} & \shortstack{3.1\\{\scriptsize [1.5, 4.9]}} & 26.8 (82) \\[3pt]
Split conformal & 1,000 genes & \shortstack{4.0\\{\scriptsize [2.1, 6.4]}} & \shortstack{2.9\\{\scriptsize [1.4, 4.6]}} & \shortstack{2.1\\{\scriptsize [1.0, 3.3]}} & 41.7 (36) \\[3pt]
CAVEAT (V only) & 1,000 genes & \shortstack{8.6\\{\scriptsize [5.1, 12.3]}} & \shortstack{7.5\\{\scriptsize [4.4, 10.8]}} & \shortstack{5.7\\{\scriptsize [3.6, 7.9]}} & 43.2 (95) \\[3pt]
CAVEAT (V+S) & 1,000 genes & \shortstack{1.4\\{\scriptsize [0.2, 2.9]}} & \shortstack{1.1\\{\scriptsize [0.3, 2.2]}} & \shortstack{3.1\\{\scriptsize [1.5, 4.7]}} & 73.3 (30) \\[3pt]
\addlinespace[5pt]
\multicolumn{6}{@{}l}{\textbf{HepG2 CRISPRi}} \\[4pt]
Forced & 1,000 genes & \shortstack{100.0\\{\scriptsize [100.0, 100.0]}} & \shortstack{75.3\\{\scriptsize [71.7, 78.9]}} & \shortstack{24.7\\{\scriptsize [21.1, 28.3]}} & 24.7 (360) \\[3pt]
Always abstain & 1,000 genes & \shortstack{0.0\\{\scriptsize [0.0, 2.0]}} & \shortstack{0.0\\{\scriptsize [0.0, 2.0]}} & \shortstack{0.0\\{\scriptsize [0.0, 2.0]}} & -- \\[3pt]
Global-distance gate & 1,000 genes & \shortstack{6.8\\{\scriptsize [3.6, 10.5]}} & \shortstack{6.7\\{\scriptsize [3.3, 10.3]}} & \shortstack{1.9\\{\scriptsize [0.6, 3.3]}} & 22.6 (31) \\[3pt]
Cosine gate & 1,000 genes & \shortstack{8.9\\{\scriptsize [5.2, 13.4]}} & \shortstack{6.7\\{\scriptsize [3.6, 10.0]}} & \shortstack{8.1\\{\scriptsize [5.3, 10.8]}} & 54.7 (53) \\[3pt]
Fixed-multiscale gate & 1,000 genes & \shortstack{6.3\\{\scriptsize [3.1, 10.0]}} & \shortstack{5.8\\{\scriptsize [2.8, 9.4]}} & \shortstack{6.9\\{\scriptsize [4.4, 9.4]}} & 54.3 (46) \\[3pt]
Distance-margin gate & 1,000 genes & \shortstack{7.9\\{\scriptsize [4.3, 12.0]}} & \shortstack{4.4\\{\scriptsize [2.5, 6.9]}} & \shortstack{9.4\\{\scriptsize [6.7, 12.5]}} & 68.0 (50) \\[3pt]
kNN gate & 1,000 genes & \shortstack{7.9\\{\scriptsize [4.2, 11.8]}} & \shortstack{8.1\\{\scriptsize [4.4, 11.9]}} & \shortstack{1.1\\{\scriptsize [0.3, 2.2]}} & 12.1 (33) \\[3pt]
Mahalanobis gate & 1,000 genes & \shortstack{7.4\\{\scriptsize [3.7, 11.2]}} & \shortstack{6.4\\{\scriptsize [3.3, 10.0]}} & \shortstack{3.9\\{\scriptsize [1.9, 5.8]}} & 37.8 (37) \\[3pt]
Energy gate & 1,000 genes & \shortstack{6.8\\{\scriptsize [3.6, 10.6]}} & \shortstack{6.7\\{\scriptsize [3.3, 10.3]}} & \shortstack{0.8\\{\scriptsize [0.0, 1.9]}} & 11.1 (27) \\[3pt]
Split conformal & 1,000 genes & \shortstack{8.4\\{\scriptsize [4.7, 12.7]}} & \shortstack{5.0\\{\scriptsize [2.8, 7.8]}} & \shortstack{4.7\\{\scriptsize [2.8, 6.9]}} & 48.6 (35) \\[3pt]
CAVEAT (V only) & 1,000 genes & \shortstack{7.4\\{\scriptsize [4.0, 11.2]}} & \shortstack{6.1\\{\scriptsize [3.1, 9.4]}} & \shortstack{8.9\\{\scriptsize [6.1, 11.7]}} & 59.3 (54) \\[3pt]
CAVEAT (V+S) & 1,000 genes & \shortstack{2.1\\{\scriptsize [0.5, 4.3]}} & \shortstack{1.7\\{\scriptsize [0.3, 3.6]}} & \shortstack{7.5\\{\scriptsize [5.0, 10.3]}} & 81.8 (33) \\[3pt]
\addlinespace[5pt]
\multicolumn{6}{@{}l}{\textbf{LiveClin}} \\[4pt]
Forced & text + up to 3 stems & \shortstack{100.0\\{\scriptsize [97.4, 100.0]}} & \shortstack{93.6\\{\scriptsize [88.8, 96.7]}} & \shortstack{6.4\\{\scriptsize [3.3, 11.2]}} & 6.4 (171) \\[3pt]
Always abstain & text + up to 3 stems & \shortstack{0.0\\{\scriptsize [0.0, 2.7]}} & \shortstack{0.0\\{\scriptsize [0.0, 2.1]}} & \shortstack{0.0\\{\scriptsize [0.0, 2.1]}} & -- \\[3pt]
One-class gate & text + up to 3 stems & \shortstack{5.0\\{\scriptsize [2.0, 10.0]}} & \shortstack{4.7\\{\scriptsize [2.0, 9.0]}} & \shortstack{0.6\\{\scriptsize [0.0, 3.2]}} & 11.1 (9) \\[3pt]
Margin gate & text + up to 3 stems & \shortstack{19.1\\{\scriptsize [13.0, 26.6]}} & \shortstack{16.4\\{\scriptsize [11.2, 22.8]}} & \shortstack{2.3\\{\scriptsize [0.6, 5.9]}} & 12.5 (32) \\[3pt]
Entropy gate & text + up to 3 stems & \shortstack{19.1\\{\scriptsize [13.0, 26.6]}} & \shortstack{16.4\\{\scriptsize [11.2, 22.8]}} & \shortstack{2.9\\{\scriptsize [1.0, 6.7]}} & 15.2 (33) \\[3pt]
Ordinary conformal & text + up to 3 stems & \shortstack{0.0\\{\scriptsize [0.0, 2.6]}} & \shortstack{0.0\\{\scriptsize [0.0, 2.1]}} & \shortstack{1.2\\{\scriptsize [0.1, 4.2]}} & 100.0 (2) \\[3pt]
CAVEAT & text + up to 3 stems & \shortstack{0.0\\{\scriptsize [0.0, 2.7]}} & \shortstack{0.0\\{\scriptsize [0.0, 2.1]}} & \shortstack{0.6\\{\scriptsize [0.0, 3.2]}} & 100.0 (1) \\[3pt]
\addlinespace[5pt]
\multicolumn{6}{@{}l}{\textbf{CLadder}} \\[4pt]
Forced & 5 probes & \shortstack{100.0\\{\scriptsize [94.0, 100.0]}} & \shortstack{75.8\\{\scriptsize [67.2, 83.2]}} & \shortstack{24.2\\{\scriptsize [16.8, 32.8]}} & 24.2 (120) \\[3pt]
Always abstain & 5 probes & \shortstack{0.0\\{\scriptsize [0.0, 6.0]}} & \shortstack{0.0\\{\scriptsize [0.0, 3.0]}} & \shortstack{0.0\\{\scriptsize [0.0, 3.0]}} & -- \\[3pt]
Vocabulary gate, no expansion & 5 probes & \shortstack{6.7\\{\scriptsize [1.8, 16.2]}} & \shortstack{15.8\\{\scriptsize [9.8, 23.6]}} & \shortstack{20.8\\{\scriptsize [14.0, 29.2]}} & 56.8 (44) \\[3pt]
Dual gate, no expansion & 5 probes & \shortstack{1.7\\{\scriptsize [0.0, 8.9]}} & \shortstack{0.8\\{\scriptsize [0.0, 4.6]}} & \shortstack{19.2\\{\scriptsize [12.6, 27.4]}} & 95.8 (24) \\[3pt]
Reasoner may answer NONE & 5 probes & \shortstack{98.3\\{\scriptsize [91.1, 100.0]}} & \shortstack{77.5\\{\scriptsize [69.0, 84.6]}} & \shortstack{20.0\\{\scriptsize [13.3, 28.3]}} & 20.5 (117) \\[3pt]
NONE + calibrated confidence gate & 5 probes & \shortstack{0.0\\{\scriptsize [0.0, 6.0]}} & \shortstack{0.0\\{\scriptsize [0.0, 3.0]}} & \shortstack{0.0\\{\scriptsize [0.0, 3.0]}} & -- \\[3pt]
Log-probability gate (Qwen2.5-7B) & 5 probes & \shortstack{6.7\\{\scriptsize [1.8, 16.2]}} & \shortstack{7.5\\{\scriptsize [3.5, 13.8]}} & \shortstack{0.8\\{\scriptsize [0.0, 4.6]}} & 10.0 (10) \\[3pt]
Self-consistency gate (Qwen2.5-7B) & 5 probes & \shortstack{0.0\\{\scriptsize [0.0, 6.0]}} & \shortstack{0.0\\{\scriptsize [0.0, 3.0]}} & \shortstack{0.0\\{\scriptsize [0.0, 3.0]}} & -- \\[3pt]
Log-probability gate (Qwen2.5-32B) & 5 probes & \shortstack{10.0\\{\scriptsize [3.8, 20.5]}} & \shortstack{7.5\\{\scriptsize [3.5, 13.8]}} & \shortstack{2.5\\{\scriptsize [0.5, 7.1]}} & 25.0 (12) \\[3pt]
Self-consistency gate (Qwen2.5-32B) & 5 probes & \shortstack{0.0\\{\scriptsize [0.0, 6.0]}} & \shortstack{0.0\\{\scriptsize [0.0, 3.0]}} & \shortstack{0.0\\{\scriptsize [0.0, 3.0]}} & -- \\[3pt]
CAVEAT & 5 probes + query & \shortstack{3.2\\{\scriptsize [0.1, 16.7]}} & \shortstack{0.8\\{\scriptsize [0.0, 4.6]}} & \shortstack{35.0\\{\scriptsize [26.5, 44.2]}} & 97.7 (43) \\[3pt]
Verifier alone, expansion + probe & 5 probes + query & \shortstack{16.1\\{\scriptsize [5.5, 33.7]}} & \shortstack{6.7\\{\scriptsize [2.9, 12.7]}} & \shortstack{57.5\\{\scriptsize [48.1, 66.5]}} & 89.6 (77) \\[3pt]
\addlinespace[5pt]
\end{longtable}
\endgroup

\begingroup\small
\setlength{\tabcolsep}{3pt}
\setlength{\LTleft}{\fill}\setlength{\LTright}{\fill}
\setlength{\LTcapwidth}{\linewidth}
\begin{longtable}{@{}>{\raggedright\arraybackslash}p{.34\linewidth}cccc@{}}
\caption{\textbf{Comparators paired with selection verification.} Nine-sensor light-tunnel and 1,000-gene screen comparisons cited in the text. Each row combines its space/detector rule with the archived selection check. These differ from the gate-alone rows in Table~\ref{tab:au-comparators}. Entries are percentages with archived 95\% intervals; precision is conditional on commitment and $n$ counts commitments.}\label{tab:au-paired-selection}\\
\toprule
Space/detector rule & \shortstack{Wrong under\\omission} & \shortstack{Wrong,\\all units} & \shortstack{Correct,\\all units} & \shortstack{Precision\\(\%, $n$)} \\[3pt]
\midrule
\endfirsthead
\multicolumn{5}{l}{\small Table \thetable\ continued}\\
\toprule
Space/detector rule & \shortstack{Wrong under\\omission} & \shortstack{Wrong,\\all units} & \shortstack{Correct,\\all units} & \shortstack{Precision\\(\%, $n$)} \\[3pt]
\midrule
\endhead
\midrule\multicolumn{5}{r}{\small Continued on next page}\\
\endfoot
\bottomrule\endlastfoot
\multicolumn{5}{@{}l}{\textbf{Causal Chamber (9 sensors)}} \\[4pt]
CAVEAT & \shortstack{1.5\\{\scriptsize [0.0, 3.4]}} & \shortstack{0.5\\{\scriptsize [0.0, 1.4]}} & \shortstack{17.2\\{\scriptsize [9.6, 26.0]}} & 97 (113) \\[3pt]
Margin gate & \shortstack{7.9\\{\scriptsize [1.5, 16.3]}} & \shortstack{2.5\\{\scriptsize [1.1, 3.9]}} & \shortstack{8.0\\{\scriptsize [3.1, 13.9]}} & 76 (67) \\[3pt]
Centroid gate & \shortstack{8.9\\{\scriptsize [1.0, 19.7]}} & \shortstack{4.7\\{\scriptsize [3.4, 6.0]}} & \shortstack{0.3\\{\scriptsize [0.0, 0.9]}} & 6 (32) \\[3pt]
kNN gate & \shortstack{3.4\\{\scriptsize [1.0, 6.9]}} & \shortstack{2.7\\{\scriptsize [1.4, 4.1]}} & \shortstack{2.7\\{\scriptsize [0.9, 4.7]}} & 50 (34) \\[3pt]
Mahalanobis gate & \shortstack{1.0\\{\scriptsize [0.0, 2.5]}} & \shortstack{0.3\\{\scriptsize [0.0, 0.9]}} & \shortstack{15.7\\{\scriptsize [8.9, 23.0]}} & 98 (102) \\[3pt]
Energy gate & \shortstack{3.9\\{\scriptsize [1.0, 7.9]}} & \shortstack{1.7\\{\scriptsize [0.3, 3.4]}} & \shortstack{1.1\\{\scriptsize [0.0, 2.5]}} & 39 (18) \\[3pt]
\addlinespace[5pt]
\multicolumn{5}{@{}l}{\textbf{Jurkat CRISPRi (1,000 genes)}} \\[4pt]
CAVEAT & \shortstack{1.4\\{\scriptsize [0.2, 2.9]}} & \shortstack{1.1\\{\scriptsize [0.3, 2.2]}} & \shortstack{3.1\\{\scriptsize [1.5, 4.7]}} & 73 (30) \\[3pt]
Global-distance gate & \shortstack{1.0\\{\scriptsize [0.2, 2.0]}} & \shortstack{0.8\\{\scriptsize [0.1, 1.8]}} & \shortstack{1.5\\{\scriptsize [0.4, 2.8]}} & 65 (17) \\[3pt]
Cosine gate & \shortstack{4.0\\{\scriptsize [1.9, 6.7]}} & \shortstack{2.4\\{\scriptsize [1.1, 3.9]}} & \shortstack{3.1\\{\scriptsize [1.5, 5.0]}} & 56 (39) \\[3pt]
Fixed-multiscale gate & \shortstack{1.0\\{\scriptsize [0.0, 2.2]}} & \shortstack{0.7\\{\scriptsize [0.0, 1.7]}} & \shortstack{3.1\\{\scriptsize [1.7, 4.7]}} & 81 (27) \\[3pt]
Distance-margin gate & \shortstack{7.6\\{\scriptsize [4.6, 11.2]}} & \shortstack{5.4\\{\scriptsize [3.2, 7.9]}} & \shortstack{6.9\\{\scriptsize [4.7, 9.3]}} & 56 (89) \\[3pt]
kNN gate & \shortstack{0.2\\{\scriptsize [0.0, 0.7]}} & \shortstack{0.3\\{\scriptsize [0.0, 0.8]}} & \shortstack{1.1\\{\scriptsize [0.3, 2.2]}} & 80 (10) \\[3pt]
Mahalanobis gate & \shortstack{0.5\\{\scriptsize [0.0, 1.2]}} & \shortstack{0.4\\{\scriptsize [0.0, 1.1]}} & \shortstack{0.6\\{\scriptsize [0.0, 1.2]}} & 57 (7) \\[3pt]
Energy gate & \shortstack{0.7\\{\scriptsize [0.0, 1.7]}} & \shortstack{0.7\\{\scriptsize [0.0, 1.7]}} & \shortstack{0.8\\{\scriptsize [0.1, 1.8]}} & 55 (11) \\[3pt]
\addlinespace[5pt]
\multicolumn{5}{@{}l}{\textbf{HepG2 CRISPRi (1,000 genes)}} \\[4pt]
CAVEAT & \shortstack{2.1\\{\scriptsize [0.5, 4.3]}} & \shortstack{1.7\\{\scriptsize [0.3, 3.6]}} & \shortstack{7.5\\{\scriptsize [5.0, 10.3]}} & 82 (33) \\[3pt]
Global-distance gate & \shortstack{1.1\\{\scriptsize [0.0, 2.7]}} & \shortstack{0.6\\{\scriptsize [0.0, 1.4]}} & \shortstack{1.4\\{\scriptsize [0.3, 2.8]}} & 71 (7) \\[3pt]
Cosine gate & \shortstack{1.6\\{\scriptsize [0.0, 3.7]}} & \shortstack{0.8\\{\scriptsize [0.0, 1.9]}} & \shortstack{3.9\\{\scriptsize [1.9, 5.8]}} & 82 (17) \\[3pt]
Fixed-multiscale gate & \shortstack{3.2\\{\scriptsize [1.0, 5.8]}} & \shortstack{1.9\\{\scriptsize [0.6, 3.6]}} & \shortstack{6.4\\{\scriptsize [4.2, 8.9]}} & 77 (30) \\[3pt]
Distance-margin gate & \shortstack{7.9\\{\scriptsize [4.3, 12.0]}} & \shortstack{4.4\\{\scriptsize [2.5, 6.9]}} & \shortstack{9.4\\{\scriptsize [6.7, 12.5]}} & 68 (50) \\[3pt]
kNN gate & \shortstack{1.1\\{\scriptsize [0.0, 2.7]}} & \shortstack{0.8\\{\scriptsize [0.0, 2.2]}} & \shortstack{0.6\\{\scriptsize [0.0, 1.4]}} & 40 (5) \\[3pt]
Mahalanobis gate & \shortstack{0.5\\{\scriptsize [0.0, 1.6]}} & \shortstack{0.3\\{\scriptsize [0.0, 0.8]}} & \shortstack{2.5\\{\scriptsize [1.1, 4.2]}} & 90 (10) \\[3pt]
Energy gate & \shortstack{0.5\\{\scriptsize [0.0, 1.6]}} & \shortstack{0.3\\{\scriptsize [0.0, 0.8]}} & \shortstack{0.3\\{\scriptsize [0.0, 0.8]}} & 50 (2) \\[3pt]
\addlinespace[5pt]
\end{longtable}
\endgroup

\begin{table}[!htbp]
\centering\small
\setlength{\tabcolsep}{3pt}
\caption{\textbf{Matched and borrowed selection thresholds.} Matched calibrates the selection statistic on selection failures; borrowed calibrates it on space failures. The archived statistic is a higher-is-better margin, passing when it exceeds its threshold. The threshold-order column counts rotations with a finite matched threshold and $\tau_{S\mid V}\geq\tau_{S\mid S}$. Compatible and selection-null pass columns apply the selection threshold alone, not the full commitment rule. Between counts compatible units whose margins lie between the two cutoffs, irrespective of their order.}
\label{tab:au-null-matched}
\begin{tabularx}{\linewidth}{@{}>{\raggedright\arraybackslash}Xcccccc@{}}
\toprule
Setting & \shortstack{Threshold\\order} & \shortstack{Compatible\\matched} & \shortstack{Compatible\\borrowed} & Between & \shortstack{S-null\\matched} & \shortstack{S-null\\borrowed} \\[3pt]
\midrule
Light, 3 sensors & 28/29 & 163/184 & 42/184 & 123 & 24/251 & 2/251 \\[3pt]
Light, 9 sensors & 29/29 & 308/332 & 51/332 & 257 & 14/103 & 0/103 \\[3pt]
Wind, 3 sensors & 4/21 & 28/171 & 13/171 & 23 & 3/60 & 0/60 \\[3pt]
Wind, 11 sensors & 2/21 & 14/222 & 27/222 & 11 & 0/9 & 0/9 \\[3pt]
\bottomrule
\end{tabularx}
\end{table}

\subsection{The reasoner proposes the space}
\label{app:proposer}
In the post-hoc Phase~21 study, the reasoner receives the story, named
variables, and five base probes for the same 120 test worlds. It
proposes up to four DAGs and selects one, without a supplied candidate
space. \CAVE{} verifies the proposals with its frozen map. A space
null has no compatible graph; a selection null has one but the
reasoner selects an incompatible graph. On Reject/Revise, the
certificate is returned and the reasoner proposes again. On Query,
the \CAVE{} probe is acquired. Every arm is reverified. Proposed
edges use the same deterministic coefficients as supplied graphs, so
both are scored identically.

We run Qwen2.5-7B, -14B, -32B, and phi-4, each in 4-bit precision.
When an arm has fewer than three selection-null calibration worlds,
the implementation reports V-only results. Small-null relaxed
selection levels are .125 for 7B initially, \(1/6\) after its revision,
and .25 after phi-4 revision. These do not certify selection failure
at .10. Table~\ref{tab:au-proposed-spaces} labels the gate configuration
for each reported arm.

Forced commitment is wrong in 70, 40, 31, and 32 of 120 worlds for
7B, 14B, 32B, and phi-4, respectively. Every commitment from an
inadequate proposed space is wrong. Verification without revision
reduces wrong commitments to five for 7B and zero for the other
three models, using the gate configurations shown in the table.
Certificate-guided revision raises proposal adequacy from 48\% to
62\% for 7B, 79\% to 92\% for 14B, and 78\% to 81\% for phi-4.
The table reports correct commitments, inadequate-space errors, and
precision for revision alone and with a random or selected probe;
precision in these repair arms is 92--100\%.

\begingroup\small
\setlength{\tabcolsep}{3pt}
\setlength{\LTleft}{\fill}\setlength{\LTright}{\fill}
\setlength{\LTcapwidth}{\linewidth}
\begin{longtable}{@{}>{\raggedright\arraybackslash}p{.28\linewidth}ccccccc@{}}
\caption{\textbf{Verification when the reasoner proposes the candidates (post hoc).} Each model uses 120 test worlds. Adequacy is the percentage with a task-compatible proposal. Wrong/correct and exact-graph commitments are counts; wrong on inadequate spaces is a subgroup count/denominator. Precision is conditional on commitment, with the number committed in parentheses. Gate labels identify V-only versus V+S outputs; the relaxed selection levels are specified in the accompanying text. The identical repeated revision rows for Qwen2.5-32B are omitted.}\label{tab:au-proposed-spaces}\\
\toprule
Policy & Gate & \shortstack{Adeq.\\(\%)} & Wrong & Correct & \shortstack{Wrong on\\inadequate} & \shortstack{Precision\\(\%, $n$)} & Exact \\[3pt]
\midrule
\endfirsthead
\multicolumn{8}{l}{\small Table \thetable\ continued}\\
\toprule
Policy & Gate & \shortstack{Adeq.\\(\%)} & Wrong & Correct & \shortstack{Wrong on\\inadequate} & \shortstack{Precision\\(\%, $n$)} & Exact \\[3pt]
\midrule
\endhead
\midrule\multicolumn{8}{r}{\small Continued on next page}\\
\endfoot
\bottomrule\endlastfoot
\multicolumn{8}{@{}l}{\textbf{Qwen2.5-7B}} \\[4pt]
Forced & -- & 48 & 70 & 50 & 62/62 & 42 (120) & 28 \\[3pt]
Verify, no revision & V+S & 48 & 5 & 29 & 5/62 & 85 (34) & 28 \\[3pt]
Revise & V+S & 62 & 3 & 33 & 3/46 & 92 (36) & 30 \\[3pt]
Revise + random probe & V+S & 62 & 2 & 33 & 2/46 & 94 (35) & 30 \\[3pt]
Revise + selected probe & V+S & 62 & 2 & 33 & 2/46 & 94 (35) & 30 \\[3pt]
\addlinespace[5pt]
\multicolumn{8}{@{}l}{\textbf{Qwen2.5-14B}} \\[4pt]
Forced & -- & 79 & 40 & 80 & 25/25 & 67 (120) & 64 \\[3pt]
Verify, no revision & V+S & 79 & 0 & 64 & 0/25 & 100 (64) & 64 \\[3pt]
Revise & V+S & 92 & 0 & 75 & 0/10 & 100 (75) & 67 \\[3pt]
Revise + random probe & V+S & 92 & 0 & 79 & 0/10 & 100 (79) & 68 \\[3pt]
Revise + selected probe & V+S & 92 & 0 & 76 & 0/10 & 100 (76) & 68 \\[3pt]
\addlinespace[5pt]
\multicolumn{8}{@{}l}{\textbf{Qwen2.5-32B}} \\[4pt]
Forced & -- & 75 & 31 & 89 & 30/30 & 74 (120) & 71 \\[3pt]
Verify, no revision & V & 75 & 0 & 75 & 0/30 & 100 (75) & 71 \\[3pt]
\addlinespace[5pt]
\multicolumn{8}{@{}l}{\textbf{phi-4}} \\[4pt]
Forced & -- & 78 & 32 & 88 & 26/26 & 73 (120) & 40 \\[3pt]
Verify, no revision & V & 78 & 0 & 42 & 0/26 & 100 (42) & 40 \\[3pt]
Revise & V+S & 81 & 0 & 64 & 0/23 & 100 (64) & 49 \\[3pt]
Revise + random probe & V+S & 81 & 0 & 61 & 0/23 & 100 (61) & 50 \\[3pt]
Revise + selected probe & V+S & 81 & 0 & 54 & 0/23 & 100 (54) & 48 \\[3pt]
\addlinespace[5pt]
\end{longtable}
\endgroup

\subsection{Limitations}
\label{app:limitations}
The physical experiments have few independent families, 29 in the light tunnel and 21 in the wind tunnel, so their family-bootstrap intervals are wide, and wind-tunnel identification may partly reflect recording background rather than the causal signal (Appendix~\ref{app:wind-tunnel}). LiveClin is retrospective: published case reports rather than live cases, with the recorded diagnosis as the reference. The LLM trial controls candidate availability and ambiguity by construction, so its regimes are stress panels rather than a deployment mixture. The learned space-score power study uses simulated data. The action guard is deliberately worst-case over the retained candidates; a weighted rule would raise coverage at the price of calibrated candidate probabilities, which the proposer does not supply. The null-specific guarantee is population-level and may fail under distribution shift without additional assumptions and recalibration \citep{barber2023beyond}; any change to the proposer, retrieval, score, query rule, or stopping rule defines a new pipeline and requires fresh calibration (Appendix~\ref{app:adaptive-calibration}).

\clearpage
\section{Additional theory and diagnostic comparisons}
\label{app:rev-extensions}
These analyses extend the submitted protocols without changing their primary counts. Controlled sensing studies isolate acquisition and terminal verification; fixed-record replays examine the limits of the available natural-data workflows. They are additional analyses, not prespecified primary endpoints of the original experiments.

\subsection{What admissible interventions reveal}
\label{app:rev-causal}
\paragraph{Proof of Proposition~\ref{prop:rev-restricted}.}
Use task queries \(q_X=\operatorname{do}(X=1,Z=0)\) and \(q_Z=\operatorname{do}(X=0,Z=1)\), and total variation as the discrepancy between response laws. The candidates have coefficients \((-2,0)\) and \((2,0)\). In the adequate population the operative mechanism is one of these. In the inadequate population it has the same \(a\in\{-2,2\}\), but \(b\in\{-d,d\}\). On \(q_Z\), every candidate predicts \(\operatorname{Bernoulli}(1/2)\), whereas the operative mechanism predicts \(\operatorname{Bernoulli}(\sigma(b))\). Its discrepancy is \(\sigma(d)-1/2>\epsilon\), so no candidate is task-compatible. Compatibility therefore uses Definition~\ref{def:adequacy}, not a separate coefficient-distance criterion.

Couple the two populations with the same \(a\), initial information, independent external randomness, and sequence of response noises. The joint law of \(a\) and initial information is the same in both populations. Identical histories produce identical interventions or stopping decisions. When \(Z=0\), the next response depends on \(aX\), not on \(b\). Induction through the finite horizon, padding after stopping, gives identical complete transcripts. This includes any common independent calibration randomness used by the terminal rule. Commitment is an event determined by that transcript, so it has the same probability in both populations. Correct commitment is a subset of commitment, proving the stated bound.

More generally, if \(P_A^\varpi,P_V^\varpi\) are the transcript laws under adequate and inadequate spaces for a fixed policy, the event definition of total variation gives
\[
\Pr(\text{correct commitment}\mid (H_0^V)^c)
\leq \min\{1,\alpha_V+\operatorname{TV}(P_A^\varpi,P_V^\varpi)\}.
\]
This is a specialization of the standard testing bound to the accessible causal evidence, not an optimality claim for the implemented acquisition rule.

\paragraph{A query that tests a shared assumption.}
For a bundle of \(m\) independent responses from the same mechanism to \(q_Z\), let \(K\) count positive responses. With equal probabilities for the two signs of \(b\),
\[
K\mid (H_0^V)^c\sim\operatorname{Bin}(m,1/2),\qquad
K\mid H_0^V\sim\tfrac12\operatorname{Bin}(m,\sigma(d))+
                         \tfrac12\operatorname{Bin}(m,\sigma(-d)).
\]
For \(m=1\), the laws agree. For \(m\geq2\) and \(d>0\), they differ: the probability that the first two responses are positive is \(1/4\) in the adequate population and \(1/4+(\sigma(d)-1/2)^2\) in the inadequate population. Equal single-query marginals thus need not imply equal joint transcript laws. At \(m=12,d=2\), the total variation of the count laws is approximately .809. This is an exact population calculation, not a measured commitment rate.

\begin{figure}[!htbp]
\centering
\includegraphics[width=\linewidth]{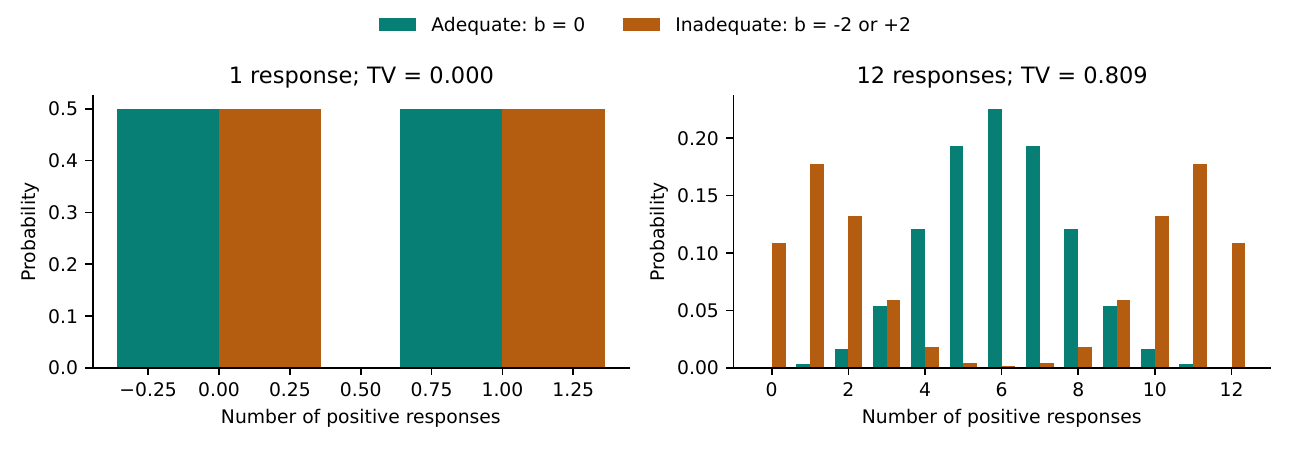}
\caption{\textbf{One marginal response can hide what a response bundle reveals.} Exact count laws for the intervention \(\operatorname{do}(X=0,Z=1)\), with \(d=2\). The inadequate population mixes \(b=-2\) and \(b=2\) across incidents; \(b\) stays fixed within each bundle. The single-response laws coincide, while twelve responses distinguish them. This analytical illustration does not report empirical \CAVE{} performance.}
\label{fig:rev-causal}
\end{figure}

\paragraph{Noisy repeated observations.}
Suppose each response to \(\operatorname{do}(X=0,Z=1)\) is independently replaced
by a fair bit with known probability \(\eta<1\), with the omitted coefficient
\(b\in\{-d,d\}\) fixed within an incident. Put
\(\delta=(1-\eta)(\sigma(d)-1/2)>0\). For \(n\) conditionally independent responses,
\[
K\mid A\sim\operatorname{Bin}(n,1/2),\qquad
K\mid V\sim\tfrac12\operatorname{Bin}(n,1/2+\delta)
             +\tfrac12\operatorname{Bin}(n,1/2-\delta),
\]
where \(A\) denotes adequacy and \(V\) inadequacy. The space test
\(\psi_n=\mathbf1\{|K/n-1/2|\leq\delta/2\}\) satisfies
\[
\Pr_V(\psi_n=1)\leq e^{-n\delta^2/2},\qquad
\Pr_A(\psi_n=1)\geq 1-2e^{-n\delta^2/2}.
\]
Under either omitted sign, passing requires a one-sided deviation of at least
\(\delta/2\); under adequacy, rejection requires one of two such deviations.
Hoeffding's inequality gives the bounds. Thus
\(n\geq\lceil2\log(1/\alpha)/\delta^2\rceil\) suffices for V acceptance at most
\(\alpha\) and adequate retention at least \(1-2\alpha\). At \(d=2,\alpha=.10\),
the sufficient counts are 32 at \(\eta=0\) and 89 at \(\eta=.4\).
These are conservative population calculations under the specified noise law,
not empirical commitment rates or a guarantee of correct selection.

\paragraph{A diagnosability relation.}
For a fixed admissible query menu, mechanisms with the same initial observable
law and the same conditional response kernel after every accessible history
are observationally equivalent under that menu. Equality is an equivalence
relation; induction over actions, responses and stopping gives equal transcript
laws under any common finite adaptive policy. Enlarging the menu can split, but
not merge, these equivalence classes. A calibrated threshold set need not be one
such class, and tolerance-based task compatibility need not be transitive.
This distinguishes diagnosability of the observation model from the empirical
uncertainty set returned by a verifier.

\paragraph{What is and is not causal here.}
The structural model supplies predictions for interventions and determines which effects the task requires. The rank-calibration argument itself is generic. A diagnosis label or an observational association does not identify an unmeasured intervention effect without further assumptions. Likewise, an unexplained measurement may reflect an omitted mechanism, a measurement error, or an inadequate scoring model. If these possibilities induce the same transcript law, neither \CAVE{} nor a sensing optimizer can distinguish them from that evidence alone. A model-expanded Bayesian design can target the discrepancy, as in \citet{revCatanach2023}; the comparison is not between causal verification and an inherently closed-world definition of VoI.

\subsection{Verified value and finite historical support}
\label{app:rev-value}
Equation~\eqref{eq:finite_verified_yield} evaluates the correct commitments supported by an actual verifier and a finite historical sample. This differs from choosing a measurement solely by candidate separation, and from optimizing over an unrestricted terminal rule. All objectives require a specified observation model, costs, and terminal actions. A declaration of the objective does not establish that a particular heuristic optimizes it.

\paragraph{The ideal two-null frontier.}
Fix a one-step query \(q\), proposal and selection workflow, and finite observable transcript \(F\). Let \(C_q\) denote compatible terminal selection, \(u_q(f)=\Pr_q(F=f,C_q)\), \(b_{jq}(f)=\Pr_q(F=f,H_0^j)\), and \(\nu_{jq}=\sum_f b_{jq}(f)\). A randomized terminal commitment rule \(\varphi(f)\in[0,1]\) has frontier
\begin{equation}
\begin{aligned}
\mathcal B_q&=\max_{0\leq\varphi\leq1}\sum_f u_q(f)\varphi(f),\\
&\qquad\text{subject to }\sum_f b_{jq}(f)\varphi(f)\leq\alpha_j\nu_{jq}
\quad(j\in\{V,S\}),\\
&=\min_{\eta_V,\eta_S\geq0}\Bigl\{\sum_j\eta_j\alpha_j\nu_{jq}
+\sum_f[u_q(f)-\eta_Vb_{Vq}(f)-\eta_Sb_{Sq}(f)]_+\Bigr\}.
\end{aligned}
\label{eq:rev-frontier}
\end{equation}
For the dual expression, attach nonnegative multipliers to the two constraints. Maximization of the Lagrangian over each \(\varphi(f)\in[0,1]\) gives the positive-part term. Finite linear-program duality gives equality because the primal is feasible and bounded. The expression assigns separate costs to accepting the two failure populations. This uses established class-constrained optimization, related to cost-sensitive Neyman--Pearson classification \citep{revTian2025}. It can also be implemented as a composite scalar score; it does not prove that two scalar scores are necessary. A genuinely absent null gives a vacuous constraint, but an empty empirical bank does not establish that a null is absent.

For the same selector and outcome law, ordinary terminal utility
with rewards +1 for correct commitment, -4 for wrong commitment,
and zero for deferral instead optimizes
\[
U_q=\max_{0\leq\varphi\leq1}
\sum_f\bigl[u_q(f)-4b_{Vq}(f)-4b_{Sq}(f)\bigr]\varphi(f).
\]
Its gross EVSI is \(U_q-U_0\). This utility fixes both failure
penalties at four, whereas Equation~\eqref{eq:rev-frontier}
specifies separate acceptance budgets whose dual multipliers
give the corresponding penalties. When the selector chooses
the posterior-max candidate under the closed model, the
terminal utility becomes
\(W(\pi)=\max\{0,5\max_i\pi_i-4\}\), as used in
Appendix~\ref{app:rb-acquisition-extension}.
Both acquisition values use the standard before-and-after
decision-value construction.

\paragraph{Acquisition value and its relation to VoI.}
With \(q=0\) denoting no acquisition and \(c(0)=0\), the corresponding
one-step net value is \(\mathcal B_q-\mathcal B_0-\lambda c(q)\).
This is the standard before-and-after decision-value construction, using
correct commitment under two failure constraints as its terminal objective.
Its inputs are the joint transcript laws of compatible selection and both
failure populations, including inadequacy; a posterior restricted to the listed
candidates does not supply the latter law. Model-expanded experimental design
can also value discrepancy-revealing evidence \citep{revCatanach2023}.
Computing the value requires known or
estimated outcome laws. Calibration instead controls the frozen workflow's
terminal acceptance under null exchangeability, without requiring a correct
planner posterior. Equation~\eqref{eq:rev-frontier} optimizes an unrestricted
terminal rule; the finite-history rank implementation has the yield below.

\paragraph{The yield of the implemented ranks.}
Freeze a workflow and its score functions before calibration. First consider commitment whenever both gates in Equation~\eqref{eq:vocabulary-rank} pass, without the additional singleton requirement. Conditional on null-bank sizes \(n_V,n_S\), assume independent IID draws within and between the banks and an independent test incident. For its observable transcript \(f\), define
\[
\begin{aligned}
R_j(f)&:=\Pr(A_j(O^j)\leq A_j(f)\mid H_0^j),
& k_j&=\lfloor\alpha_j(n_j+1)\rfloor,\\
\Psi(n,k,r)&:=\Pr\{\operatorname{Bin}(n,r)\leq k-1\}.
\end{aligned}
\]
with \(\Psi(n,0,r)=0\). Writing \(u(df)=\Pr(F\in df,C)\), the expected correct two-gate acceptance is exactly
\begin{equation}
J^{(2)}_{n_V,n_S}
=\int \Psi(n_V,k_V,R_V(f))\Psi(n_S,k_S,R_S(f))\,u(df).
\label{eq:rev-finite-yield}
\end{equation}
Indeed, passing gate \(j\) is equivalent to at most \(k_j-1\) bank scores being no larger than the test score. This count is binomial. The two counts are independent conditional on the test transcript and bank sizes, although the two test scores need not be independent. Integration proves the expression. Adding a singleton or action requirement can only reduce this yield; Equation~\eqref{eq:rev-finite-yield} is not an equality for arbitrary extra calibration-dependent filters.

The sensing experiments break ties lexicographically with independent uniforms, using the same test uniform \(v\) at both gates. For that version replace \(R_j(f)\) by
\(R_j(f,v)=\Pr(A_j<A_j(f)\mid H_0^j)+v\Pr(A_j=A_j(f)\mid H_0^j)\)
and integrate the product over \(v\in[0,1]\). This states the tie convention explicitly rather than treating randomized and weak ranks as identical implementations.

\begin{proposition}[Historical support limits rank-based yield]
\label{prop:rev-support}
Let \(N\) IID historical incidents be processed by a frozen workflow, with null probabilities \(\nu_V,\nu_S\), and let \(N_V,N_S\) be its resulting bank sizes. For the ranks of Equation~\eqref{eq:vocabulary-rank}, or their lexicographic version, put \(m_j=\lceil1/\alpha_j\rceil-1\). Any commitment rule requiring both ranks to pass satisfies
\[
J_N\leq\Pr(C)\Pr(N_V\geq m_V,N_S\geq m_S)
\leq\Pr(C)\min_{j\in\{V,S\}}\Pr\{\operatorname{Bin}(N,\nu_j)\geq m_j\}.
\]
\end{proposition}
\emph{Proof.} If either bank has fewer than \(m_j\) cases, its smallest possible rank exceeds \(\alpha_j\), so commitment is impossible. Otherwise correct commitment is a subset of \(C\). The new incident is independent of the historical bank counts. Average over the counts and bound the intersection probability by either marginal probability. The result concerns this rank implementation, not every possible safe decision rule.

An improved selector can reduce selection failures so much that a population sample contains too few S-null cases to calibrate a productive gate. This explains why greater unverified accuracy need not increase finite-sample verified yield. It does not contradict the nonnegative ideal value of additional information: an unrestricted policy can ignore information, whereas a changed selector and recalibrated implementation need not attain that optimum. Targeted collection of rare failures can help only if the collected cases represent the target distribution within that null.

\subsection{Historical adjudication without invented labels}
\label{app:rev-labels}
Historical labels refer to the declared task and frozen candidate list, not necessarily to complete discovery of the operative mechanism. Independent outcomes can establish that the selected candidate is compatible (C), that it is incompatible while an alternative is compatible (S), or that every represented candidate is incompatible (V). Ruling out only the selected candidate leaves \(\{V,S\}\); it does not establish an inadequate space. An unexplained service log or an unresolved medical diagnosis is not automatically a V label.

Partial-label conformal methods already accommodate set-valued calibration labels \citep{revJavanmardi2023}. Here a conservative completion of the two null banks retains every incident in the original sampling frame. Let each independently adjudicated set \(L_i\subseteq\{C,V,S\}\) contain the true status. For null \(j\), define \(D_j=\{i:L_i=\{j\}\}\), \(U_j=\{i:j\in L_i,L_i\ne\{j\}\}\), \(d_j(t)=\sum_{i\in D_j}\mathbf1\{A_j(O_i)\leq t\}\), and \(u_j(t)=\sum_{i\in U_j}\mathbf1\{A_j(O_i)\leq t\}\).

\begin{proposition}[Conservative completion of a null bank]
\label{prop:rev-partial}
The largest lower-tail rank over all label assignments permitted by the sets is
\[
p_j^{\mathrm{rob}}(t)=\frac{1+d_j(t)+u_j(t)}{1+|D_j|+u_j(t)}.
\]
If the sets contain the true labels and the complete-label calibration satisfies the original null-exchangeability assumptions, commitment only when both robust ranks are at most \(\alpha_j\) preserves each null-specific marginal bound. Narrowing sound label sets cannot increase the robust rank.
\end{proposition}
\emph{Proof.} Adding a possible-null score at or below \(t\) increases both numerator and denominator and cannot decrease the rank. Adding a score above \(t\) increases only the denominator and cannot increase it. Hence the maximum includes every optional low score and excludes every optional high score. It dominates the complete-label rank pointwise, because the true assignment is feasible. Robust acceptance is therefore a subset of complete-label acceptance. Apply the rank guarantee, averaging over the true bank counts. Narrower label sets restrict the maximization domain, proving monotonicity. Cross-case label constraints can make the displayed maximum conservative but do not invalidate the domination.

This extension needs sound adjudication and a representative original sample; it does not infer missing causes from unlabelled logs. If every label remains \(\{C,V,S\}\), both robust ranks equal one and the method withholds. In a synthetic score-dependent missingness stress test at nominal .10, dropping unresolved records accepts 91.366\% of V-null incidents, conservative completion accepts 0.843\%, and complete labels accept 9.615\%. These are simulation results, not clinical rates. The method protects terminal verification; it does not identify the unobserved branch outcomes needed to train an acquisition policy.

\subsection{Observation quality and conservative verification}
\label{app:rb-observations}
The evidence estimate in Stage I is modality-specific: repeated intervention
responses in the physical studies, measured expression under perturbations in
the biological studies, graph-implied effects in controlled reasoning, and
cross-encoder support in the original clinical study. The last is a proxy
score, not an identified interventional distribution. Noise, missingness and
collection policy must be represented in the frozen workflow; a large
discrepancy does not distinguish a missing explanation from corrupted evidence.

\paragraph{Bounded score uncertainty.}
Fix the candidates, selection and workflow. For each relevant historical and
test score suppose intervals $[L_i^j,U_i^j]$ and $[L_*^j,U_*^j]$ are available.
Historical possible-status sets are as in Appendix~\ref{app:rev-labels}.
Assume the complete-label latent scores satisfy the original null-specific
exchangeability assumptions for the frozen workflow and independent test incident.
Conditional on the test incident being a $j$-null, assume that all true
historical statuses lie in those sets and all relevant latent scores lie in
their intervals jointly with probability at least $1-\delta_j$.
This is conditional \emph{joint} containment, not separate pointwise coverage.
Write $D_j$ for definite $j$ labels, $U_j$ for optional $j$ labels, and
\[
d_j(u)=\sum_{i\in D_j}\mathbf1\{L_i^j\leq u\},\qquad
o_j(u)=\sum_{i\in U_j}\mathbf1\{L_i^j\leq u\},\qquad
\overline p_j=
\frac{1+d_j(U_*^j)+o_j(U_*^j)}{1+|D_j|+o_j(U_*^j)}.
\]
Requiring both conservative ranks to pass, together with existing terminal
checks, gives
\[
\Pr(\mathsf{Commit}\mid H_0^j)\leq\min\{1,\alpha_j+\delta_j\}.
\]
On containment, each true comparison $A_i^j\leq A_*^j$ implies
$L_i^j\leq U_*^j$. The largest feasible rank includes all optional low
comparisons and excludes optional high comparisons, so $\overline p_j$
dominates the complete-label latent rank. Rank validity and the containment
failure probability prove the bound. Extra cross-incident restrictions can
make this expression conservative. Testing at $\alpha_j-\delta_j$, when
positive and justified, restores an $\alpha_j$ upper bound. The result does
not estimate $\delta_j$ from the discrepancy itself.

\paragraph{One way to obtain intervals.}
For a fixed prediction $m_{hq}$ and measurement satisfying
$|y_q-y_q^*|\leq r_q$, squared-residual bounds are
$\ell_{hq}=\max\{|m_{hq}-y_q|-r_q,0\}^2$ and
$u_{hq}=(|m_{hq}-y_q|+r_q)^2$. Aggregate over the same query bundle to obtain
candidate bounds $\ell_h,u_h$. Then
\[
L_V=\min_h\ell_h,\quad U_V=\min_h u_h,\qquad
L_S=\ell_{\widehat h}-\min_{h\ne\widehat h}u_h,\quad
U_S=u_{\widehat h}-\min_{h\ne\widehat h}\ell_h.
\]
The bounds must concern the same fixed selection and candidates. Unbounded
missing measurements can make the intervals uninformative and force withholding.
No such clinical measurement radius was estimated or validated in LiveClin.

\paragraph{Historical witnesses and an identifiability limit.}
Independent bounds on task consequences can sometimes rule out every candidate
without identifying the missing mechanism. For compatibility
$\max_q|m_{hq}-\theta_q|\leq\epsilon$, valid response intervals give
\[
\ell_h=\max_{q\text{ measured}}\max\{|m_{hq}-y_q|-r_q,0\},\qquad
u_h=\max_{q\text{ task}}(|m_{hq}-y_q|+r_q),
\]
with infinite upper bounds for unmeasured coordinates. Ruling out all candidates
($\ell_h>\epsilon$ for each $h$) witnesses V; ruling out the selection and
certifying an alternative ($u_h\leq\epsilon$) witnesses S. Otherwise retain
all possible statuses. These witnesses require valid estimates of the same
consequences predicted by the candidates, not arbitrary observational associations.

Without justified observation bounds, an adequate candidate predicting zero
with an unknown sensor bias of one and an inadequate candidate with an unbiased
true response of one both produce the transcript $y=1$. No rule using only
that transcript can always distinguish the two explanations. An independent
measurement channel or restrictions on bias are needed. This limitation applies
to verification and VoI alike; it does not assert that robust sensing methods
ignore sensor faults.

\subsection{One-step and sequential sensing comparisons}
\label{app:rev-sensing}
\paragraph{One-step protocol.}
The additional study compares seven acquisition rules across eight controlled conditions, with both a fixed initial selector and evidence-based reselection. Each of twelve repetitions uses 2,000 final-calibration and 5,000 test incidents, at \(\alpha_V=\alpha_S=.10\). All query choices are frozen using training/development data before independent final calibration. Historical records supply the outcomes of every potential query branch and its C/V/S status; this complete information is supplied by the SCM, not inferred from unlabelled real records. Ordinary expected value of sample information (EVSI) uses reward +1 for correct commitment, loss 4 for wrong commitment, and query cost .02. The frontier rule estimates Equation~\eqref{eq:rev-frontier}; the verifier-aware rule evaluates the actual verifier on development records; the finite-calibration-yield rule averages over 64 simulated calibration banks from the training-estimated law. None uses test outcomes to choose a query.

\begin{table}[!htbp]
\centering\footnotesize\setlength{\tabcolsep}{3pt}
\caption{\textbf{One-step acquisition with a fixed initial selection.} Mean correct/wrong commitment percentages and mean cost, written C/W; cost, over twelve repetitions. All columns use the same dual terminal verifier, calibrated separately for the complete workflow. Equal nominal levels do not ensure equal realized error. All eight conditions are shown.}
\label{tab:rev-one-step}
\begin{tabular}{@{}lrrrr@{}}
\toprule
Condition & EVSI + dual & Frontier + dual & Verifier-aware & Finite-cal. yield \\
\midrule
Heterogeneous & 27.72/4.44; 0.020 & 27.72/4.44; 0.020 & 27.72/4.44; 0.020 & 27.33/4.46; 0.020 \\
Strong omission signal & 30.24/3.54; 0.020 & 26.75/4.71; 0.020 & 29.41/3.82; 0.020 & 29.75/3.62; 0.020 \\
Noisy measurements & 0.13/0.06; 0.002 & 1.72/0.74; 0.020 & 7.42/4.94; 0.020 & 7.42/4.94; 0.020 \\
Less inadequacy & 43.48/2.25; 0.020 & 42.92/2.22; 0.020 & 44.41/2.26; 0.020 & 44.41/2.26; 0.020 \\
More inadequacy & 9.43/4.55; 0.020 & 9.89/5.13; 0.020 & 10.07/5.57; 0.020 & 10.11/6.72; 0.020 \\
Weak omission signal & 4.70/5.01; 0.000 & 6.38/5.01; 0.020 & 4.99/4.97; 0.005 & 5.25/4.99; 0.008 \\
Homogeneous queries & 5.17/5.33; 0.000 & 5.10/4.92; 0.018 & 5.17/5.33; 0.000 & 5.17/5.33; 0.000 \\
Uninformative queries & 4.82/4.90; 0.000 & 4.56/4.74; 0.020 & 4.82/4.90; 0.000 & 4.82/4.90; 0.000 \\
\bottomrule
\end{tabular}

\end{table}

The finite-calibration estimator improves on the direct frontier estimate in some settings, but does not consistently improve on EVSI or development-based verification. The noisy setting buys additional correct and wrong commitments; it is not a matched-error dominance result. A richer query can also improve raw reselection while leaving too few historical S failures for the finite rank implementation. Thus the ideal frontier, acquisition-law estimation, and the implemented verifier are distinct sources of a performance gap.

\paragraph{Two-step protocol.}
The response probability is \((1-\eta)\sigma(ax+bz)+\eta/2\). The adequate mechanisms are \((a,b)=(\pm2,0)\); omitted mechanisms are \((\pm2,\pm d)\), equally weighted within each population. Initial evidence comprises eight responses at \((x,z)=(.5,0)\), and the initial selection chooses \(a=2\) when at least four are positive. Each paid query provides twelve further responses from that same mechanism, with independent noises. The heterogeneous menu is \((1,0),(0,1),(1,1),(0,0)\). Its baseline parameters are \(d=2,\eta=0,\Pr(H_0^V)=.5\); the weak/strong conditions set \(d=.5/4\), the noisy condition sets \(\eta=.4\), and less/more inadequacy sets the V proportion to .2/.8. Homogeneous menus repeat \((1,0)\), and uninformative menus repeat \((0,0)\). Outcome-equivalent query names share the same potential response within each slot. The dual space statistic is the minimum candidate Pearson discrepancy accumulated over acquired bundles; the selection statistic is the selected candidate's discrepancy minus its alternative's. The scalar comparator is one minus fitted compatible-selection probability. Scores are rounded to ten decimal places before calibration.

The sequential study freezes the initial candidate selection and permits at most two paid queries. It does not revise the candidate space or correct the selection. Each of eight conditions has twelve independent repetitions, with 2,000 incidents each for training, development calibration, and development validation, 2,000 total final-calibration incidents, and 5,000 test incidents. We evaluate \(\alpha_j\in\{.05,.10,.20\}\). The tables show .10. Both query tie orders are prespecified, and a seeded runner generates per-incident traces. Repeated evidence from an incident is not counted as independent test incidents.

The practical expanded-model VoI comparator fits a four-component product-binomial mixture for inadequate mechanisms from historical branch outcomes and statuses. It solves the finite two-query commit/defer problem by dynamic programming under that fitted model, with rewards +1 for correct, -4 for wrong, and cost .02 per query. It therefore allows omitted mechanisms and observation-dependent acquisition; it is not restricted to comparing represented candidates. A known-law version is recorded separately as an oracle reference. We report both the fitted policy's native terminal decision and the same acquisition policy followed by calibrated verification. Replacing its terminal decision changes the optimization problem, so native VoI optimality does not transfer to the combined rule.

A closed-candidate comparator instead puts all mass on the represented mechanisms with \(b=0\) and solves the same finite-horizon utility problem by dynamic programming. Its model cannot value evidence that only tests a shared missing effect; this is a restriction of that comparator, not of VoI in general.

\paragraph{The adaptive VoI calculation.}
Let \(h\) be the observed history and \(p_C(h)\) the model's posterior probability
that the fixed initial selection is compatible. With \(r\) paid queries
remaining, the native commit/defer policy uses the standard Bellman recursion
\[
\begin{aligned}
W_0(h)&=\max\{0,5p_C(h)-4\},\\
W_r(h)&=\max\left\{W_0(h),\ \max_{q\in\mathcal Q^+(h)}
\left[-.02+\mathbb E\{W_{r-1}(h,Y_q)\mid h,q\}\right]\right\},
\quad r=1,2.
\end{aligned}
\]
The expectation and posterior use the same observation law: equal prior mass
on the two represented candidates for the closed model, or the history-fitted
expanded model described above. The query can depend on previous outcomes;
stopping compares deferral with commitment to the initial selection.
This differs from the fixed greedy sequence in
Appendix~\ref{app:rb-acquisition-extension}, whose design utility permits
posterior reselection. These are standard VoI computations under explicitly
different models and decision rules, not new optimizers.

The verifier-aware extension uses simulated calibration banks to estimate acceptance rewards, performs three fixed policy-improvement proposals, then selects among those policies and no acquisition on independent development data. Its inner recursion optimizes a fixed surrogate reward table. Policy-dependent calibration changes that table, so neither convergence nor global optimality for Equation~\eqref{eq:finite_verified_yield} is asserted.

\begin{table}[!htbp]
\centering\footnotesize\setlength{\tabcolsep}{2pt}
\caption{\textbf{Two-step acquisition comparisons.} Mean C/W percentages; mean paid queries, over twelve repetitions. Gate-directed sensing spends half the error budget at each of two possible commitments and uses two 1,000-incident banks. Other policies receive 2,000 final-calibration incidents for their frozen terminal workflow. The terminal scores are the same dual-score family, but the gate-directed row uses stagewise calibration. Costs are .02 times the query count. Closed VoI excludes omitted mechanisms; expanded VoI fits them.}
\label{tab:rev-seq-acquisition}
\begin{tabular}{@{}lrrrrr@{}}
\toprule
Condition & Gate-directed & Closed VoI & Expanded VoI & Verifier-aware & Fixed $Z$ then $X$ \\
\midrule
Heterogeneous & 42.48/4.04; 1.78 & 5.02/4.98; 0.68 & 43.85/3.63; 1.64 & 5.11/4.99; 0.00 & 38.31/4.91; 2.00 \\
Strong omission signal & 45.30/4.07; 1.76 & 4.95/4.96; 0.68 & 45.21/2.61; 1.44 & 4.70/4.85; 0.00 & 44.69/5.11; 2.00 \\
Noisy measurements & 5.09/1.47; 2.00 & 5.03/5.05; 1.23 & 7.08/1.95; 1.50 & 6.45/4.93; 0.50 & 12.61/4.11; 2.00 \\
Less inadequacy & 64.78/1.62; 1.72 & 7.61/1.87; 0.68 & 69.56/1.25; 1.74 & 8.15/2.27; 0.00 & 59.54/1.88; 2.00 \\
More inadequacy & 7.77/2.18; 1.94 & 1.96/8.08; 0.68 & 16.15/7.86; 1.32 & 1.75/7.58; 0.00 & 15.35/7.79; 2.00 \\
Weak omission signal & 4.07/2.73; 1.98 & 5.04/5.30; 0.68 & 5.26/5.50; 0.00 & 5.26/5.50; 0.00 & 6.66/4.87; 2.00 \\
Homogeneous queries & 0.00/0.00; 0.00 & 5.07/4.97; 0.68 & 4.88/5.11; 0.00 & 4.88/5.11; 0.00 & 5.02/4.88; 2.00 \\
Uninformative queries & 0.00/0.00; 0.00 & 4.92/4.87; 0.00 & 4.92/4.87; 0.00 & 4.92/4.87; 0.00 & 3.57/3.82; 2.00 \\
\bottomrule
\end{tabular}

\end{table}

\begin{figure}[!htbp]
\centering
\includegraphics[width=\linewidth]{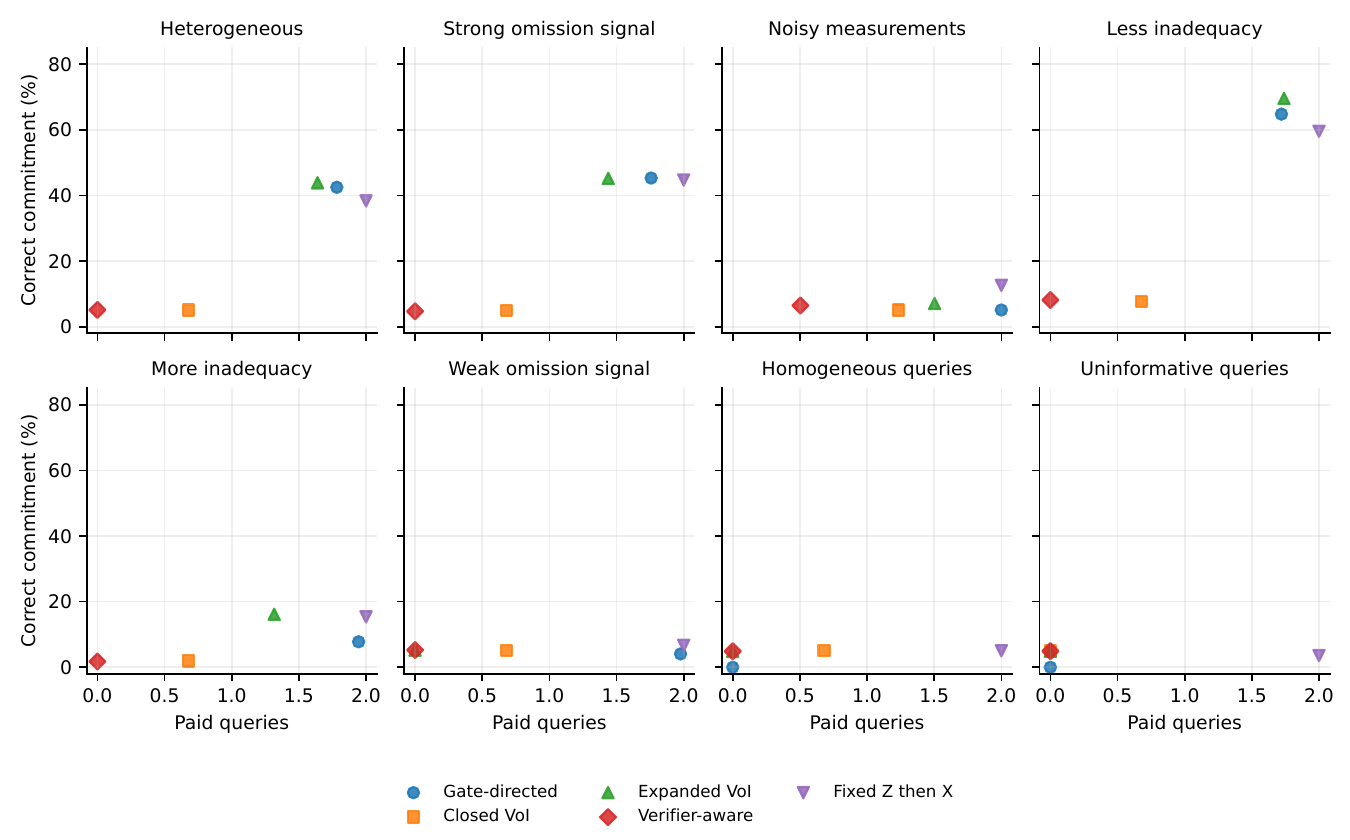}
\caption{\textbf{Useful commitment and acquisition cost across all eight conditions.} Mean correct commitment versus mean paid queries at .10/.10. Points summarize the same twelve repetitions as Table~\ref{tab:rev-seq-acquisition}; they are descriptive means without intervals. Wrong commitment and conditional acceptance must also be read from Tables~\ref{tab:rev-seq-acquisition}--\ref{tab:rev-seq-verification}. The verifier-aware method frequently selects no acquisition; overlapping points are retained, not omitted.}
\label{fig:rev-sequential}
\end{figure}

\begin{table}[!htbp]
\centering\scriptsize\setlength{\tabcolsep}{2.5pt}
\caption{\textbf{Hold the expanded-model VoI acquisition policy fixed and change terminal verification.} C/W are percentages of all incidents; V/S are commitment percentages conditional on the respective failure. Scalar and pooled use the same learned correctness score, calibrated separately for the two nulls or on their union. Dual uses the original-style two scores. Native uses the fitted expected-utility decision. Nominal .10 applies to the appropriate calibrated populations, not to the native rule. Means over twelve repetitions need not lie below .10 in every finite sample.}
\label{tab:rev-seq-verification}
\begin{tabular}{@{}lrrrrrr@{}}
\toprule
Condition & Dual C/W & Scalar C/W & Pooled C/W & Pooled V/S & Scalar V/S & Native C/W \\
\midrule
Heterogeneous & 43.85/3.63 & 45.02/5.21 & 45.04/5.50 & 10.61/4.30 & 10.04/4.30 & 42.42/0.63 \\
Strong omission signal & 45.21/2.61 & 45.34/5.28 & 45.34/5.57 & 10.83/3.27 & 10.24/3.27 & 45.23/0.07 \\
Noisy measurements & 7.08/1.95 & 24.05/5.31 & 25.10/6.04 & 10.89/5.58 & 9.68/4.44 & 18.08/2.75 \\
Less inadequacy & 69.56/1.25 & 72.27/2.12 & 72.37/2.66 & 12.60/1.46 & 9.92/1.46 & 70.87/0.71 \\
More inadequacy & 16.15/7.86 & 16.07/2.05 & 17.53/8.38 & 10.23/10.47 & 2.43/6.05 & 15.89/0.45 \\
Weak omission signal & 5.26/5.50 & 4.93/4.79 & 5.31/5.22 & 10.38/0.32 & 9.53/0.29 & 0.00/0.00 \\
Homogeneous queries & 4.88/5.11 & 4.78/4.92 & 5.12/5.34 & 10.60/0.56 & 9.76/0.56 & 0.00/0.00 \\
Uninformative queries & 4.92/4.87 & 5.02/5.12 & 5.43/5.55 & 11.05/0.41 & 10.19/0.38 & 0.00/0.00 \\
\bottomrule
\end{tabular}

\end{table}

\paragraph{Interpretation.}
Expanded-model VoI is a strong acquisition comparator, and a scalar calibrated separately for both failures is a strong verification comparator. In the more-inadequacy condition, this scalar gives 16.07\% correct and 2.05\% wrong commitments, compared with 16.15\% and 7.86\% for the original-style dual scores under the same acquisition policy. In the less-inadequacy condition, pooled calibration accepts 12.60\% of V-null cases; separate calibration of that same scalar reduces this to 9.92\%, with 72.27\% rather than 72.37\% correct commitment. These results isolate the protected failure populations from the number of scores. They do not show that the original two-score implementation dominates other conditional-risk methods.

\paragraph{Validity with sequential acquisition.}
Appendix~\ref{app:rb-acquisition-extension} reports a separate archived
screen-first extension, including achieved acquisition results, zero-EVSI
checks and computed LP multipliers. Its six-repetition protocol is kept
separate from the twelve-repetition comparison above.

Condition on training and development. A frozen sensing and stopping map applied identically to independent calibration and test incidents yields exchangeable terminal scores within each null. Independent lexicographic tie variables give the usual attainable rank level; requiring both gates preserves each bound. This also applies to the scalar calibrated under both nulls. For the stagewise reference, the first bank fixes the stage-one rule at \(\alpha_j/2\). Conditional on that bank, the continuation rule is frozen. A second independent pool is run through the same continuation rule and calibrated within the continuing null-\(j\) incidents at \(\alpha_j/2\). The union bound over the two commitment opportunities gives \(\alpha_j\). Reusing the first threshold repeatedly would not supply this argument. Fixed initial selection keeps the null status unchanged here; candidate revision would require a corresponding workflow-level null definition.

\subsection{Comparators on existing repair records}
\label{app:rev-routers}
The additional router replay uses the recorded outcomes of both repairs, with three development/final-calibration splits of the available calibration panel and the same exposed 240 test worlds. It compares the original gate router, a logistic adequacy classifier, and a learned value router, each with its own terminal calibration. The model/panel combinations share worlds and are not independent replications. Mean counts across the three splits are shown rather than replacing the original single-split counts of Tables~\ref{tab:repair-choice}--\ref{tab:matched-repair}.

\begin{table}[!htbp]
\centering\footnotesize\setlength{\tabcolsep}{4pt}
\caption{\textbf{Additional repair routers on archived outcomes.} Mean correct/wrong commitments out of 240, and mean query rate after the semicolon, at .10/.10 across three calibration splits. A query and a revision each use one repair opportunity but have different measurement and candidate costs.}
\label{tab:rev-routers}
\begin{tabular}{@{}llrrr@{}}
\toprule
Panel & Reasoner & Gate router & Adequacy classifier & Learned value \\
\midrule
matched & Qwen 14B & 117.00/4.67; 0.33 & 118.67/4.67; 0.30 & 118.00/4.67; 0.26 \\
matched & Qwen 7B & 86.00/3.67; 0.39 & 87.33/3.67; 0.35 & 84.33/3.67; 0.34 \\
supply & OLMo-2 & 51.00/3.00; 0.49 & 51.33/4.00; 0.47 & 58.00/3.33; 0.30 \\
supply & Phi-3.5 & 86.00/3.00; 0.44 & 87.00/2.67; 0.40 & 93.67/2.67; 0.31 \\
supply & Qwen 14B & 123.00/2.67; 0.36 & 123.67/2.00; 0.32 & 116.33/2.00; 0.29 \\
supply & Qwen 32B & 131.00/4.67; 0.36 & 132.00/3.67; 0.33 & 130.33/3.67; 0.29 \\
supply & Qwen 3B & 79.00/1.67; 0.46 & 80.00/2.67; 0.42 & 86.67/2.00; 0.30 \\
supply & Qwen 7B & 100.00/2.33; 0.45 & 100.00/2.00; 0.40 & 98.00/2.00; 0.30 \\
\bottomrule
\end{tabular}

\end{table}

A simple classifier can match the original gate router, while the learned value router has mixed gains. This comparison tests routing within the recorded repair menu, not a newly deployed generator. Separately, the full-supply discrepancy-minimizer replay makes 178 compatible selections for each reasoner. Pooled calibration yields 178 correct and 4--6 wrong commitments; the strict separate-null implementation withholds when its newly defined S bank is empty. The pooled result uses a different guarantee and is not evidence that an empty S bank establishes absence of selection failure.

\paragraph{Frozen supply calibration.}
A separate sensitivity replay freezes each policy's calibration at supply probability .50 and applies it at all five recorded supply levels. The routed LLM's correct-commitment counts are unchanged in all 30 model/supply combinations relative to condition-specific recalibration, although wrong-commitment counts can change. The recovery pattern therefore does not depend on recalibrating at each supply level in these archives; this post-hoc check does not establish validity under arbitrary supply shift.

\subsection{Natural records and the source of limited productivity}
\label{app:rev-real}
\paragraph{LiveClin at equal evidence.}
Each fixed-stage replay stops after exactly zero, one, two, or three recorded evidence items. Within a stage, the rules share candidates and cached scores, use the same 167 calibration cases, and are evaluated on the same 171 test cases. There is no adaptive stopping in this comparison. Set calibration uses cases with the diagnosis represented; it does not provide unconditional coverage when the diagnosis is missing.

\begin{table}[!htbp]
\centering\footnotesize\setlength{\tabcolsep}{5pt}
\caption{\textbf{LiveClin fixed-evidence replay.} C/W are correct/wrong exact commitment counts out of 171; levels are \(\alpha_V=\alpha_S=.05\), \(\alpha_{\mathrm{set}}=.10\). Diagnosis presence is a count out of 171; bank sizes refer to 167 calibration cases. These fixed-stage results do not replace the original adaptive workflow's terminal omission rate of 133/171.}
\label{tab:rev-liveclin}
\begin{tabular}{@{}rrrrrr@{}}
\toprule
Extra items & V bank & S bank & Diagnosis present & Dual + set C/W & Set-only C/W \\
\midrule
0 & 134 & 23 & 30 & 1/0 & 2/0 \\
1 & 135 & 24 & 36 & 0/0 & 1/0 \\
2 & 128 & 29 & 40 & 0/0 & 1/1 \\
3 & 126 & 32 & 39 & 0/0 & 1/2 \\
\bottomrule
\end{tabular}

\end{table}

The scorer selects the recorded diagnosis in 11, 13, 12, and 12 cases at the four stages, with only 15 distinct cases correct at any stage. Even an outcome-informed stopping rule cannot obtain more than 15 correct commitments while keeping these selections fixed. This is a limit of the cached candidate/scorer workflow, not an information-theoretic limit on the underlying medical records. Stage zero has 134 V and 23 S calibration cases, both exceeding the minimum 19 at level .05, so missing bank support alone does not explain the low yield. The primary result remains one correct exact commitment for \CAVE{} and two for ordinary conformal, with none wrong. The study establishes occurrence of retrieval omissions and a scorer limitation, not superior clinical productivity.

\paragraph{Frozen real-telemetry pilot.}
An additional OpenRCA bank-telemetry replay uses 37 development, 42 calibration, and 39 test incidents on disjoint recorded dates. It retains the benchmark fault labels for evaluation and uses real telemetry, not synthetic measurement values. The benchmark contains injected faults, so this is not a study of spontaneous production incidents. Revision expands a fixed metric-based proposer from three to six candidate components; a query obtains a richer within-window summary. Neither operation is a causal intervention. Predictions and branch summaries are frozen before their labels are joined for evaluation. Initial proposals use component votes from the five nearest development-incident profiles. A component-invariant ridge scorer uses penalty 10. The full-universe and initial-reselection arms test alternatives to that proposer; richer summaries use within-window 90th-percentile deviations and first/second-half changes. The first, middle, and last three incident dates form development, calibration, and test, respectively. Concurrent faults are excluded by the single-fault task definition.

\begin{table}[!htbp]
\centering\scriptsize\setlength{\tabcolsep}{3pt}
\caption{\textbf{Telemetry pilot, all calibrated arms at .10.} Counts out of 39 test incidents. Recovery/retention refer to initially wrong/correct selections. Dual and scalar-two-null rules target separate failure populations; pooled calibration targets their union. Extra summaries are a measurement-processing cost, not LLM calls. Closely spaced incidents may remain dependent, so these small-sample counts do not establish population-level calibration or deployment benefit.}
\label{tab:rev-telemetry}
\begin{tabular}{@{}llrrrrrr@{}}
\toprule
Policy & Terminal & V/S bank & C & W & Recovered & Retained & Extra summaries \\
\midrule
always query & Dual & 32/3 & 0 & 0 & 0 & 0 & 1.00 \\
always query & Scalar / two nulls & 32/3 & 0 & 0 & 0 & 0 & 1.00 \\
always query & Pooled & 32/3 & 7 & 1 & 6 & 1 & 1.00 \\
always revise & Dual & 28/12 & 0 & 2 & 0 & 0 & 0.00 \\
always revise & Scalar / two nulls & 28/12 & 1 & 2 & 1 & 0 & 0.00 \\
always revise & Pooled & 28/12 & 1 & 4 & 1 & 0 & 0.00 \\
failure guided & Dual & 29/9 & 1 & 1 & 1 & 0 & 0.15 \\
failure guided & Scalar / two nulls & 29/9 & 3 & 0 & 2 & 1 & 0.15 \\
failure guided & Pooled & 29/9 & 3 & 0 & 2 & 1 & 0.15 \\
full universe rich & Dual & 1/15 & 0 & 0 & 0 & 0 & 1.00 \\
full universe rich & Scalar / two nulls & 1/15 & 0 & 0 & 0 & 0 & 1.00 \\
full universe rich & Pooled & 1/15 & 5 & 6 & 4 & 1 & 1.00 \\
initial & Dual & 32/5 & 0 & 0 & 0 & 0 & 0.00 \\
initial & Scalar / two nulls & 32/5 & 0 & 0 & 0 & 0 & 0.00 \\
initial & Pooled & 32/5 & 0 & 3 & 0 & 0 & 0.00 \\
random repair & Dual & 29/8 & 0 & 0 & 0 & 0 & 0.54 \\
random repair & Scalar / two nulls & 29/8 & 0 & 0 & 0 & 0 & 0.54 \\
random repair & Pooled & 29/8 & 6 & 2 & 4 & 2 & 0.54 \\
reselect initial & Dual & 32/7 & 0 & 0 & 0 & 0 & 0.00 \\
reselect initial & Scalar / two nulls & 32/7 & 0 & 0 & 0 & 0 & 0.00 \\
reselect initial & Pooled & 32/7 & 0 & 2 & 0 & 0 & 0.00 \\
\bottomrule
\end{tabular}

\end{table}

The routed dual rule gives one correct and one wrong commitment, while its scalar-two-null counterpart gives three correct and none wrong. Several branches have fewer than nine S-null calibration incidents and therefore cannot pass a strict .10 selection gate. A pooled always-query comparator gives seven correct and one wrong commitment under its different pooled guarantee. This pilot supplies a real-record implementation and exposes both proposer and calibration-support limits; it does not establish a natural end-to-end recovery advantage.

\paragraph{K562 on a common denominator and error allowance.}
The exposed-data audit counts all 1,800 role records, formed from 180 families, in both correct and wrong commitment rates. It forms retrospective mixtures of saved baseline policies and abstention to match each verifier's observed wrong-commitment allowance. The weights are selected on exposed outcomes and are descriptive trade-off calculations, not independently validated policies. Family reuse precludes treating all role records as independent experiments.

\begin{table}[!htbp]
\centering\footnotesize\setlength{\tabcolsep}{4pt}
\caption{\textbf{K562 common-error descriptive comparison.} All rates are percentages of all 1,800 role records. Each row reports the highest correct rate among the saved baseline mixtures within that observed wrong allowance. This is an exposed-data envelope, without a held-out policy-selection claim.}
\label{tab:rev-k562}
\begin{tabular}{@{}lrrrlr@{}}
\toprule
Panel & $\alpha$ & Wrong allowance & CAVEAT correct & Best saved mixture & Correct \\
\midrule
dense neighbor & 0.05 & 2.11 & 5.78 & mahalanobis & 2.03 \\
dense neighbor & 0.1 & 6.39 & 10.11 & mahalanobis & 6.15 \\
dense neighbor & 0.2 & 13.56 & 15.39 & mahalanobis & 10.35 \\
isolated decoy & 0.05 & 1.89 & 6.17 & bates bh & 2.58 \\
isolated decoy & 0.1 & 6.89 & 10.39 & bates bh & 9.42 \\
isolated decoy & 0.2 & 14.61 & 16.00 & energy & 19.95 \\
\bottomrule
\end{tabular}

\end{table}

The dense-neighbor result remains favorable: at the .10 verifier point, 182 correct and 115 wrong commitments give 10.11\% correct at a 6.39\% wrong allowance, versus 6.15\% for the best saved baseline mixture. The advantage does not hold uniformly under isolated decoys. This is consistent with the different roles of candidate geometry, scoring, and failure-specific calibration.

\paragraph{Outcome-held-out K562 policy selection.}
A further five-fold analysis separates policy selection from its reported
outcomes. It rotates disjoint family folds for development and evaluation,
retaining all 180 families and 1,800 role records in the aggregate. Each method
selects a mixture over its archived operating points and deferral using the
same development wrong-commitment allowance, then applies that mixture to its
held-out family fold. The archived macro-score variant is used for CAVEAT.
All scores and measurements are frozen; this adds no new biological experiment.
These are outcome-held-out policy-selection comparisons, not evidence that
the original experimental design or scorer was chosen without exposure.

\begin{table}[!htbp]
\centering\footnotesize\setlength{\tabcolsep}{4pt}
\caption{\textbf{K562 outcome-held-out policy selection.}
Correct/wrong percentages use all role records in the evaluated folds.
Development budgets are shared, while realized held-out wrong rates need not
match. Dense and isolated settings are both retained.}
\label{tab:rb-k562-heldout}
\begin{tabular}{@{}lrrr@{}}
\toprule
Setting & Dev. budget (\%) & CAVEAT C/W (\%) & Baseline C/W (\%) \\
\midrule
Dense & 2.5 & 8.08/5.58 & 4.01/4.54 \\
Dense & 5 & 10.16/7.24 & 5.80/7.11 \\
Dense & 10 & 12.76/10.05 & 8.85/11.95 \\
Dense & 15 & 14.36/12.05 & 10.43/15.44 \\
Isolated & 2.5 & 8.36/5.69 & 5.89/5.65 \\
Isolated & 5 & 10.18/7.79 & 9.24/8.62 \\
Isolated & 10 & 12.71/10.52 & 15.28/12.80 \\
Isolated & 15 & 14.41/12.56 & 21.32/16.97 \\
\bottomrule
\end{tabular}

\end{table}

At the 10\% development allowance, the dense setting yields 12.76\% correct and
10.05\% wrong for CAVEAT versus 8.85\% and 11.95\% for the selected baseline.
The isolated setting instead gives 12.71\%/10.52\% versus 15.28\%/12.80\%.
This analysis supports useful retention under a shared development constraint
in the dense setting, not uniform superiority or an exact matched-risk claim.
\subsection{Protection across selector and router replacements}
\label{app:rb-plugin}
We compare six frozen workflows across eight controlled conditions and 24
independent simulator repetitions, with 2,000 final-calibration and 10,000 test
incidents per trial. Within each workflow, the learned correctness score and
acquisition are held fixed; only pooled versus separate-null calibration changes.
Pooled tests the union of failures, whereas separate calibration protects V and S
individually. This is not the ordinary prediction-set CP baseline of LiveClin.

\begin{table}[!htbp]
\centering\footnotesize\setlength{\tabcolsep}{3pt}
\caption{\textbf{Protection across six frozen workflows at .10.}
P/D denotes pooled/separate-null calibration of the same learned scalar.
Worst V and S are the largest condition-specific mean rates and may occur in
different conditions. Mean C averages all eight conditions, including small-bank
cases. S shortage counts conditions with at least one repetition below the
nine-example support minimum.}
\label{tab:rb-plugin}
\resizebox{\ifdim\width>\linewidth\linewidth\else\width\fi}{!}{
\begin{tabular}{@{}lrrrr@{}}
\toprule
Workflow & Worst V P/D (\%) & Worst S P/D (\%) & Mean C P/D (\%) & S shortage \\
\midrule
Frozen + expanded VoI & 12.84/10.22 & 11.01/6.77 & 27.78/27.31 & 0/8 \\
Frozen + Z then X & 13.71/10.19 & 1.18/1.11 & 26.25/25.36 & 0/8 \\
Re-rank + expanded VoI & 10.88/10.09 & 99.54/8.43 & 29.67/4.51 & 4/8 \\
Re-rank + Z then X & 10.82/9.99 & 97.50/5.40 & 27.44/2.54 & 6/8 \\
Typed learned router & 13.26/10.15 & 31.62/9.27 & 26.97/25.93 & 0/8 \\
Generic learned router & 13.22/10.26 & 65.42/9.98 & 26.75/25.38 & 0/8 \\
\bottomrule
\end{tabular}
}
\end{table}

In the inadequacy-dominated condition, the typed and generic learned routers'
S acceptance changes from 31.62\% and 65.42\% under pooled calibration to
9.27\% and 9.08\% with separate banks, with lower average correct yield
(Table~\ref{tab:rb-plugin}). Strong re-ranking instead makes S failures rare: expanded-VoI
re-ranking lacks sufficient S support in four conditions, although test S
failures remain possible. Its average verified yield falls sharply under the
strict rank implementation. In the supported noisy condition, V acceptance
changes from 9.85\% to 6.54\%, S from 11.86\% to 8.43\%, and correct commitment
from 24.91\% to 20.23\%. Thus failure-specific protection can be used with
stronger components, but rare-failure calibration can cost useful yield as
Proposition~\ref{prop:rev-support} describes. The evidence does not establish
that the original gate router is uniquely effective.

\subsection{RCAEval: protection with retrieval-produced omissions}
\label{app:rb-rcaeval}
We replay 360 RE2/RE3 incidents from RCAEval \citep{pham2025rcaeval}, with 120
per microservice system (Online Boutique, Sock Shop, Train Ticket). These are
real-system measurements under injected faults, not spontaneous production
outages. The target label is the injected service. A resource-anomaly retriever
supplies its top five services, intersected with a historical signature library;
no true service is deliberately deleted. Each signature uses six channels:
CPU, memory, error, trace latency, trace error and log volume. Selection minimizes
the signature discrepancy; $A_V$ is that minimum and $A_S$ its difference from
the best alternative. Each of 40 system-stratified splits assigns 120 incidents
to fitting, 120 to final calibration, and 120 to testing. Signatures and all
within-system normalization constants use only the fitting third. Calibration
and test incidents use those same frozen transformations.

Pooled testing thresholds $\max(z(A_V),z(A_S))$ on all calibration failures.
Dual thresholds the two statistics on their respective null banks. A hybrid
adds the V gate to a relaxed pooled rule. Thresholds use strict lexicographic
ranks with independent tie variables. These are fixed-level retrospective
sensitivity settings on an exposed cohort, not operating points selected on
an untouched deployment sample. There is no revision, additional acquisition,
or separate calibrated singleton filter in this verification comparison.

\begin{table}[!htbp]
\centering\small
\caption{\textbf{Three-way RCAEval comparison.} Mean counts per 120
test incidents and within-failure acceptance percentages over 40 overlapping
splits. Pooled is a scalar failure test, not prediction-set CP. Both levels of
each dual rule are shown. Repeated splits do not constitute independent cohorts.}
\label{tab:rcaeval-three-way}
\begin{tabular}{@{}lrrrr@{}}
\toprule
Rule & Correct & Wrong & V (\%) & S (\%) \\
\midrule
Pooled .05 & 16.125 & 1.275 & 8.32 & 1.82 \\
Pooled .10 & 27.850 & 2.375 & 16.22 & 2.87 \\
Pooled .20 & 47.625 & 5.300 & 30.60 & 13.01 \\
Dual .10/.10 & 19.050 & 1.325 & 7.04 & 3.49 \\
Dual .10/.30 & 28.375 & 1.725 & 7.74 & 5.67 \\
Dual .20/.30 & 43.925 & 3.950 & 19.21 & 12.79 \\
Pooled .30 + space .10 & 27.800 & 1.925 & 7.74 & 7.05 \\
\bottomrule
\end{tabular}

\end{table}

Pooled .10 and dual .10/.30 have similar mean correct yields, while V acceptance
is 16.22\% and 7.74\%; S acceptance increases from 2.87\% to 5.67\%.
Pooled .05 yields 16.125 correct at V acceptance 8.32\%, but also lower S
acceptance (1.82\%) and fewer wrong commitments (1.275). The latter comparison
is approximately V-matched, not matched on both failure risks. The close hybrid
locates the benefit in explicit inadequacy protection rather than the unique
necessity of two distinct scores. These comparisons do not isolate bank choice
on one scalar, unlike Table~\ref{tab:rb-plugin}.

The paired dual .10/.30 minus pooled .10 difference is +.525 correct
commitments, with a conditional Monte Carlo mean interval [-4.923,5.973],
and -.650 wrong [-1.362,.062]. V acceptance changes by -8.486 percentage
points [-12.521,-4.450]. These intervals describe the random-split mean
conditional on this cohort, not uncertainty over independently sampled systems.
Empirical test V acceptance is at most .10 in 29/40 dual and 19/40 pooled .10
splits. These descriptive counts are not a theorem requiring each realized
test rate to satisfy its nominal target. Fixed-level differences are not LP
shadow prices.

\begin{figure}[!htbp]
\centering
\includegraphics[width=\linewidth]{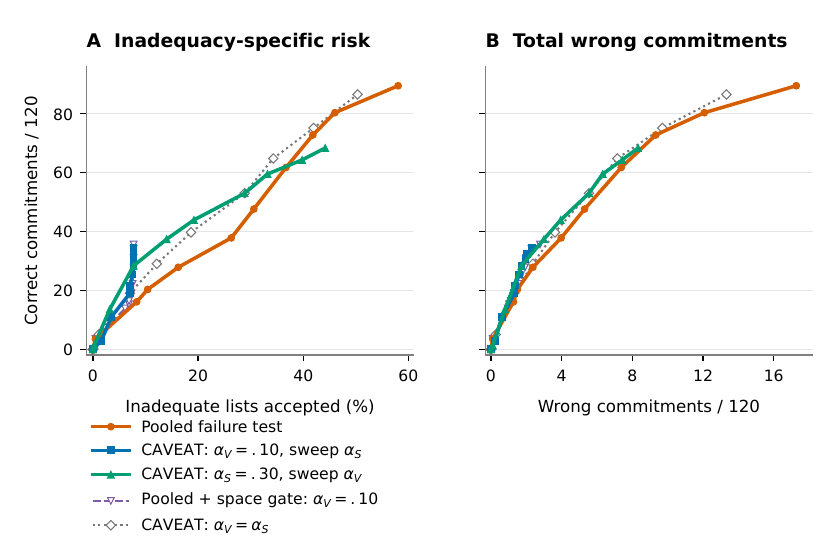}
\caption{\textbf{RCAEval commitment trade-offs across fixed operating points.}
Each point averages the same 40 overlapping fit/calibration/test splits as
Table~\ref{tab:rcaeval-three-way}. The swept level is
$\{.02,.03,.05,.07,.10,.15,.20,.30,.40,.50,.70\}$; the legend identifies any
fixed level. Pooled sweeps its single level; equal-level dual changes both
together. The pooled-plus-space rule retains the simpler hybrid comparator.
All points are retained without smoothing or a test-selected
envelope. Correct/wrong are counts per 120; V acceptance is conditional on
inadequacy. These are descriptive mean curves, not independent-cohort
confidence bands or dominance at jointly matched V/S risk.}
\label{fig:rb-rcaeval-curves}
\end{figure}

Figure~\ref{fig:rb-rcaeval-curves} reports the operating-point sweeps from these
same frozen scores. It shows correct yield against both inadequate acceptance
and total wrong commitment, including the pooled-plus-space alternative.
At similar correct yield, explicit inadequacy protection lowers V acceptance;
the separation is smaller when the horizontal axis counts all wrong commitments.
The curves describe the tested trade-offs rather than a test-selected optimum
or dominance at every risk level.

\paragraph{Small-history operating-point selection.}
Final calibration banks average 12.925 V and 14.425 S cases. Splitting this
third again for two-fold level selection leaves fewer than nine V examples in
65/80 fold banks and fewer than nine S examples in 56/80. The tested grid search
maximizes correct minus four times V acceptance count minus S acceptance count,
subject to empirical fold-rate budgets. It uses unweighted fold-rate means,
zero estimates for empty populations, and the first grid point to break utility
ties. This procedure is not certified adaptive calibration. At requested
.10/.10 budgets, its dual mean test V acceptance is 13.06\%, with empirical
V acceptance at most .10 in 25/40 splits; pooled meets that empirical criterion
in 31/40. We therefore report the fixed-level table, not a learned operating-point
advantage. The finite-history result identifies one source of
this difficulty, not impossibility of all data-driven level selection.

\subsection{Exploratory clinical scorer and revision follow-up}
\label{app:rb-clinical-followup}
\paragraph{Original sealed clinical evaluation: complete outputs.}
The original 171-case results are retained below. A reports exact decisions
with exact 95\% binomial intervals and noncommitment counts; B splits exact
answers, uncertainty sets, and broad directions by space state. C reports
coverage and size of the standard hierarchical conformal directions over
72 level-2 categories. The original workflow requests 2.82 further recorded
evidence items per case on average. These are the original outputs, relocated
from the main text; they are not results of the development follow-up.
\begin{center}
\scriptsize\setlength{\tabcolsep}{3pt}
\begin{minipage}[t]{0.56\linewidth}\vspace{0pt}\centering
\begin{tabular}{@{}lccc@{}}
\toprule
\multicolumn{4}{@{}l}{\textbf{A. Exact decisions, count/171 [95\% interval, \%]}} \\
Policy & Correct $\uparrow$ & Wrong $\downarrow$ & None \\
\midrule
Forced, initial evidence & 11/171 [3.3, 11.2] & 160/171 [88.8, 96.7] & 0 \\
Forced, full evidence & 12/171 [3.7, 11.9] & 159/171 [88.1, 96.3] & 0 \\
Margin abstention & 4/171 [0.6, 5.9] & 28/171 [11.2, 22.8] & 139 \\
Entropy abstention & 5/171 [1.0, 6.7] & 28/171 [11.2, 22.8] & 138 \\
One-score gate & 1/171 [0.0, 3.2] & 8/171 [2.0, 9.0] & 162 \\
Ordinary conformal & 2/171 [0.1, 4.2] & 0/171 [0.0, 2.1] & 169 \\
\textbf{CAVEAT} & 1/171 [0.0, 3.2] & 0/171 [0.0, 2.1] & 170 \\
\bottomrule
\end{tabular}
\end{minipage}\hfill
\begin{minipage}[t]{0.42\linewidth}\vspace{0pt}\centering
\begin{tabular}{@{}lccc@{}}
\toprule
\multicolumn{4}{@{}l}{\textbf{B. CAVEAT output by space state}} \\
Recorded diagnosis & Exact & Set & Direction \\
\midrule
Absent (133 cases) & 0 & 10 & 123 \\
Present (38 cases) & 1 & 1 & 36 \\
\midrule
\multicolumn{4}{@{}l}{\textbf{C. Directions, 159 cases, 72 categories}} \\
Policy & \multicolumn{2}{c}{Coverage [95\%]} & Size $\downarrow$ \\
\midrule
CAVEAT & \multicolumn{2}{c}{146/159 [86.4, 95.6]} & 32.7 \\
\bottomrule
\end{tabular}
\end{minipage}

\end{center}

\paragraph{Development follow-up.}
The original 171-case evaluation is unchanged. A separate follow-up analyzes
283 exposed non-pilot records, not a sealed confirmatory cohort. Replacing the
scorer on the same initial text raises correct selections from 19 to 29; adding
three recorded question stems raises them to 38. Adequacy-discrimination AUCs
are .554, .657 and .729, respectively; the final margin AUC is .563. These are
statistics of this scorer, not upper bounds on other verifiers' power.
The follow-up uses frozen Qwen2.5-7B-Instruct, NF4/FP16 computation, and
Yes-minus-No support logits. Recorded stems are additional text, not new clinical measurements.
Fifty design cases fix the revision triggers; each of three non-pilot folds is
evaluated using fresh, policy-specific terminal banks from the other two.
Revision proposes at most ten diagnosis names, maps them without reference
diagnoses, and scores accepted additions and the changed OTHER option.
Identical original-candidate prompts reuse their checked cached scores.
The full mapping and inference costs are retained in the archive.

Blind bounded revision restores ten omitted recorded diagnoses, with nine
selected correctly and four gross recovered correct commitments. Five earlier
correct commitments are retained, giving nine correct and twelve wrong versus
seven and eight without revision. Ten originally correct selections are lost
after expansion. A low-confidence revision trigger matches the primary C/W
with fewer calls. Thus revision can recover omissions, but these exposed-record
results do not establish a CAVEAT-specific clinical advantage at comparable
risk and cost. Inadequacy warnings flag 239/283 records, including 191 of 211
omissions: 79.9\% warning precision against 74.6\% omission prevalence.
This broad warning burden is reported alongside omission recall.

\begin{table}[!htbp]
\centering\small
\caption{\textbf{Clinical cohorts and protocols kept separate.}
Counts are correct/wrong exact commitments. Original levels are .05/.05 with
the trajectory-level protocol; follow-up terminal dual levels are .10/.10.
Ordinary CP is the prediction-set baseline, not the pooled-failure test in
Table~\ref{tab:rcaeval-three-way}. Follow-up outcomes are developmental.}
\label{tab:rb-clinical-followup}
\begin{tabular}{@{}llrr@{}}
\toprule
Study & Workflow & Cases & Correct/wrong \\
\midrule
Original & CAVEAT & 171 & 1/0 \\
Original & Ordinary CP & 171 & 2/0 \\
Follow-up & New scorer/text, dual & 283 & 7/8 \\
Follow-up & Same scorer/text, ordinary CP & 283 & 5/5 \\
Follow-up & Bounded revision, dual & 283 & 9/12 \\
Follow-up & Low-confidence revision, dual & 283 & 9/12 \\
\bottomrule
\end{tabular}

\end{table}

\subsection{Retrieval-produced omissions across applications}
\label{app:rb-natural-summary}
Table~\ref{tab:rb-natural-summary} separates the roles of four application
audits. They do not deliberately delete the reference answer from retrieved
lists, but the physical interventions and service faults remain controlled.
Recorded fixed lines and diagnosis codes are benchmark targets, not proof of
unique causal mechanisms or equivalent clinical actions. Low AUC for one
statistic does not establish equality of all observable transcript laws in
Proposition~\ref{prop:rev-restricted}. These studies identify limitations of
the tested retrieval, evidence and scoring combinations.

\begin{table}[!htbp]
\centering\footnotesize
\caption{\textbf{Different roles of the real-data audits.} AUC is oriented so
larger discrepancy indicates inadequacy. Counts and protocols are not pooled
across settings. RCAEval quantities are means across repeated splits.}
\label{tab:rb-natural-summary}
\begin{tabularx}{\linewidth}{@{}>{\raggedright\arraybackslash}p{.14\linewidth}>{\raggedright\arraybackslash}p{.20\linewidth}>{\raggedright\arraybackslash}p{.13\linewidth}>{\raggedright\arraybackslash}X@{}}
\toprule Setting & Retrieval omission & Space AUC & What is measured \\
\midrule
LiveClin follow-up & 211/283 records & 0.729 & Improved separation; revision 9/12 C/W, tied by a cheaper trigger. Original study remains separate. \\
Defects4J & 135/262 top-10 lists omit an exact fixed line & 0.401--0.548 by project & No productive .10 retention under the tested score; no executable repair advantage. \\
Light tunnel & 40/87 sub-incidents & 0.372 & Retrieval-built spaces: limited routed yield, tied by always-revise. \\
RCAEval & 12.3/120 test incidents, 360 total & 0.789 & Protection at similar yield; hybrid close to dual. No revision or natural-outage claim. \\
\bottomrule
\end{tabularx}

\end{table}

\subsection{Constraint-directed acquisition: archived extension}
\label{app:rb-acquisition-extension}
This extension uses the SCM and menus of Appendix~\ref{app:rev-sensing}, with a
frozen initial selection and at most two queries. It is a separate six-repetition
study: each repetition has 2,000 training, 2,000 development-calibration,
2,000 final-calibration and 5,000 test incidents. The archived source hash begins
\texttt{60e5844a}. Its closed-candidate comparator chooses a fixed query sequence
by greedy EVSI, whereas Table~\ref{tab:rev-seq-acquisition} uses observation-adaptive
dynamic programming and includes an expanded-mechanism model.

\paragraph{Definition of closed-candidate greedy EVSI.}
The design model gives equal prior mass to \((a,b)=(-2,0),(2,0)\).
At \(q=(x,z)\), responses are Bernoulli with probability
\((1-\eta)\sigma(ax+bz)+\eta/2\), for specified corruption probability
\(\eta\). It uses eight initial responses at \((.5,0)\) and twelve per paid
query (Appendix~\ref{app:rev-sensing}). Payoffs are +1 for correct commitment,
-4 for wrong commitment, and zero for deferral. For posterior \(\pi\) over
the candidates and fixed query sequence \(Q\),
\[
W(\pi)=\max\{0,5\max_i\pi_i-4\},\qquad
V(Q)=\mathbb E_{O,Y_Q}\!\left[W\bigl(\pi(O,Y_Q)\bigr)-W\bigl(\pi(O)\bigr)\right].
\]
The expectation averages initial evidence and query outcomes under the
closed model. The heterogeneous paid menu is \((1,0),(0,1),(1,1),(0,0)\),
each costing .02. Free no acquisition (index 0) is distinct from \((0,0)\).
Before observing outcomes, choose \(q_1\) maximizing \(V(q_1)-c(q_1)\),
then \(q_2\) maximizing \(V(q_1,q_2)-V(q_1)-c(q_2)\).
Repetition is allowed; no acquisition first stops the rule. Ties follow menu
order, with no acquisition first. Design permits posterior reselection;
terminal verification retains the initial selection in every arm.

\paragraph{Candidate agreement and constrained information value.}
Equal conditional outcome laws under both represented candidates leave their
posterior unchanged, giving zero gross EVSI for this decision problem.
Such a query can increase the constrained frontier when its outcomes separate
inadequate from adequate cases and permit more correct commitment under the
budgets. Agreement alone does not ensure a gain; expanded-model VoI can also
value this evidence.

Across 96 condition/selector/level/query configurations in which the represented
candidates predict the same response law, closed-candidate EVSI is zero
analytically; its maximum computed absolute value is $3.33\times10^{-16}$.
These are repeated model configurations, not 96 independent datasets. At .10
with fixed initial selection, an agreeing query with positive gain over no query
attains the largest ideal constrained frontier in five of eight conditions.
In the heterogeneous condition,
querying $z$ raises that ideal frontier by 26.21 percentage points over no query.
This is an exact-law frontier comparison, distinct from achieved commitment.

The archived LP solves Equation~\eqref{eq:rev-frontier} and records its dual
multipliers. For heterogeneous $x$ and $z$ queries, respectively,
$(\eta_V,\eta_S)=(1,0)$ and $(.768,7.354)$; for the strong-omission $z$ query
they are $(.028,7.389)$. These are multipliers for the unnormalized constraints
$\sum_f b_{jq}(f)\varphi(f)\leq\alpha_j\nu_{jq}$. The corresponding local
value sensitivity to a conditional budget $\alpha_j$ is
$\nu_{jq}\eta_j$ on a segment with the same optimal basis; at a kink the
dual supplies a supporting slope. They are computed LP quantities, not finite
differences from RCAEval. The implemented acquisition rule below uses a
sensitivity proxy and gate outcomes, rather than these oracle multipliers.

\paragraph{An implemented screen-first policy.}
The first query maximizes candidate-prediction sensitivity to Gaussian
coefficient perturbations ($\tau=1$, 400 draws per candidate), after subtracting
between-candidate spread. This choice uses candidate predictions and the assumed
measurement model. After that query, both gates passing permits commitment;
otherwise V failure requests the screening query and S failure requests the
candidate-separating query. Each commitment opportunity uses half the nominal
level. Stage one uses the development-calibration bank; stage two uses a separate
final bank restricted to continued incidents. Historical failure labels are
therefore still required for calibration, even though query choice uses no
test labels. All arms share a two-query ceiling, not equal realized cost.

\begin{center}
\begin{minipage}{\linewidth}
\makeatletter\def\@captype{table}\makeatother
\centering\scriptsize\setlength{\tabcolsep}{3pt}
\caption{\textbf{Achieved two-step performance in the archived extension.}
Mean correct/wrong percentages of all incidents; mean paid queries, at .10
with the Pearson dual-score family, over six repetitions. Oracle-selected pair
chooses a fixed ordered pair using the exact-law frontier, then applies the
finite-calibration verifier. Its displayed yield is an evaluated reference
policy, not the LP upper bound or an optimal adaptive policy. All eight
conditions are retained.}
\label{tab:rb-acquisition-extension}
\resizebox{\ifdim\width>\linewidth\linewidth\else\width\fi}{!}{
\begin{tabular}{@{}lrrrr@{}}
\toprule
Condition & Closed greedy & Fixed $z$ then $x$ & Constraint-directed & Oracle-selected pair \\
\midrule
Heterogeneous & 5.07/5.07; 1.00 & 39.14/4.95; 2.00 & 41.28/3.96; 1.80 & 43.44/4.96; 2.00 \\
Less inadequacy & 7.60/2.08; 1.00 & 60.37/1.96; 2.00 & 65.87/1.85; 1.71 & 67.90/2.06; 2.00 \\
More inadequacy & 2.08/8.94; 1.00 & 15.21/7.57; 2.00 & 16.05/5.77; 1.90 & 16.99/7.36; 2.00 \\
Strong omission & 4.86/4.84; 1.00 & 44.86/5.25; 2.00 & 45.42/4.15; 1.75 & 45.27/4.62; 2.00 \\
Weak omission & 4.66/4.57; 1.00 & 6.64/4.67; 2.00 & 5.18/3.69; 1.95 & 5.63/3.11; 2.00 \\
Noisy & 4.74/4.78; 2.00 & 12.54/4.65; 2.00 & 5.89/2.02; 2.00 & 14.99/4.33; 2.00 \\
Homogeneous & 4.91/4.88; 1.00 & 4.80/4.96; 2.00 & 4.68/4.49; 1.95 & 4.93/5.27; 0.00 \\
Uninformative & 4.90/5.27; 0.00 & 4.36/4.31; 2.00 & 3.38/3.75; 1.96 & 4.90/5.27; 0.00 \\
\bottomrule
\end{tabular}
}
\end{minipage}
\end{center}

In the heterogeneous condition, constraint-directed sensing gives 41.28\%
correct and 3.96\% wrong commitments using 1.80 queries, versus 43.44\%/4.96\%
and two queries for the oracle-selected pair, and 5.07\%/5.07\% and one query
for closed-candidate greedy. Its V/S acceptance is 7.31\%/7.55\%.
This implements an adequacy-sensitive acquisition policy in the constructed
menu. In the noisy condition, its 5.89\% correct yield is below the fixed
$z$-then-$x$ policy's 12.54\%; homogeneous and uninformative menus provide no
screening advantage. The study supplies a mechanism test with specified
measurements and historical labels, while the expanded-model comparator in
Table~\ref{tab:rev-seq-acquisition} addresses the stronger VoI comparison.

\end{document}